\documentclass[10pt,twocolumn,letterpaper]{article}
\usepackage{cvpr}              
\usepackage[T1]{fontenc}

\definecolor{cvprblue}{rgb}{0.21,0.49,0.74}
\usepackage{longtable,array,ragged2e,listings,algorithm,algpseudocode,multirow,float}
\usepackage{tcolorbox}
\usepackage{flafter}
\usepackage[pagebackref,breaklinks,colorlinks,allcolors=cvprblue,hypertexnames=false]{hyperref}
\def\confName{CVPR}
\def\confYear{2027}

\newcolumntype{P}[1]{>{\RaggedRight\arraybackslash}p{#1}}
\newcommand{\api}[1]{\nolinkurl{#1}}
\newcommand{\req}{\textsuperscript{*}}

\newtcolorbox{promptpanel}[1]{colback=black!1,colframe=black,
 colbacktitle=black!9,coltitle=black,fonttitle=\bfseries\normalsize,
 title={#1},halign title=center,fontupper=\normalfont\small,boxrule=0.65pt,
 arc=3pt,outer arc=3pt,left=6pt,right=6pt,top=4pt,bottom=4pt,
 toptitle=4pt,bottomtitle=4pt,before skip=0pt,after skip=0pt}
\definecolor{promptgreen}{RGB}{78,125,44}
\definecolor{promptblue}{RGB}{34,105,170}
\definecolor{promptorange}{RGB}{194,92,20}

\title{PRProducer: Automated Video Creation with a Human-Like Creative Workflow}

\author{%
Tingshu Mou\textsuperscript{1,2,*}\quad
Jiayu Li\textsuperscript{1,*}\quad
Xincheng Shuai\textsuperscript{1}\quad
Wei Cheng\textsuperscript{2}\quad
Yixiao Fang\textsuperscript{2,\dag}\quad
Xianfang Zeng\textsuperscript{2}\\
Yuchen Zhang\textsuperscript{3}\quad
Yiying Yang\textsuperscript{1}\quad
Tiehua Zhang\textsuperscript{4}\quad
Gang Yu\textsuperscript{2,\ddag}\quad
Xingjun Ma\textsuperscript{1,\ddag}\\[0.4em]
\textsuperscript{1}Fudan University\quad
\textsuperscript{2}StepFun\quad
\textsuperscript{3}Shanghai Jiao Tong University\quad
\textsuperscript{4}Tongji University\\[0.5em]
{\large\bfseries
\href{https://mttry.github.io/PRProducer/}{\textcolor{cvprblue}{\raisebox{-0.18em}{\includegraphics[height=1.05em]{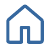}}\,Project Page}}\qquad
\href{https://github.com/mttry/PRProducer}{\textcolor{cvprblue}{\raisebox{-0.18em}{\includegraphics[height=1.05em]{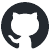}}\,Code}}}
}

\newcommand{\rolefootnote}[1]{%
  \begingroup
  \renewcommand{\thefootnote}{}\footnotetext{#1}%
  \endgroup
}

\begin{document}
\twocolumn[{%
    \maketitle
    \begin{minipage}{\textwidth}
    \centering
    \includegraphics[width=0.95\textwidth]{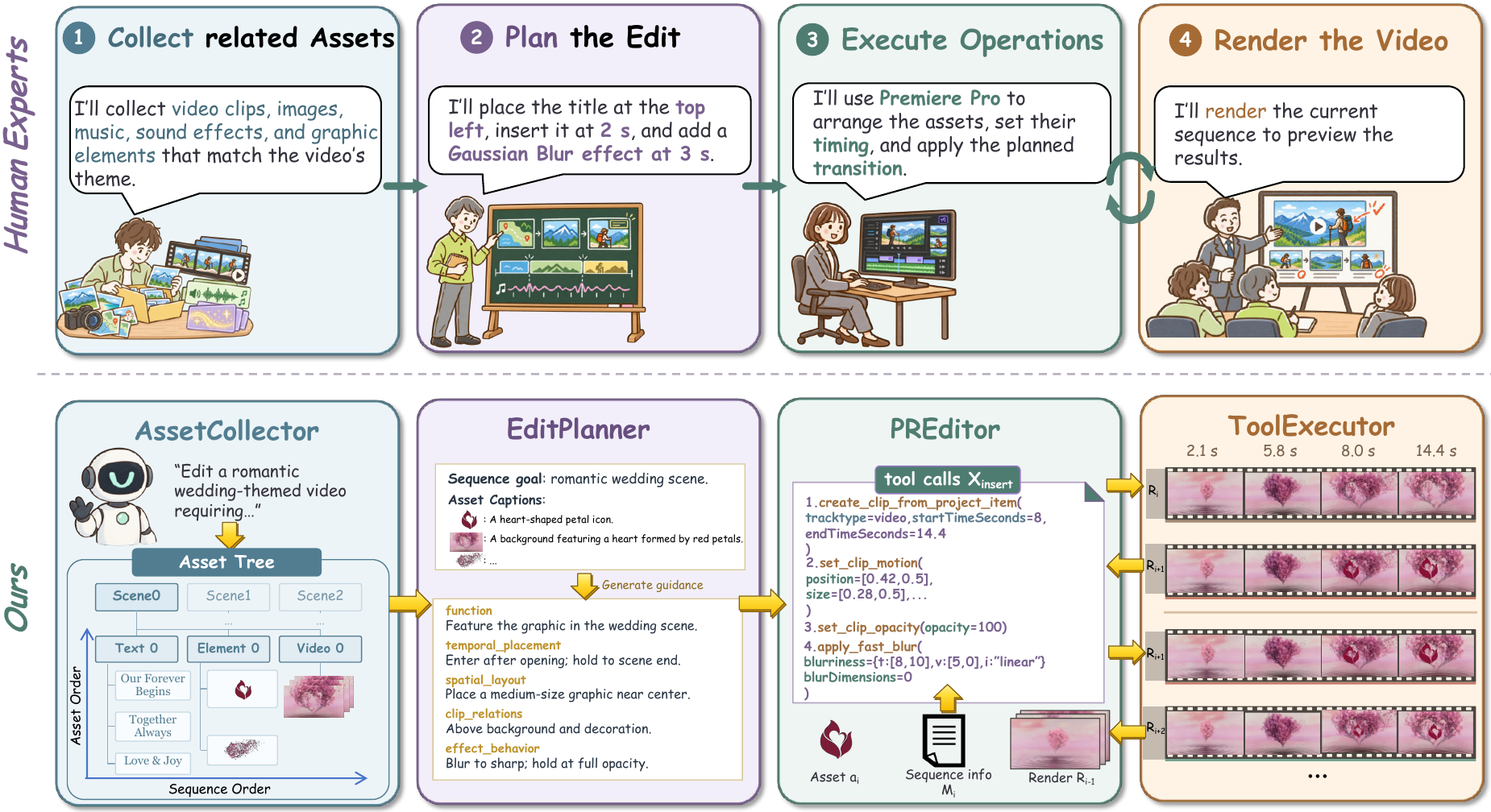}
    \captionsetup{hypcap=false}
    \captionof{figure}{Comparison between the video creation workflows of
    human experts (top) and PRProducer (bottom). Both begin by collecting
    theme-related assets from user instructions and planning how to integrate
    them into a coherent composition. PRProducer organizes the assets into a
    nested sequence hierarchy and composes the project through a bottom-up
    traversal, first at the sequence level and then at the asset level.
    Before composing each sequence, \textbf{EditPlanner} uses the
    sequence goal and asset captions to generate guidance specifying each
    asset's function, temporal placement, spatial layout, clip relations,
    and effect behavior. At each insertion step, \textbf{PREditor}
    predicts tool calls conditioned on this guidance, the current asset,
    sequence metadata, and rendered video. \textbf{ToolExecutor} executes
    the calls and returns the updated composition for the next step.
    This process repeats until all assets and child sequences have been
    integrated into the final editable video project.}
    \label{teaser}
    \end{minipage}
    \vspace{1em}
}]
\rolefootnote{\textsuperscript{*}Equal contribution; \dag\,Project lead; \ddag\,Corresponding authors.}
\begin{abstract}
Video creation is a creative process central to applications such as
advertising, marketing, and digital storytelling. However, building an
automated system that faithfully translates user intentions into editable
video projects remains challenging. Although recent approaches employ
video generation models and multimodal large language models to assist
video creation, they often simplify professional editing workflows,
limiting control over composition and subsequent editing. To address
these limitations, we introduce \textbf{PRProducer}, an automated video creation
system that follows the creative workflow of professional editors.
Through four specialized components, PRProducer collects assets based on
user instructions, organizes them into a nested sequence hierarchy, and
formulates editing guidance for each asset according to the available
content and editing goals. Conditioned on this guidance and the current
composition, it predicts and executes tool calls to progressively compose
an editable video project. To equip the system with tool-use capabilities,
we construct \textbf{CreativePR}, a dataset of 10,504 video projects with annotated
operation traces spanning diverse creation tasks and visual styles,
enabling the model to learn professional editing procedures.
Extensive experiments demonstrate that PRProducer outperforms existing
methods across diverse video creation and composition tasks, enabling
non-specialists to create high-quality, editable videos.
\end{abstract}

\section{Introduction}
\label{sec:intro}

Video creation combines visual, textual, and auditory information to
communicate ideas, playing an important role in advertising, branding,
and marketing. Traditional workflows require professional editors to
manually organize media assets and configure their attributes using
professional video editing software such as Adobe Premiere Pro. This process demands
substantial expertise and human effort, making it difficult for
non-specialists to turn their ideas into finished videos. Developing an
automated system that follows user intentions while preserving the
flexibility of professional editing therefore remains an important challenge.

\begin{figure}[t]
    \centering
    \includegraphics[width=\linewidth,trim=0 24 0 68,clip]{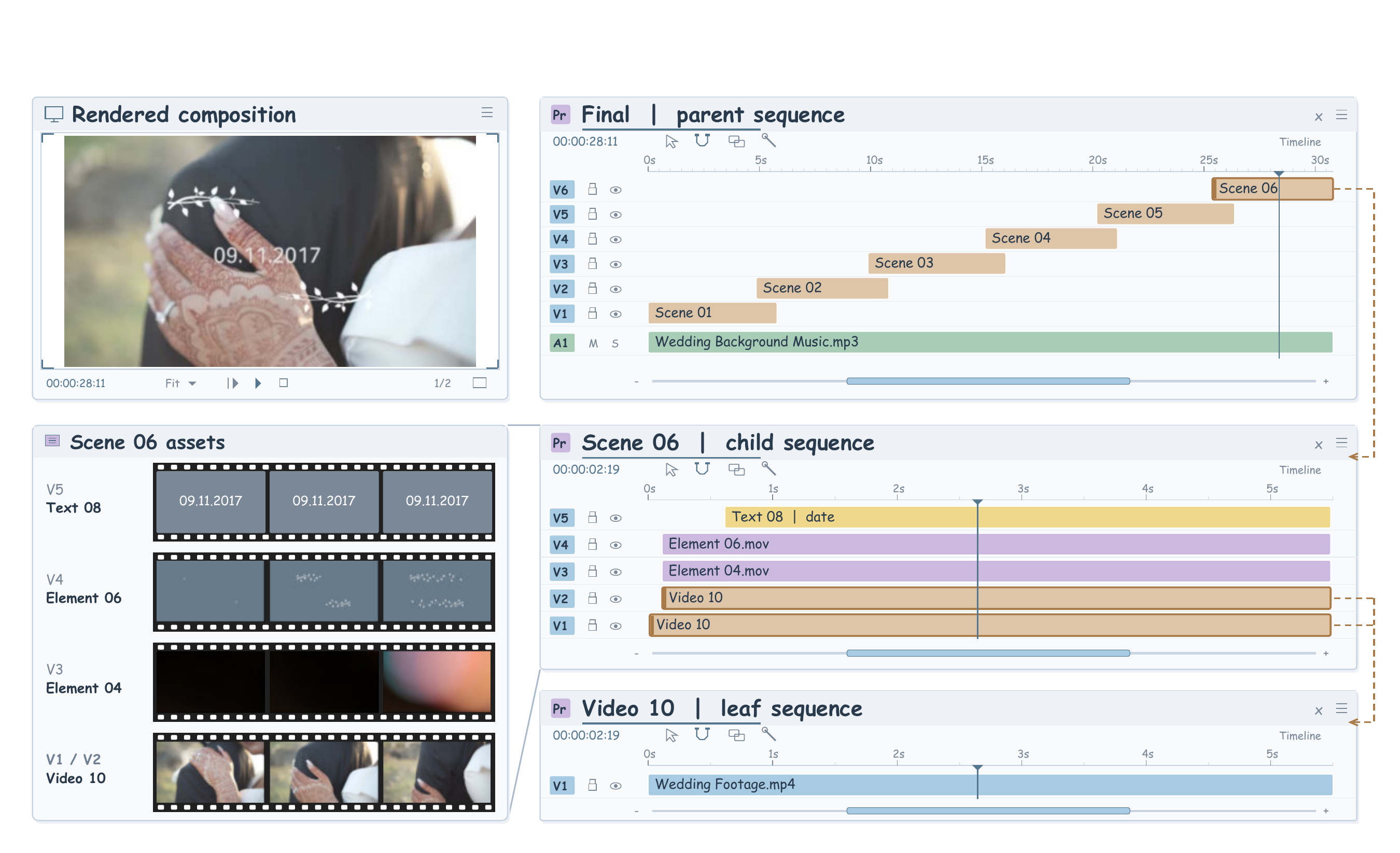}
    \caption{A typical sequence--track--clip hierarchy in a PRPROJ project,
    where clips composing the same scene are organized into a sequence,
    and scene sequences are nested as clips within the final sequence.}
    \label{fig:prproj_hierarchy}
\end{figure}

We begin by examining the video creation workflow of human experts.
As illustrated at the top of Fig.~\ref{teaser}, editors first collect
theme-related assets and formulate an editing plan based on the available
content, determining how it should unfold over time and be arranged
within the frame.
Fig.~\ref{fig:prproj_hierarchy} shows an example PRPROJ project, in
which assets belonging to the same scene are organized into a sequence.
A sequence can in turn be inserted as a nested clip into another sequence.
In particular, human editors compose videos in Premiere Pro by placing
clips on the timeline and configuring their attributes, such as motion,
opacity, and other effects.

Recent studies have explored video generation models and multimodal
large language models to automate video creation. However, these methods
often simplify the professional workflow described above. One line of
research employs text-to-video models~\cite{yang2025cogvideox,wan2025wan,polyakmoviegen}
to synthesize video clips from textual prompts. Although these models
produce visually appealing results, their outputs lack editable project
structures, limiting users' ability to replace individual assets,
adjust clip timing, or modify compositional attributes. Generated videos
can also exhibit unrealistic human appearance and motion, as well as
physically implausible interactions, reducing their suitability for
applications that require authentic visual content.

Another line of research develops automated production workflows that
retrieve media assets and assemble them into a timeline. Systems such as
MoneyPrinterTurbo~\cite{moneyprinterturbo} and
VideoAgent~\cite{zhou2026videoagent} connect content planning, asset
retrieval, and video assembly to produce finished videos from user
instructions. These workflows support the use of real footage and
separate media assets, but their editing processes often emphasize
clip selection, concatenation, and subtitle placement. Consequently,
they provide comparatively coarse control over composition, with limited
support for detailed spatial arrangements, coordinated motion, and
interactions among overlapping clips. Translating creative intentions into the fine-grained temporal and spatial
operations used by professional editors remains challenging.


To address these challenges, we introduce PRProducer, an
automated video creation system with a human-like creative workflow.
Built around Premiere Pro's project representation and editing
operations, PRProducer supports fine-grained control over layering,
temporal arrangement, motion, and visual effects, while preserving
an editable PRPROJ-format project. As illustrated at the bottom of
Fig.~\ref{teaser}, four coordinated components translate user
instructions into the editing operations required to construct the video.

AssetCollector first identifies the visual concepts in the user
instruction, collects the corresponding assets, and organizes them
into a nested sequence hierarchy. Like human editors, EditPlanner
considers the overall creation goal and the content of all assets
to formulate a composition plan for the project, assigning each
asset a role and corresponding editing guidance. PRProducer composes
assets into sequences and integrates these into parent sequences until
the final sequence is complete. Within each sequence, clips
are incorporated iteratively. At each iteration, PREditor predicts
tool calls conditioned on the current asset, its guidance, and the
current composition. ToolExecutor executes these calls to manipulate
the project, integrating the clip and configuring its editing
attributes. The updated composition provides the context for the
next iteration. This process continues until all sequences have
been composed into the final video project.

To equip PREditor with the required tool-use capabilities, we construct
CreativePR, a dataset of 10,504 PRPROJ-format video projects
covering diverse creation tasks and visual styles.
Our contributions are:
\begin{enumerate}
    \item We propose PRProducer, an automated video creation system that
    follows a human-like creative workflow, using hierarchical sequence
    planning and guidance-driven tool calls to produce editable video projects.
    \item We introduce CreativePR, a dataset of PRPROJ-format video projects
    with operation traces and step-level guidance, enabling models to learn
    professional editing procedures involving spatial composition, temporal
    arrangement, and animated effects.
    \item Extensive experiments demonstrate that PRProducer outperforms
    existing methods across diverse video creation and composition tasks.
\end{enumerate}


\begin{figure*}[t]
    \centering
    \includegraphics[width=\textwidth]{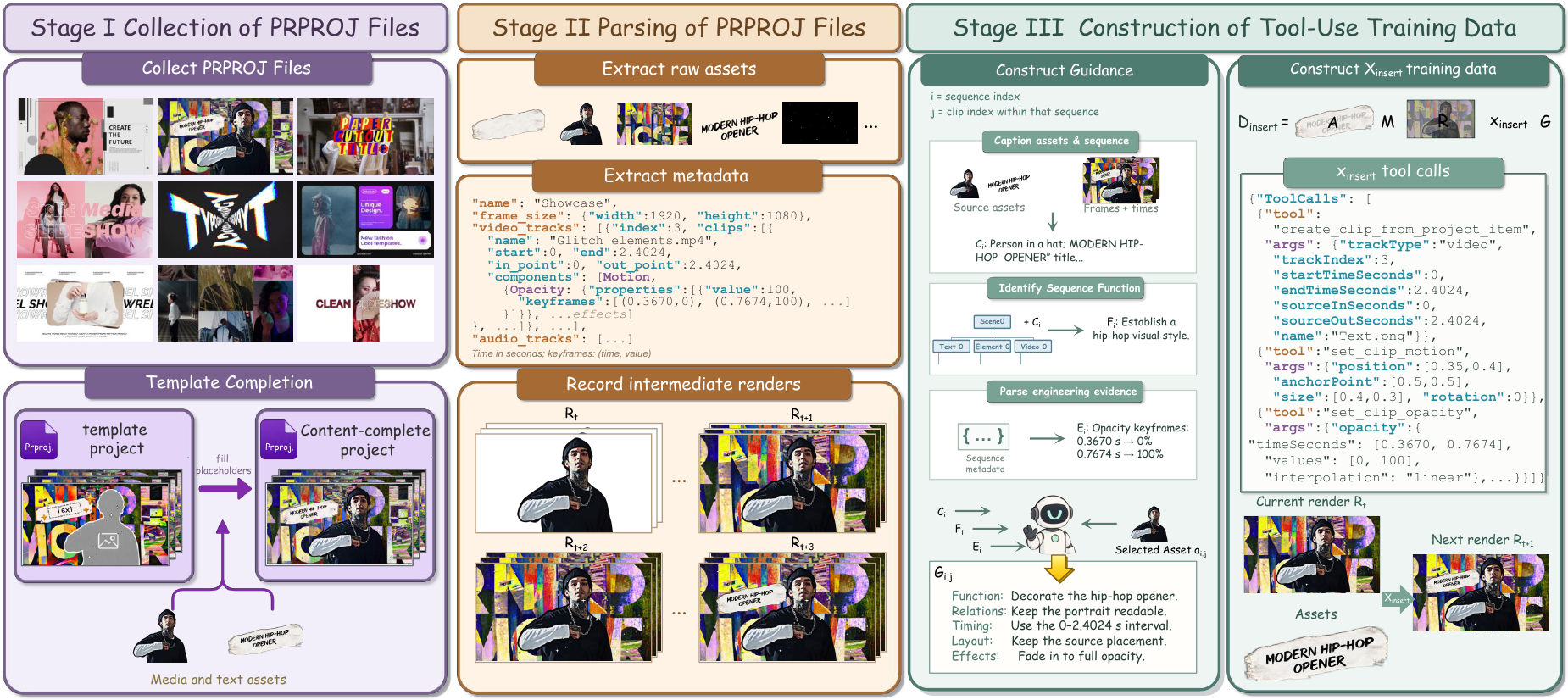}
    \caption{The three-stage construction pipeline of CreativePR.
    We first collect PRPROJ files and replace media placeholders in template
    projects with real assets to obtain content-complete projects.
    We then parse these projects to extract raw assets, metadata, and
    intermediate renders. Finally, we use the extracted information to
    construct guidance annotations and tool-use training samples for PREditor.}
    \label{fig:method}
\end{figure*}
\section{Related Work}
\label{sec:related}

\paragraph{Generative Video Creation.}
Recently, a line of studies~\cite{lin2023videodirectorgpt,long2024videostudio,kara2025shotadapter,zhang2025storymem,luo2026shotstream,bai2026instructionbasedvideoeditingrepurposing} has made efforts to automate video creation by leveraging T2V models~\cite{hong2023cogvideo,singer2022makeavideo,blattmann2023stable,villegas2022phenaki,yang2025cogvideox,konghunyuanvideo,wan2025wan,polyakmoviegen}.
However, most of these approaches have greatly simplified this procedure compared with human experts.
Early works~\cite{lin2023videodirectorgpt,long2024videostudio} focus on generating a plan before video synthesis and then guiding a video generator to produce scenes according to that plan.
However, this makes it difficult to address issues that arise during video generation.
To alleviate this challenge, some studies~\cite{zhang2025storymem,luo2026shotstream} maintain dynamically updated conditioning context during video generation.
For example, StoryMem~\cite{zhang2025storymem} updates a memory bank of previously generated keyframes to guide subsequent shots.
Moreover, Qwen-Video-Edit~\cite{bai2026instructionbasedvideoeditingrepurposing} proposes a recipe that connects an image editing transformer to a video VAE.

\paragraph{Automatic Video Creation.}
Automatic video creation has been explored through production workflows~\cite{moneyprinterturbo,sandoval2025editduet,zhou2026videoagent,li2026frameworkers} and code-based agentic systems~\cite{chen2025code2video,mahbub2026datareel,liu2024logomotion,shirakawa2025mggen,wang2026internsvg,chen2026lottiegpt}.
Workflows like MoneyPrinterTurbo~\cite{moneyprinterturbo} automate video by combining script generation, media sourcing, voice synthesis, subtitles, background music, and video assembly.
VideoWeaver~\cite{wei2026videoweaverskills} evaluates and evolves reusable skills for agentic long-video generation.
Code-based agentic systems such as Code2Video~\cite{chen2025code2video} coordinate content planning, Manim program synthesis, and visual critique to generate educational videos. HyperFrames~\cite{hyperframes} supports programmatic video creation through reusable web-based compositions.

\paragraph{Automated Graphic Design.}
Image-design research explores hierarchical layout planning and editable composition~\cite{jia2024cole,seol2024posterllama,lin2025from}. COLE~\cite{jia2024cole} decomposes design generation into layer-wise planning and rendering, while PosterLlama~\cite{seol2024posterllama} predicts content-aware layouts via LLM-generated HTML. LaDeCo~\cite{lin2025from} progressively composes multimodal elements by conditioning each layer on previous renders, and PSDesigner~\cite{shuai2026psdesigner} models professional design as iterative tool use over editable PSD files. These methods target static image designs, whereas our work orchestrates editing operations over a video timeline.

\section{Dataset: CreativePR}
\label{sec:dataset}

\subsection{Data Construction Pipeline}
\label{sec:data_construction}

We introduce a dataset of PRPROJ-format video projects with editing traces
for training video editing agents. Each training sample pairs step-level
guidance with the tool calls that progressively integrate an asset into
the current sequence, coordinating its spatial layout, timing, and
animation. As illustrated in Fig.~\ref{fig:method}, we construct the dataset through the following three stages.

\paragraph{Stage I: Collection of PRPROJ Files.}
We collect templates and completed video projects from three paid websites.
We then fill the
empty media placeholders in templates with assets that match their themes,
obtaining content-complete projects for subsequent processing.

\paragraph{Stage II: Parsing of PRPROJ Files.}
We parse the collected projects to extract raw assets, metadata, and
intermediate renders. For clips sourced from videos, audio, images, or
text, we acquire the corresponding media assets or text content.
For clips sourced from nested sequences, we consider two cases:
if the nested sequence contains a single asset, we flatten the nesting
and acquire the underlying leaf asset; if it contains multiple assets,
we retain the nested composition and treat its rendered result as a video
asset.

We then extract metadata describing the sequence--track--clip hierarchy
illustrated in Fig.~\ref{fig:prproj_hierarchy}.
Each sequence records its canvas dimensions, frame rate, and duration.
Each clip node contains its source, track index, timeline interval, source
in/out points, position, size, rotation, opacity, blending mode, and effects.
For animated attributes, we also extract the corresponding keyframe times,
values, and interpolation information. Finally, we record intermediate renders by inserting clips from lower to
higher video tracks and, within each track, in chronological order.
Each render shows the sequence at the corresponding reconstruction step.

\paragraph{Stage III: Construction of Tool-Use Training Data.}
Using the information extracted in Stage II, we first annotate editing
guidance and then construct the corresponding tool-use training samples.

\noindent\textbf{(1) Guidance Annotation.}
First, we annotate source assets and rendered sequences with captions
using visually salient frames and their timestamps, describing both
content and temporal progression. Let $C_i$ denote the captions associated
with sequence $i$ and its assets. Second, a language model identifies
each sequence's function $F_i$ within the project from the complete
sequence hierarchy and asset captions. Third, we parse the sequence metadata to extract engineering
evidence $E_i$, including timeline intervals, spatial transforms,
keyframes, effects, and clip relationships. Finally, conditioned on these
annotations and evidence, a language model generates guidance for the
$j$-th clip of sequence $i$:
\begin{equation}
\begin{aligned}
 G_{i,j} &= f_{\mathrm{annot}}(F_i,E_i,C_i,j),\\
 G_{i,j} &= \{\mathrm{Func.},\mathrm{Rel.},\mathrm{Tim.},
              \mathrm{Lay.},\mathrm{Effe.}\}.
\end{aligned}
\label{eq:dataset_guidance}
\end{equation}
The fields specify function, clip relations, temporal placement, spatial
layout, and effect behavior, respectively. The visual-saliency sampling rules and annotation prompts are provided
in Appendix~\ref{sec:supp_annotation}. We then use the annotated guidance to construct the asset-insertion
training samples described below.

\noindent\textbf{(2) Asset Insertion $\mathcal{X}_{\mathrm{insert}}$.}
The model integrates a new asset while considering the clips already
present in the sequence. We denote the editing context by
$\mathcal{C}=(M,R,G)$, where $M$ is the current metadata, $R$ is the
current rendered video, and $G$ is the annotated step guidance.
The training sample for the $j$-th clip of sequence $i$ is constructed as
\begin{equation}
\begin{aligned}
 \mathcal{D}_{i,j}
 &=\bigl(a_{i,j},\mathcal{C}_{i,j},
              x_{i,j}\bigr),\\
 \mathcal{C}_{i,j}
 &=(M_{i,j},R_{i,j},G_{i,j}).
\end{aligned}
\label{eq:dataset_insert}
\end{equation}
Here $a_{i,j}$ is the asset associated with the selected clip.
$M_{i,j}$ contains the attributes of the preceding clips in the same
sequence, and $R_{i,j}$ is retrieved from the recorded intermediate renders.
We convert the selected clip's metadata into tool calls
$x_{i,j}$ that insert the asset and set its temporal,
spatial, and appearance attributes, including their keyframes.
Executing these calls transforms the current state into the next recorded
state. By predicting $x_{i,j}$ from
$(a_{i,j},(M_{i,j},R_{i,j},G_{i,j}))$, the model learns to translate the
step guidance into editing operations within the current sequence.

\begin{figure*}[t]
    \centering
    \includegraphics[width=\textwidth]{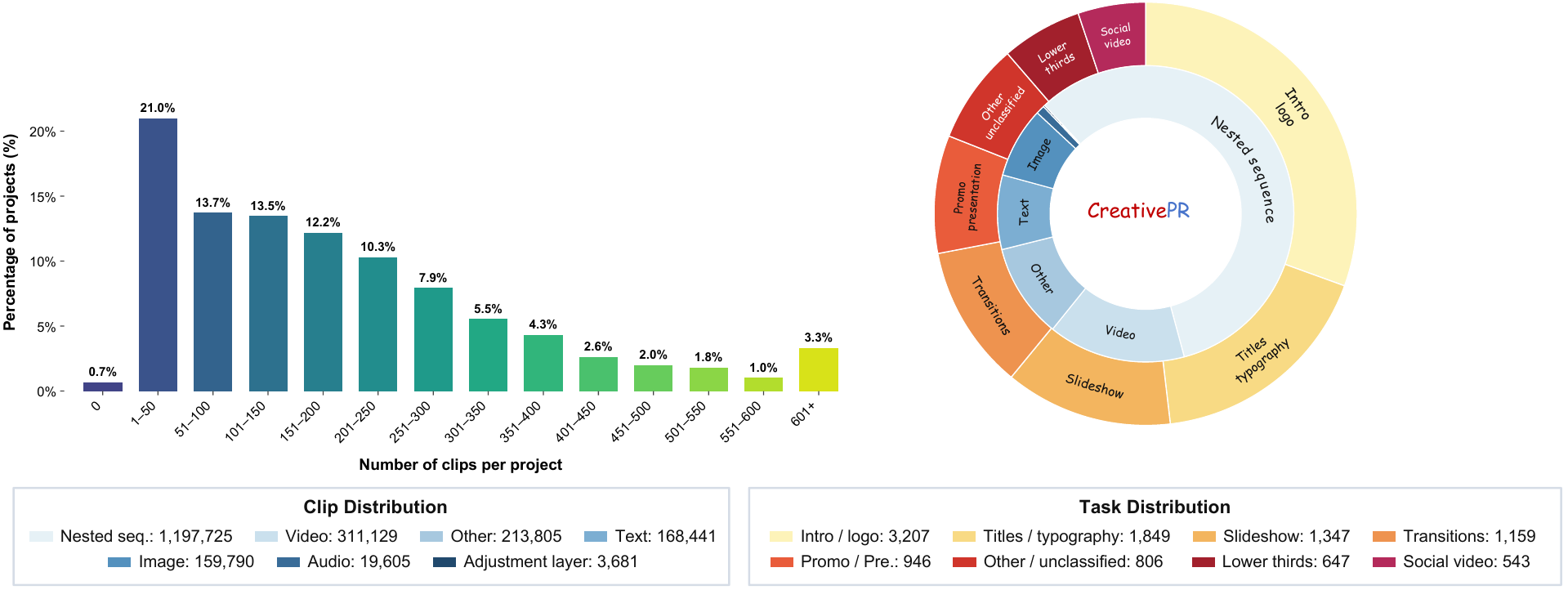}
    \caption{Dataset statistics of CreativePR. The bar chart on the left
    shows the distribution of clip counts per project, with many projects
    containing hundreds of clips, reflecting the compositional complexity
    of professional video editing. The two-ring doughnut chart on the right
    shows the distributions of clip types (inner ring) and editing tasks
    (outer ring), highlighting the prevalence of nested sequences and the
    diversity of media assets and video creation tasks covered by the dataset.}
    \label{fig:dataset_statistics}
\end{figure*}

\subsection{Dataset Characteristics}
\label{sec:dataset_characteristics}

To highlight the strengths of our dataset, we present its statistics in
Fig.~\ref{fig:dataset_statistics}. Benefiting from the hierarchical
structure of the PRPROJ format, our dataset
offers several notable advantages:

\noindent\textbf{1) Scale and task diversity.}
Our collection contains 10,504 cases collected from three paid websites.
These cases cover a variety of video editing tasks, including intros and
logo reveals, slideshows, transitions, titles, lower thirds, advertisements,
and social videos (the right-hand doughnut chart's outer ring in
Fig.~\ref{fig:dataset_statistics}).

\noindent\textbf{2) Complex sequence hierarchies.}
Each project organizes clips into tracks and sequences, with nested
sequences forming larger compositions. The 10,493 projects
with available metadata contain 653,489 sequences and 2,074,176 clip instances.
On average, each case contains 62.28 sequences, and
each sequence contains 3.17 clips. The largest sequence
in each case contains an average of 25.75 clips. The left-hand bar chart
in Fig.~\ref{fig:dataset_statistics} shows total clip counts per project.
These structures provide editing
examples at both the individual-clip and nested-composition levels.

\noindent\textbf{3) Diverse clip and attribute types.}
Our dataset contains multiple clip types, including images, videos, audio,
text, adjustment layers, and nested sequences (the right-hand doughnut
chart's inner ring in Fig.~\ref{fig:dataset_statistics}).
Each clip carries editing attributes
such as temporal placement, spatial transforms, opacity, blending modes,
and effects, together with the keyframes of animated properties.
This variety supports learning both static composition and changes over time.

\providecommand{\numeditingtools}{46}


\begin{figure*}[t]
    \centering
    \includegraphics[width=\textwidth]{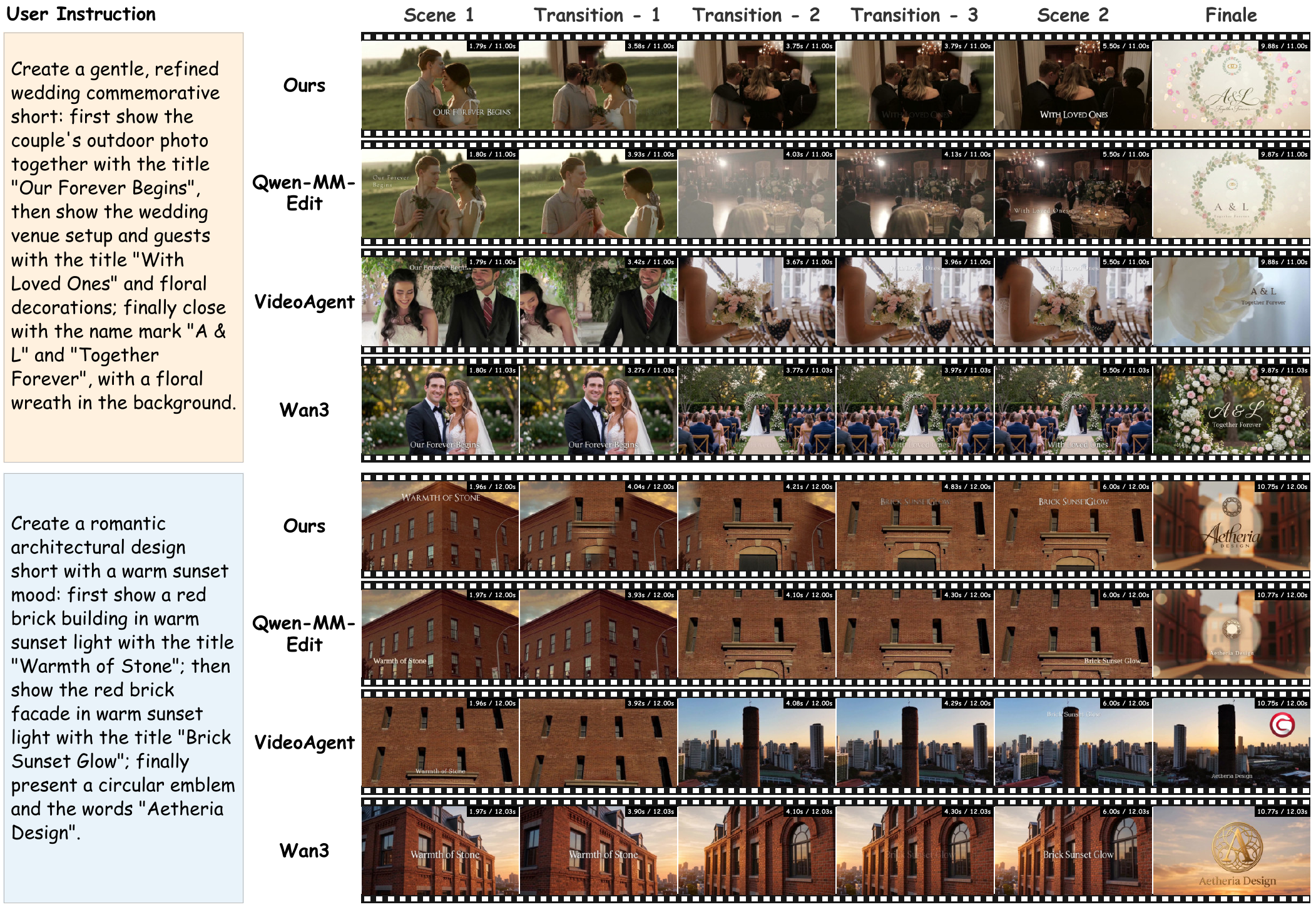}
    \caption{Qualitative comparison with Qwen-MM-Edit, VideoAgent, and Wan3.0
    on the video creation task. Given the
    user instructions on the left, our method produces coherent compositions
    with expressive scene transitions and visually appealing text and logo
    layouts. From left to right, the six frames show Scene~1, three
    successive frames of the transition from Scene~1 to Scene~2, Scene~2,
    and the finale.}
    \label{fig:video_creation_showcase}
\end{figure*}

\section{Method: PRProducer}
\label{sec:method}
Inspired by the workflow of professional video editors, we introduce
PRProducer, an automated video editing system that produces
PRPROJ-format video projects from user instructions. Its workflow
(Sec.~\ref{sec:method_workflow}) brings together four components:
AssetCollector, EditPlanner, PREditor, and ToolExecutor. AssetCollector
(Sec.~\ref{sec:method_collector}) gathers assets relevant to the requested
theme and organizes them into a sequence hierarchy. EditPlanner
(Sec.~\ref{sec:method_planner}) generates editing guidance from the sequence
goal and asset captions. Trained on our curated video editing dataset,
PREditor (Sec.~\ref{sec:method_editor}) predicts tool calls conditioned on
this guidance and the current sequence state. ToolExecutor
(Sec.~\ref{sec:method_executor}) executes the predicted calls, updating
the project metadata and rendering the resulting video.

\subsection{Editing Workflow of PRProducer}
\label{sec:method_workflow}
The bottom of Fig.~\ref{teaser} shows the video editing workflow of
PRProducer. First, AssetCollector identifies the visual concepts from
user instructions, grouping them into sequences according to their scenes
and compositional roles, and collects the related assets. Then, the system
is ready to iteratively integrate these assets into the video project,
where a bottom-up traversal is performed on the nested hierarchy, first
at the sequence level and then at the asset level. We now introduce the
editing procedure within each sequence.

For clarity, we denote the current sequence by $s$ and its insertion
step by $i$, which increases by one after each asset insertion.
Before composing the sequence, EditPlanner generates guidance $G_{s,i}$
for each asset from the sequence goal and asset captions.
PRProducer performs the following steps to construct each sequence:
\textbf{1)} Based on the current asset $a_{s,i}$ and observation
$\mathcal{C}_{s,i}=(M_{s,i},R_{s,i},G_{s,i})$,
PREditor operates in $\mathcal{X}_{\mathrm{insert}}$ mode to predict
the tool calls $x_{s,i}$ for asset integration.
Here, $R_{s,i}$ and $M_{s,i}$ denote the current rendered video and metadata.
\textbf{2)} ToolExecutor executes $x_{s,i}$ to incorporate
the asset into the sequence and returns the updated metadata and render,
after which the insertion index becomes $i+1$. These two steps repeat
until all assets and completed child sequences have been integrated.
The resulting sequence is then available for insertion into its parent,
and the procedure continues along the hierarchy until all assets and
child sequences have been integrated into the final video project.

\subsection{AssetCollector}
\label{sec:method_collector}
AssetCollector turns the user instruction into a structured plan for
asset acquisition and sequence construction. A large, open-source
pretrained LLM identifies the relevant visual concepts and, through a
task-specific prompt, specifies \textbf{1)} the nested sequence hierarchy,
\textbf{2)} the assets and child sequences assigned to each sequence and
their insertion order, and \textbf{3)} each asset's compositional role
and acquisition requirements. Roles include background, decoration,
subject, and text; acquisition requirements are expressed as retrieval
queries or generation prompts. The role describes an asset's function
in the composition rather than its media type.

Following this plan, AssetCollector gathers the required assets and
pairs them with captions describing their content. Text content is
provided directly in the plan. The resulting sequence goals, ordered
assets, and captions form the input to EditPlanner.
Appendix~\ref{sec:supp_planner} details the planning prompts and asset
acquisition procedure.

\begin{table*}[t]
\centering
\footnotesize
\caption{VLM and human evaluation of video creation from user instructions.
All scores range from 1 to 9.}
\label{tab:benchmark}
\setlength{\tabcolsep}{3pt}
\renewcommand{\arraystretch}{1.06}
\resizebox{\textwidth}{!}{%
\begin{tabular}{l|cc|cc|cc|cc|cc|cc|cc}
\toprule
\textbf{Metric} & \multicolumn{2}{c|}{\textbf{Ours}} & \multicolumn{2}{c|}{\shortstack{Ours +\\DS Editor~\cite{deepseek2026v41}}} & \multicolumn{2}{c|}{\shortstack{Qwen-MM-\\Edit~\cite{qwenmmplugins}}} & \multicolumn{2}{c|}{\shortstack{MoneyPrinter\\Turbo~\cite{moneyprinterturbo}}} & \multicolumn{2}{c|}{\shortstack{VideoAgent\\\cite{zhou2026videoagent}}} & \multicolumn{2}{c|}{\shortstack{Wan3.0\\\cite{wan2026wan30}}} & \multicolumn{2}{c}{\shortstack{MiniMax H3\\\cite{minimax2026h3}}} \\
\cmidrule(lr){2-15}
 & \textbf{VLM} & \textbf{Human} & \textbf{VLM} & \textbf{Human} & \textbf{VLM} & \textbf{Human} & \textbf{VLM} & \textbf{Human} & \textbf{VLM} & \textbf{Human} & \textbf{VLM} & \textbf{Human} & \textbf{VLM} & \textbf{Human} \\
\midrule
\textbf{Timing} & \textbf{8.16} & \textbf{7.42} & 5.42 & 6.07 & 7.95 & 7.24 & 3.44 & 1.73 & 7.82 & 6.83 & \underline{8.01} & \underline{7.26} & 7.59 & 6.72 \\
\textbf{Layout} & \textbf{8.23} & \textbf{7.14} & 6.06 & 4.14 & \underline{8.19} & 6.42 & 6.13 & 2.26 & 8.00 & 5.91 & 8.14 & \underline{6.59} & 7.47 & 6.33 \\
\textbf{Visual Richness} & \textbf{7.74} & \textbf{7.42} & 5.81 & 4.69 & \underline{7.42} & 6.25 & 4.48 & 1.32 & 5.87 & 5.48 & 7.15 & \underline{7.03} & 6.66 & 6.17 \\
\textbf{Transition} & \textbf{7.69} & \textbf{7.78} & 4.89 & 2.98 & 5.84 & 5.78 & 4.70 & 4.13 & 5.51 & 5.48 & 6.06 & \underline{5.95} & \underline{6.07} & 5.89 \\
\textbf{Realism} & \textbf{7.85} & \textbf{7.65} & 7.18 & 7.29 & \underline{7.81} & \underline{7.41} & 6.82 & 5.83 & 7.55 & 7.30 & 6.03 & 5.77 & 6.85 & 5.76 \\
\midrule
\textbf{Avg.} & \textbf{7.94} & \textbf{7.48} & 5.87 & 5.03 & \underline{7.44} & \underline{6.62} & 5.11 & 3.05 & 6.95 & 6.20 & 7.08 & 6.52 & 6.93 & 6.17 \\
\bottomrule
\end{tabular}%
}
\end{table*}

\subsection{EditPlanner}
\label{sec:method_planner}
EditPlanner translates the sequence goal and asset captions into guidance
for individual inputs. For a sequence $s$ with $n_s$ ordered inputs,
this planning stage is expressed as

\begin{equation}
 (G_{s,1},\ldots,G_{s,n_s})
 =f_{\mathrm{guide}}\!\left(q_s,(c_{s,1},\ldots,c_{s,n_s})\right),
 \label{eq:method_guidance}
\end{equation}
where $q_s$ denotes the sequence goal and $c_{s,i}$ is the caption of
an asset or a child sequence. The guidance $G_{s,i}$ specifies
the intended editing result for the corresponding input, covering its
function, temporal placement, spatial layout, clip relations, and effect
behavior. By considering all input captions together, EditPlanner
coordinates the intended contributions of the assets within the sequence.

\begin{figure}[t]
    \centering
    \includegraphics[width=\linewidth]{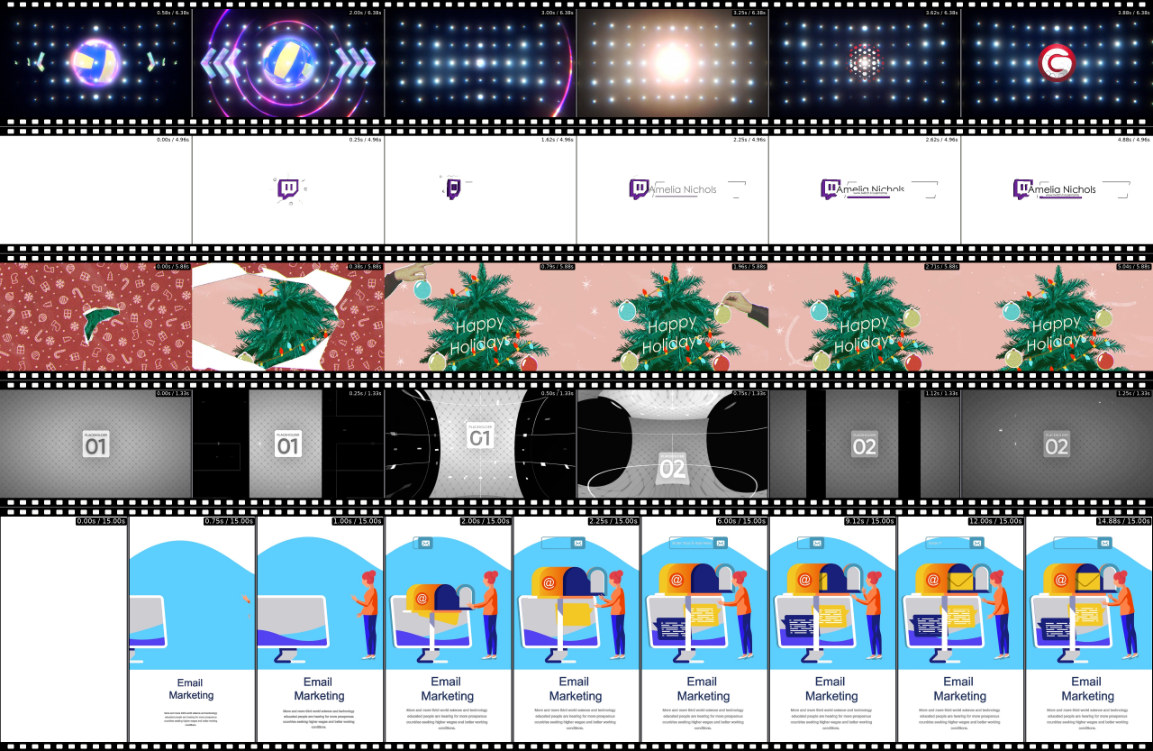}
    \caption{Qualitative results on the video composition task using CreativePR.
    Our method produces visually appealing compositions across diverse editing
    tasks, including, from top to bottom, intros and logo reveals, lower third, title,
    transition, and slideshow.}
    \label{fig:sequence_showcase}
\end{figure}

\subsection{PREditor}
\label{sec:method_editor}
PREditor uses the current asset, its guidance, and the current rendered
video and metadata to predict the tool calls that realize the editing
intent. Separating editing intent from executable operations allows
EditPlanner to coordinate assets at the sequence level and PREditor to
determine concrete parameters from the current composition.
We train the tool-call predictor using supervised fine-tuning.

\paragraph{Supervised Fine-Tuning Stage.}
To jointly process rendered video, metadata, and editing guidance,
we build PREditor upon a pretrained vision--language model and
fine-tune it with the following objective:
\begin{equation}
 \mathcal{L}_{\mathrm{SFT}}
 =-\mathbb{E}_{(a,\mathcal{C},x)\sim\mathcal{D}}
 \sum_{t=1}^{|x|}\log p_{\theta}(x_t\mid x_{<t},a,\mathcal{C}),
 \label{eq:method_sft}
\end{equation}
where $\mathcal{D}$ contains the training tuples
$(a,\mathcal{C},x)$ constructed in the dataset section, and $\theta$
denotes the model parameters. The observation $\mathcal{C}$ includes the
step guidance together with the current metadata and render. Learning
to predict the target tool calls teaches the model to translate the
guidance into spatial, temporal, and appearance edits within the sequence.

\subsection{ToolExecutor}
\label{sec:method_executor}
ToolExecutor implements the editing operations predicted by PREditor.
We build a simulator that follows the Premiere Pro tool-call interface,
updates the project metadata according to each operation, and renders
the video from the updated representation.
Specifically, we implement standard operations for canvas settings,
sequences, tracks, timeline editing, motion, opacity, and other clip
attributes. We also provide approximate implementations of a range of
special effects available as Premiere Pro presets. The model-facing
interface defines \numeditingtools{} editing tools. Implementation scope
and the complete tool definitions are provided in
Appendix~\ref{sec:supp_tool_tables}.

\section{Experiments}
\label{sec:experiments}

\subsection{Experimental Setup}
\label{sec:experimental_setup}
\begin{table}[!b]
\centering
\small
\caption{Evaluation scores for video composition using the CreativePR dataset.
All scores range from 0 to 1.}
\label{tab:composition}
\setlength{\tabcolsep}{5pt}
\renewcommand{\arraystretch}{1.03}
\resizebox{\columnwidth}{!}{%
\begin{tabular}{l|ccccc}
\toprule
Method & Timing & Layout & Effect & Relation & Avg.$\uparrow$ \\
\midrule
\textbf{Ours} & \textbf{0.8507} & \textbf{0.7224} & \textbf{0.6135} & \textbf{0.8238} & \textbf{0.7526} \\
Ours + DS Editor~\cite{deepseek2026v41} & \underline{0.7589} & 0.3718 & \underline{0.1987} & \underline{0.4410} & \underline{0.4426} \\
Qwen-MM-Edit~\cite{qwenmmplugins} & 0.4081 & \underline{0.4229} & 0.0997 & 0.2673 & 0.2995 \\
\bottomrule
\end{tabular}%
}
\end{table}

\begin{table*}[t]
\centering
\small
\caption{Ablation studies on video creation and composition.}
\label{tab:ablation}
\setlength{\tabcolsep}{5pt}
\renewcommand{\arraystretch}{1.03}
\begin{minipage}[t]{0.53\textwidth}
\centering
\textbf{Video Creation}
\par\smallskip
\resizebox{\linewidth}{!}{%
\begin{tabular}{l|cccccc}
\toprule
Method & Timing & Transition & Layout & Richness & Realism & Avg.$\uparrow$ \\
\midrule
\textbf{Ours} & \textbf{8.161} & \textbf{7.692} & \textbf{8.232} & \textbf{7.743} & \textbf{7.850} & \textbf{7.935} \\
Ours w/o guidance & 5.998 & 5.077 & 6.387 & 5.606 & 7.362 & 6.086 \\
Ours w/o $M$ & \underline{6.239} & \underline{7.050} & \underline{6.435} & \underline{5.930} & \underline{7.431} & \underline{6.617} \\
\bottomrule
\end{tabular}%
}
\end{minipage}
\hfill
\begin{minipage}[t]{0.45\textwidth}
\centering
\textbf{Composition}
\par\smallskip
\resizebox{\linewidth}{!}{%
\begin{tabular}{l|ccccc}
\toprule
Method & Timing & Layout & Effect & Relation & Avg.$\uparrow$ \\
\midrule
\textbf{Ours} & \textbf{0.8507} & \textbf{0.7224} & \textbf{0.6135} & \textbf{0.8238} & \textbf{0.7526} \\
Ours w/o guidance & \underline{0.7872} & \underline{0.6041} & 0.2684 & \underline{0.7783} & \underline{0.6095} \\
Ours w/o $M$ & 0.6559 & 0.5785 & \underline{0.4906} & 0.4722 & 0.5493 \\
\bottomrule
\end{tabular}%
}
\end{minipage}
\end{table*}

\paragraph{Implementation Details.}
We implement PREditor based on Qwen3.5-9B~\cite{qwen2026qwen35} and train it on 64 HW910 NPUs. LoRA~\cite{hu2021lora} is applied to the linear layers of the language
model, with rank 8, scaling factor 32, and dropout 0.05, while the visual
encoder and alignment module are frozen. During supervised fine-tuning,
we train PREditor on the insertion dataset for 6,830 steps, with a batch
size of 64 and a learning rate of $10^{-4}$ with cosine decay.
We use DeepSeek-V4.1~\cite{deepseek2026v41} for asset planning in AssetCollector and for guidance
generation in EditPlanner.

\paragraph{Evaluation Details.}
We evaluate our method in the following settings.
\textbf{1)} We first assess its ability to directly translate user
intentions into finished videos using 200 user queries. The compared
methods include the Video Edit skill from
Qwen-MM-Plugins~\cite{qwenmmplugins}, which composes videos through
HyperFrames~\cite{hyperframes} and is denoted as Qwen-MM-Edit.
This skill-based baseline uses DeepSeek-V4.1~\cite{deepseek2026v41}
as its language-model backbone.
We also compare with MoneyPrinterTurbo~\cite{moneyprinterturbo} and
VideoAgent~\cite{zhou2026videoagent}, which collect and assemble media
assets, and the video generation models Wan3.0~\cite{wan2026wan30} and
MiniMax H3~\cite{minimax2026h3}. We further include a variant of our system
that replaces PREditor with DeepSeek-V4.1, denoted as Ours + DS Editor.
We evaluate generated videos using VLMs across five dimensions: \textbf{timing},
\textbf{layout}, \textbf{visual richness}, \textbf{transition quality}, and \textbf{realism}.
Moreover, we conduct a user study to evaluate these dimensions.
\textbf{2)} We further evaluate editing capability given source assets
and editing guidance. We construct a held-out test set of 841 sequences
from 116 CreativePR projects, covering slideshow, title, lower third,
intros and logo reveals, and transition tasks. We compare with Qwen-MM-Edit and Ours + DS Editor, both of which
produce editable timelines. Evaluation measures agreement with the
ground-truth timeline in \textbf{timing}, \textbf{layout},
\textbf{effects}, and \textbf{clip relations}.

\subsection{Video Creation and Composition}
\label{sec:video_creation_comparison}
We first evaluate our method's ability to directly translate user
intentions into finished videos.
In Table~\ref{tab:benchmark}, MoneyPrinterTurbo and VideoAgent are constrained by coarse-grained
editing operations and rank among the lowest in visual richness and
transition quality. Text-to-video methods achieve competitive timing and
layout scores, but exhibit lower realism and do not produce editable
timelines. The skill-based baseline Qwen-MM-Edit benefits from its
backbone's code-generation capabilities and achieves strong overall
results, but trails our method in visual richness and transition quality. Our method achieves the highest average score, balancing strong timing,
layout, and realism with leading visual richness and transition quality
through fine-grained editing operations and Premiere Pro's rich effect presets.
Notably, despite identical assets and guidance, Ours + DS Editor performs
substantially worse, highlighting the value of training for accurate
guidance interpretation and tool use.
In both cases in Fig.~\ref{fig:video_creation_showcase}, our method uses
animated mask effects to produce smooth scene transitions, whereas the
baseline examples show abrupt cuts or brief flashes. In the wedding
finale (top), decorative typography and balanced text and logo placement
create a harmonious layout, while falling petals add visual richness.
Qwen-MM-Edit and VideoAgent exhibit less cohesive layouts, while Wan3
provides fewer decorative details. These examples highlight our method's
ability to coordinate temporal effects, spatial layout, and decorative
elements into cohesive video compositions.

Next, we assess editing performance with given assets and editing guidance.
Table~\ref{tab:composition} shows that our method achieves the closest
agreement with the ground-truth edits, particularly in the correct
application of effects, while Ours + DS Editor and Qwen-MM-Edit are less
accurate in configuring basic clip attributes, such as timing and layout,
and struggle to apply the appropriate effects. Learning from the operation
traces in CreativePR
helps PREditor predict the tool calls and parameters required for
these editing operations. Fig.~\ref{fig:sequence_showcase} presents
results across different tasks, illustrating the model's ability to
translate editing goals into coordinated compositions.

\subsection{Ablation Study}
\label{sec:ablation_study}

Table~\ref{tab:ablation} evaluates two variants: without step-level
guidance (w/o guidance) and without metadata (w/o $M$). In the first variant, we remove the per-step
semantic plan while retaining the overall sequence goal and the remaining
inputs.
The w/o $M$ variant evaluates the role of the current sequence structure and
clip attributes in guiding subsequent edits.

As shown in Table~\ref{tab:ablation}, both variants underperform the full
model. Without guidance, the model struggles to infer the intended visual
role of each asset, resulting in a substantial performance drop on video
creation and a marked decline in effect agreement on composition.
Without metadata, the model lacks sufficient awareness of the other
elements in the sequence and exhibits an even larger overall performance
drop on composition, where each inserted asset must be precisely
coordinated with existing clips. These results indicate that both guidance
and metadata are essential for achieving strong editing performance and
visually coherent results.

\section{Conclusion}
\label{sec:conclusion}

Video creation requires substantial professional
expertise and manual effort, making it difficult for non-specialists to
turn their ideas into finished videos. To lower this barrier, we introduce
PRProducer, an automated video creation system that translates user
intentions into editable PRPROJ-format projects. AssetCollector collects relevant assets and organizes them into a sequence
hierarchy. EditPlanner then generates step-level guidance from the overall
goal and asset captions. PREditor and ToolExecutor predict and execute
tool calls to configure the assets' timing, spatial layout,
and animated effects. To equip PREditor with the required tool-use
capabilities, we construct CreativePR, a large-scale dataset of video
projects with editing traces and step-level guidance annotations, teaching
the model to translate editing intentions into concrete operations. Extensive experiments validate PRProducer's effectiveness
across diverse video creation and composition tasks, enabling
non-specialists to create high-quality, fully editable videos.

{
    \small
    \bibliographystyle{ieeenat_fullname}
    \bibliography{main}
}

\clearpage
\onecolumn
\raggedbottom
\appendix
\renewcommand{\thesection}{\Alph{section}}
\renewcommand{\thetable}{\Roman{table}}
\renewcommand{\thefigure}{\Roman{figure}}
\setcounter{table}{0}
\setcounter{figure}{0}
\setcounter{topnumber}{10}
\setcounter{totalnumber}{10}
\renewcommand{\topfraction}{0.95}
\renewcommand{\textfraction}{0.05}
\makeatletter
\setlength{\@fptop}{0pt}
\setlength{\@fpsep}{12pt}
\setlength{\@fpbot}{0pt plus 1fil}
\makeatother
\section{More Details of CreativePR}
\label{sec:supp_metadata}
This section details the construction of CreativePR, including the
project metadata, template completion, the reduction of nested
sequences, the conversion from metadata to tool calls, and the guidance
annotation.

\subsection{Project Representation and Metadata}
\label{sec:supp_representation}
Figure~\ref{fig:supp_metadata_example} illustrates the project
representation with expanded attributes and empty tracks, linking the selected clip's
metadata to its geometry in the rendered composition.

\begingroup
\setlength{\intextsep}{6pt}
\begin{figure}[!t]
\centering
\includegraphics[width=\linewidth]{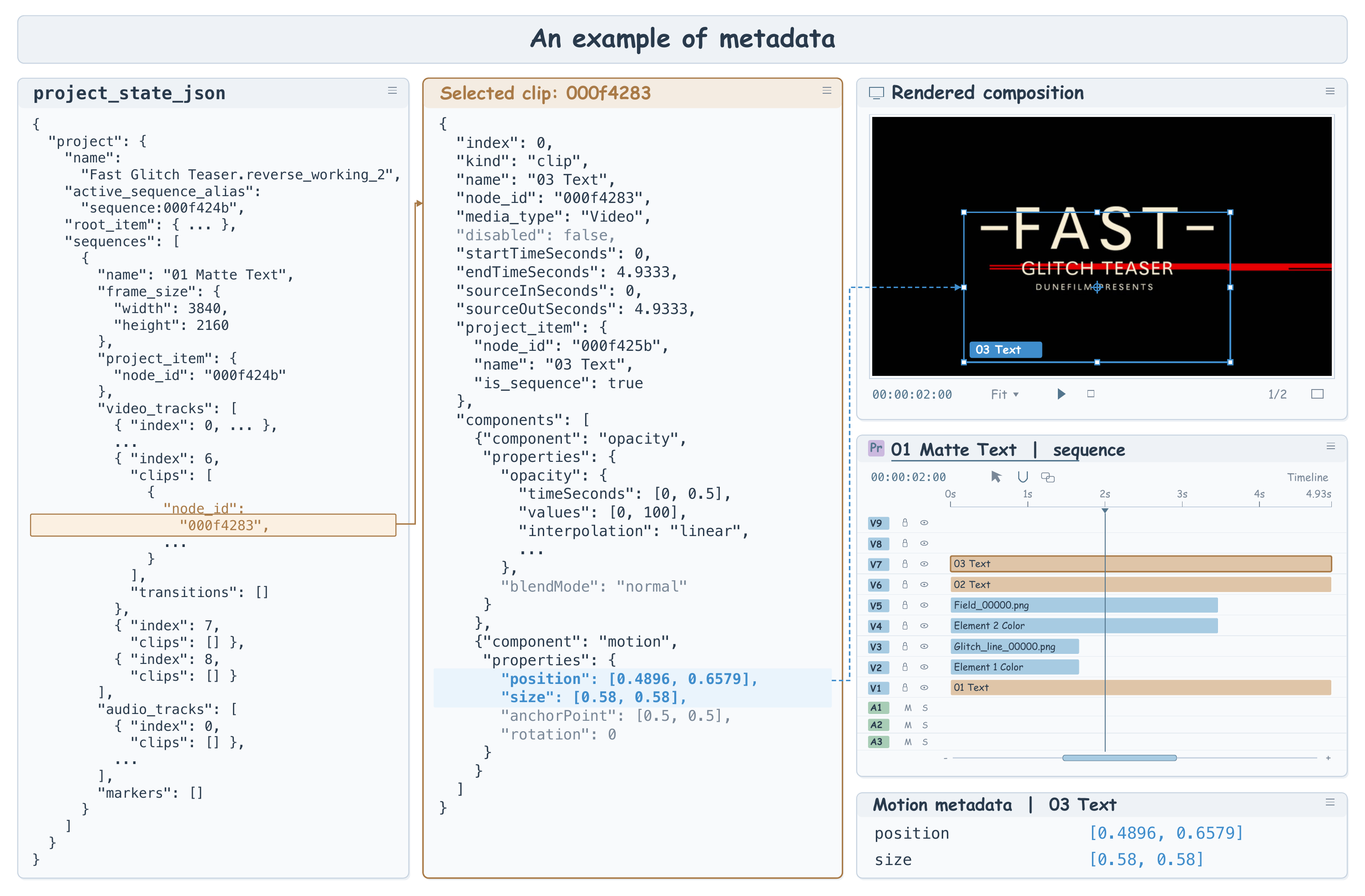}
\caption{An example of CreativePR metadata. The project and sequence
structure (left) links to the selected clip's expanded attributes (middle).
Its normalized position and size define the selection box in the rendered
composition (right), with the timeline showing its track placement.}
\label{fig:supp_metadata_example}
\end{figure}
\endgroup

Table~\ref{tab:supp_clip_types} summarizes the source and clip types.
Table~\ref{tab:supp_metadata_fields} describes the main exported fields
and their normalized meanings.
The metadata and the tool interface share one schema: each editable
attribute in the metadata has a tool parameter with the same name and
value domain (Sec.~\ref{sec:supp_conversion}), so a reconstruction step can be
written directly as tool calls that set these attributes.

\begin{longtable}{|P{0.22\textwidth}|P{0.73\textwidth}|}
\caption{Source and clip types in the project representation.}
\label{tab:supp_clip_types}\\
\hline \textbf{Type} & \textbf{Description and use} \\
\hline\endfirsthead
\multicolumn{2}{l}{\small Table~\thetable\ continued.}\\
\hline \textbf{Type} & \textbf{Description and use} \\\hline\endhead
\endfoot
Video & Time-varying footage with source in/out points; it may contain linked audio. \\\hline
Image & A still raster placed for an explicit timeline duration. Its complete raster can include transparent padding. \\\hline
Audio & A sound clip on an audio track, with its own source interval and timeline placement. \\\hline
Text / graphic & A source-less graphic clip containing text layers, or an artistic text image handled as raster media. These two representations are distinguished during conversion. \\\hline
Color matte & A generated constant-color source; the reconstruction pipeline can materialize it as a deterministic raster asset. \\\hline
Adjustment layer & A generated clip whose components modify the composite beneath it. \\\hline
Nested sequence & A clip that references a child sequence. The child can remain editable as a composition while its completed render supplies the visual source representation for insertion. \\\hline
\end{longtable}

\begingroup\small
\begin{longtable}{|P{0.21\textwidth}|P{0.74\textwidth}|}
\caption{Basic project information and attributes of the project hierarchy.
Labels denote native fields or semantic properties derived during conversion.
Coordinate and clock conventions are defined in Sec.~\ref{sec:supp_tool_tables}.}
\label{tab:supp_metadata_fields}\\
\hline \textbf{Attribute} & \textbf{Description} \\\hline\endfirsthead
\multicolumn{2}{l}{\small Table~\thetable\ continued.}\\
\hline \textbf{Attribute} & \textbf{Description} \\\hline\endhead
\endfoot
\multicolumn{2}{|l|}{\textbf{1. Attributes of the Project}}\\\hline
\texttt{name} & The name of the project. \\
\texttt{path} & The provenance path of the project file. \\
\texttt{root\_item} & The project-item hierarchy containing bins and reusable sources. \\
\texttt{sequences} & The sequence definitions contained in the project. \\
\hline
\multicolumn{2}{|l|}{\textbf{2. Attributes of a Project Item}}\\\hline
\texttt{node\_id} & The identity of a reusable source item, distinct from the identity of a timeline clip. \\
\texttt{media\_path} & The file path of a media source, when available. \\
\texttt{is\_sequence} & A boolean flag indicating whether the source item references a sequence. \\
\hline
\multicolumn{2}{|l|}{\textbf{3. Attributes of a Sequence}}\\\hline
\texttt{sequence\_id} & The native identity of the sequence. \\
\texttt{name} & The display name of the sequence. \\
\texttt{frame\_size} & The canvas dimensions in pixels, with pixel-aspect information when available. \\
\texttt{Frame rate} & The number of frames per second, resolved from sequence or export settings. \\
\texttt{Duration} & The timeline extent in seconds, resolved from sequence settings or clip intervals. \\
\texttt{video\_tracks} & The video tracks in the sequence, ordered by track index. \\
\texttt{audio\_tracks} & The audio tracks in the sequence, indexed independently of video tracks. \\
\texttt{markers} & Optional sequence annotations with names and time intervals. \\
\hline
\multicolumn{2}{|l|}{\textbf{4. Attributes of a Track}}\\\hline
\texttt{index} & The zero-based index within the video or audio track collection. \\
\texttt{clips} & The clip instances placed on this track. \\
\texttt{transitions} & The separately recorded transitions associated with this track. \\
\hline
\multicolumn{2}{|l|}{\textbf{5. Attributes of a Clip}}\\\hline
\texttt{node\_id} & The identity of this timeline clip instance. \\
\texttt{name} & The display name of this clip instance. \\
\texttt{project\_item} & The reusable source item referenced by this clip. \\
\texttt{components} & The component collection attached to a clip, including Motion, Opacity, and additional effects. \\
\texttt{start} & The start of the clip on the destination sequence timeline. \\
\texttt{end} & The end of the clip on the destination sequence timeline. \\
\texttt{in\_point} & The beginning of the selected source-media interval. \\
\texttt{out\_point} & The end of the selected source-media interval. \\
\texttt{duration} & The clip duration, checked against its timeline and source intervals. \\
\texttt{disabled} & A boolean flag indicating whether this clip instance is disabled. \\
\texttt{Playback direction} & Whether the source plays forward or in reverse, when recorded. \\
\texttt{Time remapping} & The mapping between timeline and source time, when recorded. \\
\hline
\multicolumn{2}{|l|}{\textbf{6. Attributes of Motion}}\\\hline
\texttt{Position} & The location of the clip in its declared coordinate space. \\
\texttt{Anchor point} & The pivot used to apply spatial transformations. \\
\texttt{Scale} & The native scaling factor, folded into the normalized size during conversion. \\
\texttt{Rotation} & The orientation of the clip. \\
\texttt{size} & The unrotated displayed width and height divided by the canvas dimensions, with scale folded in. \\
\texttt{referenceSize} & The unscaled source width and height divided by the canvas dimensions. \\
\hline
\multicolumn{2}{|l|}{\textbf{7. Attributes of Opacity}}\\\hline
\texttt{Opacity} & The visibility of the clip. \\
\texttt{Blend mode} & The rule used to composite the clip with lower tracks. \\
\hline
\multicolumn{2}{|l|}{\textbf{8. Attributes of an Effect Component}}\\\hline
\texttt{match\_name} & The stable native identifier of the component. \\
\texttt{display\_name} & The readable name of the component. \\
\texttt{properties} & The parameter records of the component, including native indices and values. \\
\texttt{value} & The static value of an individual parameter; its type depends on the parameter. \\
\hline
\multicolumn{2}{|l|}{\textbf{9. Attributes of an Animated Property}}\\\hline
\texttt{keyframes} & Native keyframe records with times, values, and available interpolation information. \\
\texttt{timeSeconds} & The absolute keyframe times in seconds on the active sequence timeline. \\
\texttt{values} & The corresponding keyframe values, with one entry per timestamp. \\
\hline
\multicolumn{2}{|l|}{\textbf{10. Attributes of a Text Document}}\\\hline
\texttt{text} & The textual content; required in the compact text document. \\
\texttt{fontName} & The supplied font identity. \\
\texttt{fontSize} & The text size under the text-document convention. \\
\texttt{fillColor} & The text fill color in RGB hexadecimal format. \\
\texttt{tracking} & The character spacing. \\
\texttt{alignment} & The text alignment. \\
\texttt{textMode} & The point-text or paragraph-text mode. \\
\hline
\end{longtable}
\endgroup

Table~\ref{tab:supp_common_effects} summarizes six commonly used effects
and their principal parameters. These parameters are identical to the
arguments of the corresponding effect tools in Table~\ref{tab:supp_tools}.

\begingroup\small
\begin{longtable}{|P{0.235\textwidth}|P{0.715\textwidth}|}
\caption{Common editing effects and their principal parameters. Parameter
names follow the tool interface; complete definitions are provided in
Table~\ref{tab:supp_tools}.}
\label{tab:supp_common_effects}\\
\hline \textbf{Parameter} & \textbf{Description} \\\hline\endfirsthead
\multicolumn{2}{l}{\small Table~\thetable\ continued.}\\
\hline \textbf{Parameter} & \textbf{Description} \\\hline\endhead
\endfoot
\multicolumn{2}{|l|}{\textbf{1. Gaussian Blur}: blurs the clip to soften details or create a blur-to-sharp reveal.}\\\hline
\texttt{blurriness} & The amount of blur applied to the clip. \\
\texttt{blurDimensions} & The axes along which the blur is applied: horizontal, vertical, or both. \\
\hline
\multicolumn{2}{|l|}{\textbf{2. Drop Shadow}: adds a shadow behind the clip to separate it from the background.}\\\hline
\texttt{shadowColor} & The color of the shadow in RGB hexadecimal format. \\
\texttt{opacity} & The visibility of the shadow. \\
\texttt{direction} & The angle at which the shadow is cast, in degrees. \\
\texttt{distance} & The offset between the clip and its shadow. \\
\texttt{softness} & The blur applied to the shadow edge. \\
\texttt{shadowOnly} & A boolean flag indicating whether only the shadow is rendered. \\
\hline
\multicolumn{2}{|l|}{\textbf{3. Crop}: removes regions along the edges of the clip.}\\\hline
\texttt{left} & The amount cropped from the left edge. \\
\texttt{top} & The amount cropped from the top edge. \\
\texttt{right} & The amount cropped from the right edge. \\
\texttt{bottom} & The amount cropped from the bottom edge. \\
\texttt{edgeFeather} & The softness of the crop boundary. \\
\hline
\multicolumn{2}{|l|}{\textbf{4. Mirror}: reflects the clip about a specified axis.}\\\hline
\texttt{reflectionCenter} & The point through which the reflection axis passes. \\
\texttt{reflectionAngle} & The orientation of the reflection axis, in degrees. \\
\hline
\multicolumn{2}{|l|}{\textbf{5. Linear Wipe}: progressively reveals or conceals the clip along a direction.}\\\hline
\texttt{transitionCompletion} & The progress of the wipe; animating it produces the reveal. \\
\texttt{wipeAngle} & The direction along which the wipe advances, in degrees. \\
\texttt{feather} & The softness of the wipe boundary. \\
\hline
\multicolumn{2}{|l|}{\textbf{6. Track Matte}: uses another clip or video track as a mask for the clip.}\\\hline
\texttt{matteClipAlias} & The clip supplying the matte. \\
\texttt{matteVideoTrackIndex} & The video track supplying the matte, used when no matte clip is given. \\
\texttt{compositeUsing} & Whether the matte alpha (\texttt{matte\_alpha}) or luminance (\texttt{matte\_luma}) determines visibility. \\
\texttt{reverse} & A boolean flag indicating whether the matte is inverted. \\
\hline
\end{longtable}
\endgroup

\subsection{Template Completion}
\label{sec:supp_completion}
Many purchased templates ship with empty media slots that the buyer is
expected to fill with their own footage. Before conversion, we fill
these slots with stock media that match the theme of each template, so
that every project renders as a content-complete video.

\noindent\textbf{Identifying placeholders.}
In a PRPROJ template, a media slot is an empty nested sequence. We start
from the output sequences, i.e., sequences stored in bins whose names
indicate final renders (e.g., \emph{Final}, \emph{Render},
\emph{Export}, \emph{Output}, \emph{Main Comp}), follow nested-sequence
references, and collect every reachable sequence that contains no clip.
Sequences that are reachable only from asset bins (e.g.,
\emph{Assets}, \emph{Footage}) are left untouched. The duration of a slot
is the longest interval over which a parent uses it. Each slot is then
assigned a media type from its name, its bin path, and its frame size:
names containing \emph{video}, \emph{footage}, \emph{shot}, or
\emph{clip} receive a video; \emph{photo}, \emph{image}, \emph{media},
\emph{logo}, or \emph{slide} receive an image, as do unnamed slots of at
least $640\times360$. Slots for screens, device mock-ups, avatars,
icons, and audio, as well as slots smaller than $320\times180$, are
kept empty.

\noindent\textbf{Asset library.}
The replacement media come from a stock library of 1,909 assets
(1,464 images and 445 videos) retrieved from free
stock-media websites. The library is organized into 24 theme packs, such as
\emph{business}, \emph{travel and lifestyle}, \emph{sports and action},
and \emph{abstract background}. Each pack is collected with 7--8
handwritten search queries, restricted to landscape media with a long
edge of at least 1,200 pixels and a short edge of at least 700 pixels.
Logos, icons, maps, diagrams, and screenshots are filtered by title, and
off-theme assets are removed by manual inspection.

\noindent\textbf{Theme matching and insertion.}
Each pack is described by a list of keywords. The theme of a template is
the pack whose keywords best match the template's listing tags,
description, and URL: each matched phrase scores 3 and each matched word
scores 1. When no keyword matches, a default pack for the template
category is used (e.g., \emph{abstract background} for titles and
\emph{business} for intros). For each slot, an asset of the required
type is drawn from the pack; videos must be at least as long as the
slot, and assets are not repeated within a template. The asset is
inserted at the start of the slot sequence, trimmed to the slot
duration, centered, and scaled to cover the slot frame. The completed
project is saved by Premiere Pro and re-exported for the subsequent
processing.
In total, template completion fills 21,143 slots (15,646 images and
5,497 videos) in 2,376 cases, using 1,644 distinct library assets.

\subsection{Reduction of Nested Sequences}
\label{sec:supp_flatten}
Professional projects are organized for human editors, and nesting is
often deep: a single text object may be wrapped in several levels of
nested sequences. Each level adds one more sequence to construct and one
more set of attributes to predict, without changing the rendered result.
To reduce training complexity and avoid unnecessary training cost, we
flatten such nesting before constructing trajectories.

\noindent\textbf{Selecting objects to flatten.}
Sequences are processed in dependency order, from the innermost child
to its parents, and each nested clip instance is handled separately.
An instance is flattened when its child sequence contains a single text
or visual clip and no audio. Children with several clips remain nested
composite sources. A child sequence is removed once no instance
references it.

\noindent\textbf{Composing attributes.}
The inner clip is replaced by a clip on the parent track whose
attributes compose those of the two levels.
\emph{Timing.} Let the outer clip occupy parent time $[s_o,e_o)$ and
select child time $[u_o,v_o)$, and let the inner clip occupy child time
$[s_i,e_i)$ and select source time $[u_i,v_i)$. The visible part of the
inner clip is
\begin{equation}
 a=\max(u_o,s_i),\qquad b=\min(v_o,e_i),\label{eq:supp_visible}
\end{equation}
and, for $b>a$, the merged clip has parent and source intervals
\begin{align}
 [s',e')&=[s_o+a-u_o,\ s_o+b-u_o),\\
 [u',v')&=[u_i+a-s_i,\ u_i+b-s_i).\label{eq:supp_merge}
\end{align}
Keyframe times of the inner clip are shifted by $s_o-u_o$ to the parent
timeline.
\emph{Space.} Let $T_i$ map the inner clip to the child canvas and $T_o$
map the child canvas to the parent canvas, each composed of position,
anchor, scale, and rotation. The merged transform is
\begin{equation}
 T'=T_o\circ T_i,\label{eq:supp_space}
\end{equation}
re-expressed as position, scale, and rotation relative to the parent
canvas. The child-canvas boundary is kept as a crop on the merged clip.
\emph{Appearance.} Opacities multiply, $\alpha'=\alpha_o\alpha_i$; the
blend mode, effects, and a parent-track matte are carried over to the
merged clip. Instances whose attributes cannot be composed in this
form, such as speed changes, animation on both levels, or transitions
inside the child, remain nested.
In total, flattening is applied to 95,637 nested sequence instances.

\subsection{From Metadata to Tool-Use Trajectories}
\label{sec:supp_conversion}
We construct reconstruction operations from the extracted metadata and
then express them with the model-facing tools. The
dependency order ensures that a child sequence is available before a
parent clip references it. Within a sequence, video tracks are traversed
from lower to higher indices, and clips within each track are ordered by
timeline start and their original index. Audio is handled separately
after the video content.

For each clip, the converter emits an insertion operation followed by
the motion, opacity, text, and effect operations owned by that clip.
Separately recorded transitions have their own records. Native
component snapshots are mapped to typed effect tools when a definition
exists, with a generic effect-creation fallback for long-tail components.
The model-facing adapters resolve implicit operands, normalize geometry,
and express animation keyframes in absolute sequence seconds.
Visual assets are inserted using \api{create_clip_from_project_item}
with \api{trackType} set to \api{video}; audio assets use the same tool
with \api{trackType} set to \api{audio}. Editable text is inserted using
\api{insert_text_clip}.

\noindent\textbf{Tool-call interface.}
We define 46 model-facing operations: 35 effect tools, six operations
for insertion, text, motion, opacity, and generic component creation,
and five independent transition operations. Each call names an
operation and supplies its arguments; the active sequence and current
asset or clip are bound by the application. The optional
\api{clipAlias} explicitly identifies a target clip.
Table~\ref{tab:supp_types} summarizes shared parameter types and units,
and Table~\ref{tab:supp_tools} lists the operations and their arguments.

As in Stage III of Sec.~\ref{sec:data_construction}, an insertion and its
owned follow-up calls form one asset-insertion sample.
Before applying them, we save the current metadata $M_{s,i}$ and render
$R_{s,i}$. The calls produce the next state. Guidance is attached after
the relevant state and target have been reconstructed, yielding
\begin{equation}
 \mathcal D_{s,i}=\bigl(a_{s,i},(M_{s,i},R_{s,i},G_{s,i}),x_{s,i}\bigr).
\end{equation}

\begin{algorithm}[htbp]
\caption{Conversion of project metadata into insertion samples}
\label{alg:supp_calls}
\begin{algorithmic}[1]
\Require Normalized project metadata $\mathcal P$ and acquired source assets
\Ensure Reconstruction trajectory and supervised insertion samples $\mathcal D$
\State Index source items, sequences, and dependency references
\State Flatten single-object nested sequences (Sec.~\ref{sec:supp_flatten})
\State $\mathcal D\gets[\ ]$
\For{sequence $s$ in child-before-parent order}
  \State Construct/activate $s$ and ensure its required tracks
  \State Initialize its reconstruction state
  \For{video track in increasing index order, then each audio track}
    \For{clip $c$ ordered by (timeline start, original index)}
      \State Resolve the source media, text, or completed child sequence
      \State $x\gets$ insertion call for $c$
      \State Append the clip's text, motion, opacity, and component calls to $x$
      \State Map snapshots to typed tools or the generic component fallback
      \State Normalize source intervals, geometry, identifiers, and keyframe clocks
      \State Save $(a,M,R,x)$ before applying $x$
      \State Apply $x$ and record the updated reconstruction/render
      \State Attach or regenerate the corresponding guidance $G$
      \State Append $(a,(M,R,G),x)$ to $\mathcal D$
    \EndFor
    \State Preserve separately recorded track-transition operations
  \EndFor
  \State Mark the completed sequence as available to its parents
\EndFor
\State \Return $\mathcal D$
\end{algorithmic}
\end{algorithm}

\subsection{Guidance Annotation}
\label{sec:supp_annotation}
This section details the guidance annotation of Stage~III in
Sec.~\ref{sec:data_construction}: salient-frame captioning, sequence function, engineering
evidence, and the five-field guidance.

\noindent\textbf{Visual-saliency frame sampling.}
Each source video, sequence render, and intermediate render of
duration $T$ seconds is scanned at a width of 320 pixels and
\begin{equation}
 f_s=\min\bigl(8,\max(0.25,\,320/T)\bigr)
\end{equation}
frames per second. For scanned
frame $t$, we compute four normalized change signals: the absolute
difference to the previous frame $d_1$, the absolute difference to the
frame $0.5$\,s earlier $d_2$, the change of the edge map $d_e$, and the
change of mean brightness $d_b$. Each signal is rescaled to $[0,1]$ by
its 10th and 95th percentiles, and the saliency score is
\begin{equation}
 \sigma_t=0.30\,d_1+0.40\,d_2+0.20\,d_e+0.10\,d_b,
\end{equation}
smoothed by the kernel $[0.2,0.6,0.2]$. From a budget of 16 frames we
always keep the first and last frames and four uniform anchors at
$kT/5$. We then add up to four change peaks, i.e., local maxima of
$\sigma$ above its 60th percentile and at least $0.65$\,s apart, and
one frame $0.25$\,s before and after each of the three strongest peaks.
Remaining slots are filled with high-saliency frames at least $0.18$\,s
apart. Selected frames are exported at a width of 640 pixels together
with their timestamps. Still images are represented by a single frame,
with transparency shown on a checkerboard.

\noindent\textbf{Captioning.}
A VLM receives the selected frames, each labeled with its timestamp,
and returns an overall description and a list of temporal segments
(Fig.~\ref{fig:supp_caption_prompt}). The prompt asks for the position,
motion direction, scale, rotation, opacity, masking, and text of the
visible elements, with time ranges taken from the given timestamps.

\noindent\textbf{Sequence function and engineering evidence.}
A language model reads the sequence hierarchy, the root sequences, and
the captions, and describes the function of each sequence within the
project and how its nested sequences are used by their parents. The
engineering evidence of each clip is parsed from the metadata: its
source type and caption, track, timeline interval and source in/out
points, the composed spatial states of its subjects at the start,
keyframes, and end, crop and canvas occupancy, effects, and its
overlaps, layering, and matte relations with other clips.

\noindent\textbf{Guidance generation.}
Conditioned on the sequence function, the evidence, and the captions,
the language model writes the five guidance fields for every clip of
the sequence in one call (Fig.~\ref{fig:supp_annotation_prompt}). The
output is constrained by a JSON schema with exactly one entry per clip.
The guidance stays qualitative: numeric values from the evidence are not
copied, so that PREditor must derive concrete parameters from the
guidance and the current composition. Captions and guidance are
generated with Qwen3.8-27B~\cite{qwen2026qwen38} at temperature 0 and
0.1, respectively.

\begin{figure}[!t]
\centering
\begin{promptpanel}{The prompt for salient-frame captioning}
\noindent You are producing a temporally precise visual caption for video-editing supervision. The supplied images are sparse observations from ONE source video. Each image is paired with its source-video timestamp below.\par
\noindent Describe, for each visible element: canvas position and motion direction, scale, rotation, opacity or fade, crop, wipe, mask or blur, and text appearance. Use concrete timestamp ranges from the given timestamps; do not invent sub-frame timing. [...]\par
\noindent Return \{"overall\_description": string, "temporal\_segments": [\{"time\_range": string, "description": string\}]\}\par
\end{promptpanel}
\caption{The query prompt for salient-frame captioning.}
\label{fig:supp_caption_prompt}
\end{figure}

\begin{figure}[!t]
\centering
\begin{promptpanel}{The prompt for guidance annotation}
\noindent Each clip has five fields:\par
\noindent\textcolor{promptgreen}{\(\square\)\enspace \textbf{function}: what the clip contributes to the sequence.}\par
\noindent\textcolor{promptblue}{\(\square\)\enspace \textbf{temporal\_placement}: source trimming and placement.}\par
\noindent\textcolor{promptorange}{\(\square\)\enspace \textbf{spatial\_layout}: position, scale, rotation, anchor, crop, occupancy.}\par
\noindent\textcolor{promptgreen}{\(\square\)\enspace \textbf{clip\_relations}: overlap, ordering, layer/occlusion, matte, linked media.}\par
\noindent\textcolor{promptblue}{\(\square\)\enspace \textbf{effect\_behavior}: non-spatial effects and their temporal behavior.}\par
\noindent Output must remain qualitative: never copy seconds, coordinates, percentages, dimensions, angles, track indices, parameter values, keyframe values, or interpolation codes. [...]\par
\noindent Return \{"sequence\_id": ..., "clip\_annotations": [\{"clip\_id", "function", "temporal\_placement", "spatial\_layout", "clip\_relations", "effect\_behavior"\}]\}\par
\end{promptpanel}
\caption{The query prompt for guidance annotation.}
\label{fig:supp_annotation_prompt}
\end{figure}

\section{More Details of AssetCollector and EditPlanner}
\label{sec:supp_planner}
AssetCollector is designed to collect and organize the assets required by
the user query, and EditPlanner generates the guidance for composing
these assets. This section details their prompts, outputs, and the
asset acquisition procedure.

\par\medskip
\noindent\textbf{Asset Plan.}
Given a user query, AssetCollector prompts a powerful large language model to
produce an asset plan. The plan specifies the nested sequence hierarchy, the ordered
items in each sequence, and the acquisition requirement of every item.
Before writing any query or prompt, the planner fixes a shared
film style so that independently acquired materials form one coherent
video. Table~\ref{tab:supp_plan_fields} lists the attributes of the plan,
and Table~\ref{tab:supp_effect_roles} lists the roles of decorative
effects.

\begingroup\small
\begin{longtable}{|P{0.235\textwidth}|P{0.715\textwidth}|}
\caption{Attributes of the asset plan produced by AssetCollector.}
\label{tab:supp_plan_fields}\\
\hline \textbf{Attribute} & \textbf{Description} \\\hline\endfirsthead
\multicolumn{2}{l}{\small Table~\thetable\ continued.}\\
\hline \textbf{Attribute} & \textbf{Description} \\\hline\endhead
\endfoot
\multicolumn{2}{|l|}{\textbf{1. Attributes of the Film Style}}\\\hline
\texttt{look} & A short phrase describing the footage look shared by every scene. \\
\texttt{palette} & Three to five colors in RGB hexadecimal format. \\
\texttt{title\_style} & The typography style of the scene titles, selected from a font-style catalog. \\
\texttt{title\_color} & The color of the scene titles, selected from the palette. \\
\texttt{brand\_style} & The typography style of the brand name in the finale. \\
\texttt{brand\_color} & The color of the brand name, selected from the palette. \\
\texttt{title\_region} & The screen region of the scene titles: lower-center, lower-left, upper-left, or center. \\
\texttt{effect\_family} & The single family of ambient decoration used across the video. \\
\texttt{finale\_background} & Whether the finale continues the last content shot or uses a dedicated brand backdrop. \\
\hline
\multicolumn{2}{|l|}{\textbf{2. Attributes of a Sequence}}\\\hline
\texttt{sequence\_id} & The locally assigned identity of the sequence. \\
\texttt{sequence\_name} & A short name of the sequence. \\
\texttt{scene\_role} & The role of the sequence: content, finale, or main. \\
\texttt{assets} & The ordered items placed in the sequence. \\
\hline
\multicolumn{2}{|l|}{\textbf{3. Attributes of an Item}}\\\hline
\texttt{asset\_order} & The insertion order of the item, contiguous from one. Visual items run from lower to higher layers and, within a layer, from earlier to later; audio follows. \\
\texttt{type} & The media type: image, video, audio, text, or sequence. \\
\texttt{composition\_role} & The compositional role: background, subject, decoration, or text. \\
\texttt{asset\_class} & Whether the item is semantic content, a decorative effect, a mask, or audio. \\
\texttt{effect\_role} & The role of a decorative effect (Table~\ref{tab:supp_effect_roles}). \\
\texttt{query} & An English retrieval query, used when the item is retrieved. \\
\texttt{prompt} & An English generation prompt, used when the item is generated. \\
\texttt{source\_asset\_id} & The identity of a user-supplied asset, used when the item is reused. \\
\texttt{text\_content} & The exact displayed text of a text item. \\
\texttt{source\_sequence\_id} & The child sequence referenced by a sequence item. \\
\texttt{usage\_scope} & Whether the item serves one sequence or the whole video. \\
\hline
\end{longtable}
\endgroup

\begin{figure}[H]
\centering
\includegraphics[width=\linewidth]{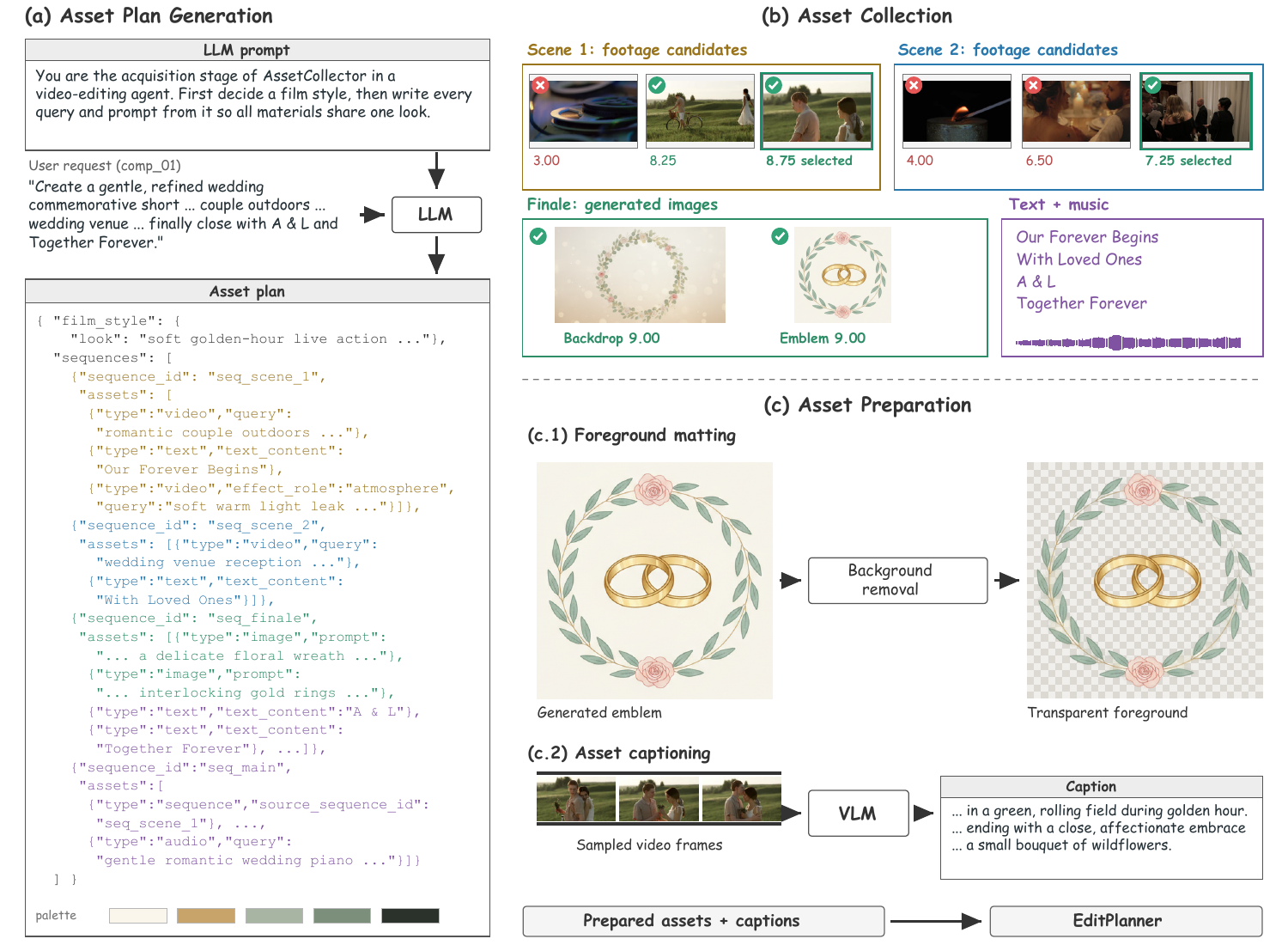}
\caption{An example of AssetCollector. (a) The user request and planning
prompt produce a structured asset plan. (b) Assets are retrieved or
generated and reviewed for visual quality and relevance. (c) Foreground
matting and asset captioning prepare the materials for EditPlanner.}
\label{fig:supp_assetcollector_pipeline}
\end{figure}

\begingroup\small
\begin{longtable}{|P{0.235\textwidth}|P{0.715\textwidth}|}
\caption{Roles of decorative effects. Each decorative item declares exactly
one role.}
\label{tab:supp_effect_roles}\\
\hline \textbf{Effect role} & \textbf{Description} \\\hline\endfirsthead
\endfoot
\texttt{base\_wash} & A color or gradient bed under the content, placed on the lowest visual layer. \\
\texttt{atmosphere} & Particles, snow, haze, or similar ambient decoration. \\
\texttt{accent\_hit} & A short flare, burst, glint, or spark on one specific beat. \\
\texttt{transition} & A brief treatment at the seam between two shots. \\
\texttt{frame\_graphic} & Lines, frames, or geometric decoration. \\
\texttt{grade\_finish} & Grain, vignette, or texture applied over the whole composition. \\
\hline
\end{longtable}
\endgroup

\begingroup\small
\begin{longtable}{|P{0.235\textwidth}|P{0.715\textwidth}|}
\caption{Fields of the guidance generated by EditPlanner.}
\label{tab:supp_guidance_fields}\\
\hline \textbf{Field} & \textbf{Description} \\\hline\endfirsthead
\endfoot
\multicolumn{2}{|l|}{\textbf{1. Attributes of the Sequence}}\\\hline
\texttt{sequence\_target} & A detailed caption of the intended complete sequence, covering its style, palette, background, visible subjects, exact title text, screen regions, and the progression from opening to closing. \\
\hline
\multicolumn{2}{|l|}{\textbf{2. Attributes of an Asset}}\\\hline
\texttt{function} & The contribution of the asset to the finished composition. \\
\texttt{temporal\_placement} & The relative entrance, hold, and exit of the asset, such as ``in the early-to-middle section'' or ``near the end''. \\
\texttt{spatial\_layout} & The position, occupancy, scale, rotation, anchor, and crop of the asset, including their changes over time. \\
\texttt{clip\_relations} & The overlaps, succession, layer order, and occlusion with other assets. For Track Matte, it identifies the mask source, the visible consumer, and the alpha or luminance channel. \\
\texttt{effect\_behavior} & The non-spatial effects and their evolution, such as opacity, blending, blur, color, and effect-controlled reveals. It is \texttt{None} when no additional effect is needed. \\
\hline
\end{longtable}
\endgroup

\par\medskip
\noindent\textbf{Asset Acquisition.}
Each image, video, or audio item specifies exactly one source: a reused
user asset, a retrieval query, or a generation prompt. Text items specify
only their content. The acquisition procedure is as follows.
\begin{itemize}
\item \textbf{Retrieval.} Background footage, decorative effects, masks,
  and music are retrieved from the asset library and stock providers.
  Effect queries name one concrete look from the chosen effect family
  and request a subtle, sparse overlay.
\item \textbf{Generation.} Bespoke images are generated from the plan prompt. Prompts never request
  letters or typography, so that all displayed text stays editable.
\item \textbf{Review and preparation.} A VLM reviews the candidates of
  each item. Foreground images and videos are matted when transparency is
  required.
\item \textbf{Text.} Text items are rendered from their content with the
  font style and color specified by the film style.
\item \textbf{Captioning.} Every prepared asset is captioned. These
  captions, together with the sequence goals and the asset order, form
  the input to EditPlanner.
\end{itemize}

Figure~\ref{fig:supp_assetcollector_pipeline} illustrates AssetCollector
with a wedding-themed example, from the input prompt and asset plan to
candidate review, foreground matting, and asset captioning.

\par\medskip
\noindent\textbf{Guidance Generation.}
EditPlanner receives the sequence goal and the captions of the prepared
assets of one sequence, and returns a sequence target together with five-field
guidance for every asset (Table~\ref{tab:supp_guidance_fields}).
The sequence target describes the intended complete sequence. The
guidance is kept qualitative: exact timestamps, coordinates,
percentages, angles, keyframes, and tool-call syntax are excluded, and
PREditor determines the concrete parameters.
Figure~\ref{fig:supp_guidance_prompt} shows the abridged prompt.

\begin{figure}[!t]
\begin{promptpanel}{The prompt of EditPlanner}
\noindent You are phase two of AssetCollector. All sources have ALREADY been acquired, reviewed, prepared and captioned. Now design one coherent layered edit using precisely these sources, respecting the original user query. Use actual captions, dimensions, durations, alpha and compositing decisions. Do not select, reject, retrieve or regenerate assets, or change the text.\par
\noindent Plan spatial relationships, relative timing, occlusion and supported editing effects globally across all assets. Keep timing and space descriptions qualitative, not numeric seconds or coordinates.\par
\noindent Return ONLY \{"sequence\_target": string, "assets": [\{"asset\_order": integer, "function": string, "temporal\_placement": string, "spatial\_layout": string, "clip\_relations": string, "effect\_behavior": string\}]\}. Every selected asset exactly once.\par
\noindent ...\par
\noindent\textcolor{promptgreen}{\(\square\)\enspace \textbf{temporal\_placement}: source trimming, placement in the sequence, relative entrance/hold/exit and duration. Describe each item's placement qualitatively: at the beginning, in the early-to-middle section, in the first or second half, throughout the sequence, or near the end. Do not specify numeric timestamps.}\par
\noindent\textcolor{promptblue}{\(\square\)\enspace \textbf{effect\_behavior}: non-spatial effects and their temporal behavior: opacity, blending, blur, color, glow, transitions and effect-controlled reveals. Describe their start/change/end behavior, not raw parameter values. Do not invent an unlisted effect. If no additional effect is needed, use None.}\par
\noindent ...\par
\noindent Refer to other items by visible content or semantic role, never clip IDs, asset order, sequence IDs or track numbers.\par
\end{promptpanel}
\caption{The query prompt of EditPlanner. The full prompt additionally
contains the effect vocabulary, Track Matte rules, and text style rules.}
\label{fig:supp_guidance_prompt}
\end{figure}

\par\medskip
\noindent\textbf{Example.}
Figure~\ref{fig:supp_plan_example} shows an abridged asset plan for the
query of a romantic camping video. The plan first fixes a dusk-to-night
live-action style with a shared palette, an upper-left serif title, and
floating bokeh as the effect family. The two content sequences each
contain a retrieved background, a title, and an atmospheric effect; the
finale contains a generated logo and the brand name; and the main
sequence places the three child sequences and the music.

\begin{figure*}[!t]
\begin{promptpanel}{The asset plan produced by AssetCollector}
\noindent \{"film\_style": \{"look": "romantic dusk-to-night live action, soft lantern and starlight, shallow depth of field",\par
\noindent \quad "palette": ["\#0D1B2A","\#2C4A3B","\#E6A15C","\#F4E7D3","\#7A9A7E"], "title\_style": "regular serif",\par
\noindent \quad "title\_color": "\#F4E7D3", "title\_region": "upper-left", "effect\_family": "floating bokeh / dust particles / soft sparkles"\},\par
\noindent \quad "sequences": [\par
\noindent \quad \{"sequence\_id": "seq\_scene\_1", "sequence\_name": "Dusk Tent", "scene\_role": "content", "assets": [\par
\noindent \quad \{"asset\_order": 1, "type": "video", "composition\_role": "background", "query": "two people pitching tent at campsite"\},\par
\noindent \quad \{"asset\_order": 2, "type": "text", "composition\_role": "text", "text\_content": "Meet the Dusk Mountains"\},\par
\noindent \quad \{"asset\_order": 3, "type": "video", "asset\_class": "effect", "effect\_role": "atmosphere",\par
\noindent \quad "query": "warm floating bokeh specks drifting slowly, subtle and sparse, suits overlay on live action"\}]\},\par
\noindent \quad \{"sequence\_id": "seq\_scene\_2", "sequence\_name": "Starry Night Camp", "scene\_role": "content", "assets": [...]\},\par
\noindent \quad \{"sequence\_id": "seq\_finale", "scene\_role": "finale", "assets": [\par
\noindent \quad \{"asset\_order": 1, "type": "video", "composition\_role": "background", "query": "two campers sitting by glowing lantern at night"\},\par
\noindent \quad \{"asset\_order": 2, "type": "image", "composition\_role": "subject", "prompt": "A simple, elegant leaf emblem ... no text, no typography"\},\par
\noindent \quad \{"asset\_order": 3, "type": "text", "composition\_role": "text", "text\_content": "WILDERNESS LIGHT"\}]\},\par
\noindent \quad \{"sequence\_id": "seq\_main", "scene\_role": "main", "assets": [\par
\noindent \quad \{"asset\_order": 1, "type": "sequence", "source\_sequence\_id": "seq\_scene\_1"\},\par
\noindent \quad \{"asset\_order": 2, "type": "sequence", "source\_sequence\_id": "seq\_scene\_2"\},\par
\noindent \quad \{"asset\_order": 3, "type": "sequence", "source\_sequence\_id": "seq\_finale"\},\par
\noindent \quad \{"asset\_order": 4, "type": "audio", "usage\_scope": "global", "query": "romantic acoustic guitar with soft ambient pads"\}]\}]\}\par
\end{promptpanel}
\caption{An example of the asset plan produced by AssetCollector.}
\label{fig:supp_plan_example}
\end{figure*}

\section{More Details of PREditor}
\label{sec:supp_preditor}
PREditor predicts the tool calls that insert each asset and configure its
editing attributes. This section details its input and output formats and
the construction of a complete project.

\par\medskip
\noindent\textbf{Input and Output Format.}
At each step, PREditor receives the asset to insert $a$ and the context
$\mathcal C=(M,R,G)$. The asset is provided as a video, an image, an
audio clip, or the render of a nested sequence. The metadata $M$ is
serialized as JSON: only the active sequence is shown, empty tracks are
omitted, and properties at their default values are not listed. The
render $R$ is the current rendered video of the sequence and is omitted
when the sequence is still empty. The guidance $G$ is the five-field guidance
of the step. Figure~\ref{fig:supp_preditor_prompt} shows the structure
of the input. The output is a JSON object containing only tool calls, as
in Figure~\ref{fig:supp_preditor_output}: the first call inserts the
asset, and the following calls set its spatial and appearance
attributes. Times are absolute seconds on the sequence timeline.

\begin{figure}[!t]
\begin{promptpanel}{The input format of PREditor in $\mathcal{X}_{\mathrm{insert}}$ mode}
\noindent Source asset video: \textless{}video\textgreater{}\par
\noindent Current state video: \textless{}video\textgreater{}\par
\noindent source\_asset\_json: \{...\}\par
\noindent sequence\_name: ...\par
\noindent sequence\_duration\_seconds: ...\par
\noindent project\_state\_json: \{...\}\par
\noindent You are training an editing agent for Adobe Premiere Pro. ...\par
\noindent In project\_state\_json, only the active sequence listed in active\_sequence\_alias is shown; empty tracks are omitted and default-valued properties are not listed.\par
\noindent Guidance: [\{"function": ..., "temporal\_placement": ..., "spatial\_layout": ..., "clip\_relations": ..., "effect\_behavior": ...\}]\par
\noindent Use the guidance to determine the edit and its concrete parameters. Return a JSON object containing only ToolCalls.\par
\end{promptpanel}
\caption{The input format of PREditor in $\mathcal{X}_{\mathrm{insert}}$ mode.}
\label{fig:supp_preditor_prompt}
\end{figure}

\begin{figure}[!t]
\begin{promptpanel}{The output format of PREditor in $\mathcal{X}_{\mathrm{insert}}$ mode}
\noindent \{"ToolCalls": [\par
\noindent\quad \{"tool": "create\_clip\_from\_project\_item", "args": \{"trackType": "video", "trackIndex": 3, "startTimeSeconds": 0, "endTimeSeconds": 2.4024, "sourceInSeconds": 0, "sourceOutSeconds": 2.4024, "name": "Text.png"\}\},\par
\noindent\quad \{"tool": "set\_clip\_motion", "args": \{"position": [0.35, 0.4], "anchorPoint": [0.5, 0.5], "size": [0.4, 0.3], "rotation": 0\}\},\par
\noindent\quad \{"tool": "set\_clip\_opacity", "args": \{"opacity": \{"timeSeconds": [0.3670, 0.7674], "values": [0, 100], "interpolation": "linear"\}\}\}]\}\par
\end{promptpanel}
\caption{The output format of PREditor in $\mathcal{X}_{\mathrm{insert}}$ mode.}
\label{fig:supp_preditor_output}
\end{figure}

\par\medskip
\noindent\textbf{Sequence Construction.}
Algorithm~\ref{alg:supp_inference} summarizes how PREditor and
ToolExecutor construct a project. Sequences are built bottom-up, so that
every child sequence is complete and rendered before its parent inserts
it. Within a sequence, assets are inserted in the planned order, and the
metadata and render are updated after every step.

\begin{algorithm}[htbp]
\caption{Project construction with PREditor and ToolExecutor}
\label{alg:supp_inference}
\begin{algorithmic}[1]
\Require Sequences $\mathcal S$ with ordered assets and guidance
\Ensure An editable PRPROJ project
\For{sequence $s$ in child-before-parent order}
  \State Create $s$; $M\gets$ empty metadata; $R\gets\varnothing$
  \For{$i=1,\dots,n_s$}
    \State $a\gets a_{s,i}$ \Comment{a child sequence is given by its render}
    \State $x\gets\mathrm{PREditor}(a,(M,R,G_{s,i}))$
    \State $M\gets\mathrm{ToolExecutor}(M,x)$
    \State $R\gets\mathrm{Render}(M)$
  \EndFor
  \State Mark $s$ as available to its parents
\EndFor
\State \Return the project containing all sequences
\end{algorithmic}
\end{algorithm}

\begingroup
\setlength{\intextsep}{6pt}
\section{More Details of Video Creation Benchmark}
\label{sec:supp_benchmark}

\label{sec:supp_bmk_construction}
To evaluate the ability to translate user intentions into finished
videos, we construct 200 user queries for short promotional videos,
sourced from a language model and human-designed templates. Each query
describes the theme, the content scenes, the tone, and the on-screen
text, such as a brand name and slogan, and specifies a target duration
of 10 to 12 seconds. The queries cover diverse themes, including
education, travel, food and drinks, business, sports, and festivals.
Figure~\ref{fig:supp_query_prompt} shows the prompt used for query
generation.

\begin{figure}[H]
\centering
\begin{promptpanel}{The prompt for generating user queries}
\noindent Write user requests for a video creation benchmark. Each request is one paragraph describing a short promotional video: the theme, the content of each scene, the overall tone, and the on-screen text, such as the brand name and slogan, given in quotes. Describe what the viewer should see; do not use editing terms such as fades, transitions, blur, or zoom, and do not specify durations or screen positions. [...]\par
\end{promptpanel}
\caption{The query prompt for generating user queries.}
\label{fig:supp_query_prompt}
\end{figure}

\label{sec:supp_vlm_eval}
\noindent\textbf{VLM evaluation protocol.}
Each video is represented by 36 frames: 24 uniform frames, four frames
around each of the two largest luminance changes, and four detail frames.
The first 32 frames are sampled at 480p and the detail frames at up to
720p. Two VLMs score every video: Qwen3.8-27B~\cite{qwen2026qwen38} (one run) and
Gemini-3.1-Pro~\cite{google2026gemini31pro} (one run), both at temperature 0. The final score of a
dimension is the mean of the two VLMs, and the overall score is the mean
of the five dimensions. Method names are not provided to the judges.
Each dimension is scored on an integer scale from 1 to 9, with the
criteria in Fig.~\ref{fig:supp_vlm_prompt}.

\begin{figure}[H]
\centering
\begin{promptpanel}{The prompt for VLM evaluation}
\noindent You are an independent video reviewer. The following definitions and 1-9 score bands are the only scoring standard. All videos use the same standard; no method name is given and no ranking is assumed. Observe the facts first, then score. For transitions, record the visible state and element hand-off before, during, and after the transition; do not infer smoothness from names. Unsampled states count as uncertain.\par
\noindent\textcolor{promptgreen}{\(\square\)\enspace \textbf{timing}: total duration meets the request; scene time allocation is reasonable; elements enter and exit at reasonable times.}\par
\noindent\textcolor{promptblue}{\(\square\)\enspace \textbf{transition}: hand-off continuity; smooth transition effects; technical integrity (no unintended black or white flashes, broken masks, wrong layering, or interrupted transitions).}\par
\noindent\textcolor{promptorange}{\(\square\)\enspace \textbf{layout}: text in both scenes is readable; text does not cover important background content; the position and size of the finale logo and text are appropriate.}\par
\noindent\textcolor{promptgreen}{\(\square\)\enspace \textbf{visual\_richness}: the logo and brand text are complete and not cropped; reasonable decoration; logo animation.}\par
\noindent\textcolor{promptblue}{\(\square\)\enspace \textbf{visual\_realism}: no obvious AI artifacts; natural actions and motion; plausible contact, gravity, perspective, occlusion, shadows, and reflections.}\par
\noindent Score bands: 1-3 clearly insufficient, 4-6 basically usable, 7-9 good to excellent. [...]\par
\noindent Output only the specified JSON of observed facts and scores.\par
\end{promptpanel}
\caption{The query prompt for VLM evaluation.}
\label{fig:supp_vlm_prompt}
\end{figure}

\label{sec:supp_user_study}
\noindent\textbf{User study.}
Evaluating video creation is inherently subjective, so we complement the
VLM evaluation with a user study. We recruit five annotators, all professional image and video creators, to rate the
videos produced by all seven methods on 20 user queries. For each query,
the annotators watch the query and the seven videos with method names
hidden, and score every video on the five dimensions of the VLM
evaluation (Fig.~\ref{fig:supp_vlm_prompt}) using the same 1--9 scale and the given scoring rules,
giving 3,500 ratings in total. Figure~\ref{fig:supp_user_study} shows
the distribution of the human scores of each method. Our method achieves
the highest mean score on every dimension and an overall score of 7.48,
compared with 6.62 for the strongest baseline, Qwen-MM-Edit. The largest
margins appear in transition (7.78 vs.\ 5.95) and layout (7.14 vs.\
6.59), which reflect the fine-grained editing operations of PREditor.

\begin{figure}[H]
\centering
\includegraphics[width=\linewidth]{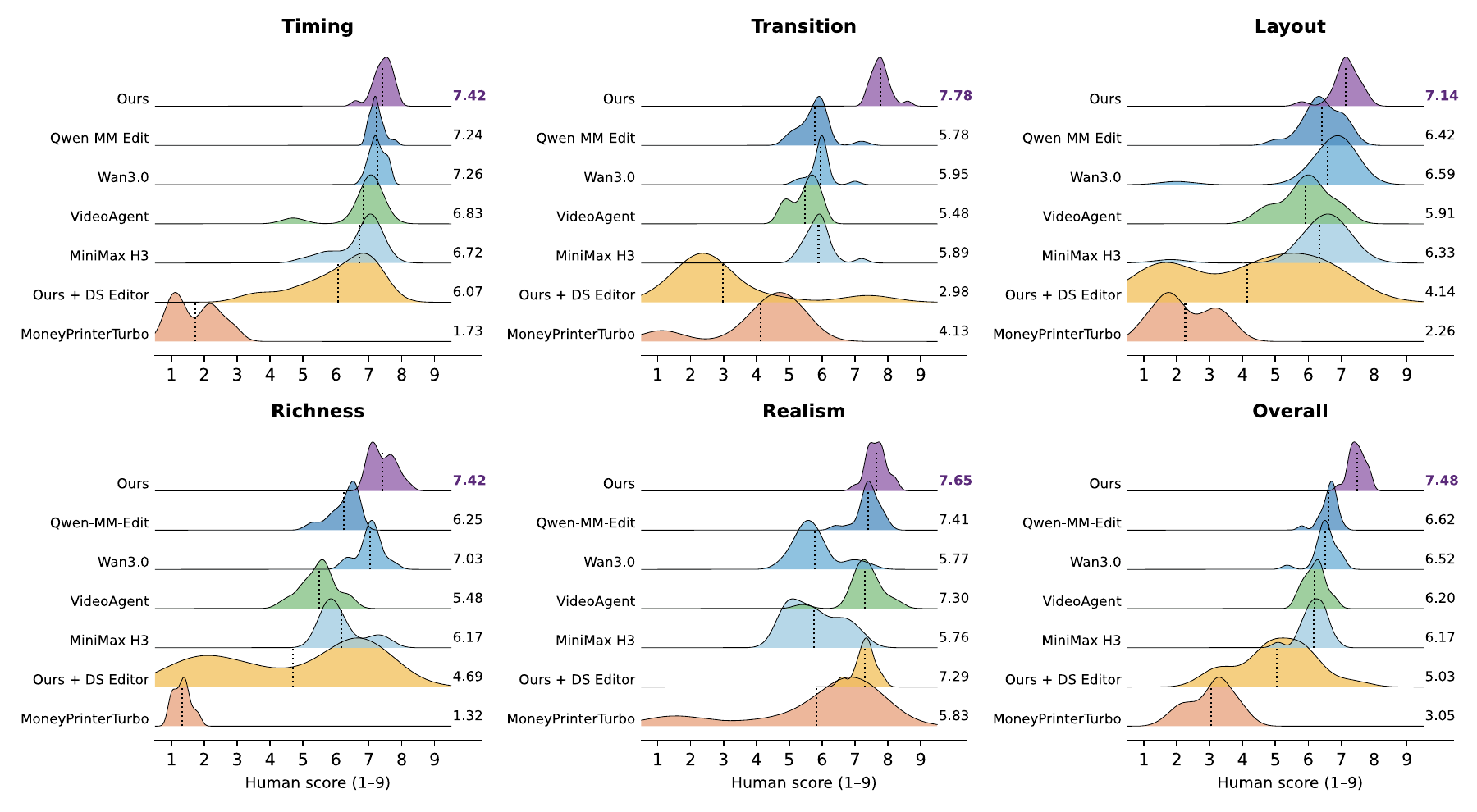}
\caption{User study. Each curve shows the distribution of human scores
of one method over the 20 queries; the dotted line and the number on the
right mark the mean score.}
\label{fig:supp_user_study}
\end{figure}

\noindent\textbf{Agreement between VLM and human ratings.}
To validate the VLM evaluation, we measure its agreement with the human
scores on the same videos using the Pearson linear correlation
coefficient (PLCC) and the Spearman rank correlation coefficient (SRCC).
As shown in Table~\ref{tab:supp_agreement}, the VLM scores agree well
with the human scores, with a PLCC of 0.851 and an SRCC of 0.772 on the
overall score. The agreement is weakest on realism (PLCC 0.229, SRCC 0.094), where the VLM is less reliable at judging realism. Moreover, the VLM evaluation and the annotators rank the seven methods identically (Table~\ref{tab:supp_rank}).

\begin{table}[H]
\centering\small
\begin{minipage}[t]{0.42\linewidth}\centering
\captionof{table}{Agreement between VLM and human scores.}
\label{tab:supp_agreement}
\setlength{\tabcolsep}{8pt}
\begin{tabular}{l|cc}
\hline
Dimension & PLCC$\uparrow$ & SRCC$\uparrow$ \\\hline
Timing & 0.835 & 0.661 \\
Transition & 0.622 & 0.619 \\
Layout & 0.742 & 0.549 \\
Richness & 0.744 & 0.695 \\
Realism & 0.229 & 0.094 \\\hline
\textbf{Overall} & \textbf{0.851} & \textbf{0.772} \\\hline
\end{tabular}
\end{minipage}\hfill
\begin{minipage}[t]{0.52\linewidth}\centering
\captionof{table}{Ranking agreement between the VLM evaluation and the user study. Lower ranks indicate better performance.}
\label{tab:supp_rank}
\setlength{\tabcolsep}{8pt}
\begin{tabular}{l|cc}
\hline
Method & VLM & Human \\\hline
\textbf{Ours} & \textbf{1} & \textbf{1} \\
Qwen-MM-Edit & 2 & 2 \\
Wan3.0 & 3 & 3 \\
VideoAgent & 4 & 4 \\
MiniMax H3 & 5 & 5 \\
Ours + DS Editor & 6 & 6 \\
MoneyPrinterTurbo & 7 & 7 \\\hline
\end{tabular}
\end{minipage}
\end{table}

\noindent\textbf{Additional qualitative results.}
Figures~\ref{fig:supp_creation_comp_01}--\ref{fig:supp_creation_comp_117},
placed at the end of this appendix, compare all seven methods on the
20 cases of the user study. As in Fig.~\ref{fig:video_creation_showcase}, each row shows
six frames: Scene~1, three successive frames of the transition from
Scene~1 to Scene~2, Scene~2, and the finale.

\endgroup
\section{More Details of Composition Benchmark}
\label{sec:supp_composition}
To assess editing capability given source assets and editing guidance,
we evaluate PREditor on a held-out composition test set of CreativePR.

\noindent\textbf{Dataset statistics.}
The composition test set contains 841 sequences from 116 CreativePR
projects that do not appear in training, with 8,089 insertion steps in
total. Each sequence is reconstructed step by step, and the final state is compared with
the ground-truth sequence. Table~\ref{tab:supp_comp_stats} summarizes
the set.

\begin{table}[H]
\centering\small
\caption{Statistics of the composition test set.}
\label{tab:supp_comp_stats}
\begin{tabular}{|l|l|}
\hline
\textbf{Attribute} & \textbf{Value} \\\hline
Projects / sequences / steps & 116 / 841 / 8,089 \\\hline
Tasks & title 229, lower third 218, \\
 & transition 197, slideshow 129, intros and logo reveals 59, \\
 & other 9 \\\hline
Clips per sequence & median 7, mean 9.2 \\\hline
Sequence duration & median 6.1\,s, mean 8.1\,s \\\hline
Canvas & $1920\times1080$: 744, $3840\times2160$: 74, other: 23 \\\hline
\end{tabular}
\end{table}

\label{sec:supp_comp_metrics}
\noindent\textbf{Metric computation.}
Predicted clips are matched one-to-one to ground-truth clips by source
identity, text similarity, or name, with a minimum identity score of
0.45. The sequence-level score is
\begin{equation}
 S=\frac{\sum_{(g,p)} 2\min(w_g,w_p)\,s_{g,p}}{\sum_{g} w_g+\sum_{p} w_p},
\end{equation}
where $s_{g,p}$ is the score of a matched pair and $w$ is a duration
weight. A perfect prediction scores 1, and missing and extra clips both
lower the score.

\noindent\textbf{Timing.} For a matched pair with intervals $I^{gt}$ and
$I^{pred}$,
\begin{equation}
 s_{\mathrm{time}}=0.7\,\mathrm{IoU}(I^{gt},I^{pred})
 +0.3\exp\!\Bigl(-\tfrac{|\Delta_{\mathrm{start}}|+|\Delta_{\mathrm{end}}|}{\tau}\Bigr),
\end{equation}
where $\tau=\max(2/\mathrm{fps},\,0.05\,|I^{gt}|)$.

\noindent\textbf{Layout.} Position, scale, rotation, skew, and crop of
each subject are sampled at 65 points over the clip. For each parameter,
the error $e$ combines the root mean square and the 95th percentile of
the per-sample errors as $0.7\,\mathrm{RMS}+0.3\,\mathrm{P95}$, and is
mapped to $\exp\!\bigl(-\ln2\,(e/\epsilon)^2\bigr)$. The tolerances
$\epsilon$ are 0.15 of the frame for position and crop, $\ln1.2$ for
scale, $15^\circ$ for rotation, and $10^\circ$ for skew. The layout
score is the weighted geometric mean of the applicable parameters with
weights 0.44, 0.20, 0.12, 0.04, and 0.20.

\noindent\textbf{Effect.} Effects are grouped into layout animation,
opacity, and other effects. The effect score is the geometric mean of
the applicable groups.

\noindent\textbf{Relation.} For every pair of ground-truth clips that
overlap in time on different tracks, we check whether the prediction
preserves their stacking order. For every ground-truth matte, we check
whether the prediction uses the same matte source. The relation score is
the fraction of passed checks.

\begin{figure}[H]
\centering
\includegraphics[width=\linewidth]{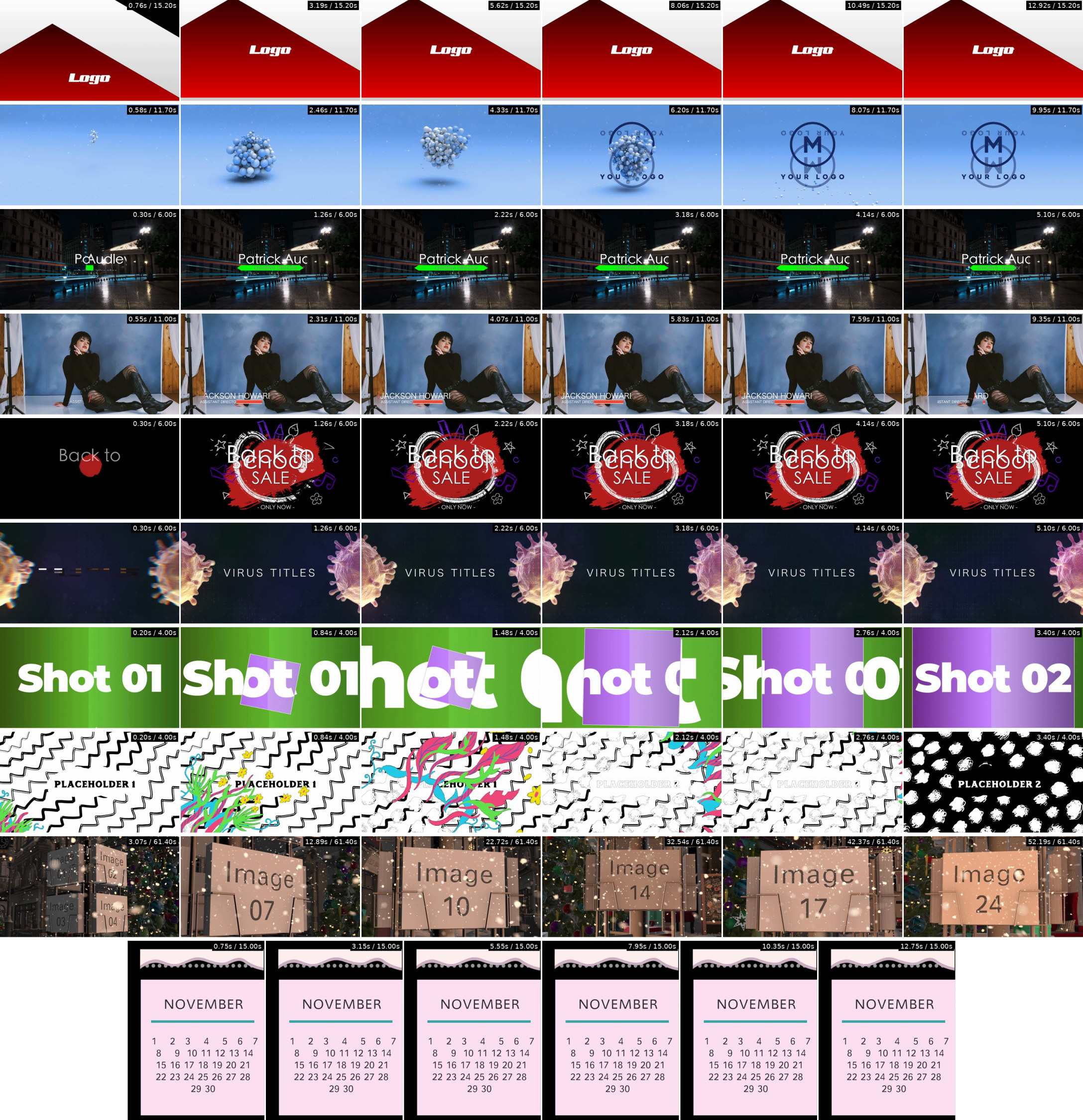}
\caption{Additional composition results on the CreativePR test set.
From top to bottom, every two rows show intros and logo reveals, lower thirds,
titles, transitions, and slideshows. Each row shows six frames in
chronological order, with the timestamp and total duration in the
upper-right corner.}
\label{fig:supp_comp_showcase}
\end{figure}

Figure~\ref{fig:supp_comp_showcase} shows additional composition results
of PREditor on the test set, two sequences for each task.

\section{Advertisement Creation on GenAD-Bench}
\label{sec:supp_genad}
To evaluate the generalization of our method beyond the video types in
CreativePR, we further apply it to advertisement creation on
GenAD-Bench~\cite{song2026codirector}.

\begin{table}[!t]
\centering\small
\caption{Advertisement creation on GenAD-Bench. Baseline results are
taken from~\cite{song2026codirector}.}
\label{tab:supp_genad}
\setlength{\tabcolsep}{4pt}
\begin{tabular}{l|ccccc}
\hline
Method & VAF & DA & MA & VQ & Avg. \\\hline
\multicolumn{6}{l}{\emph{Video generation models}} \\\hline
Kling 3.0 Omni~\cite{kling2026omni} & 62.0 & 70.3 & 56.0 & 45.3 & 58.4 \\
Veo 3.1~\cite{google2026veo31} & 60.0 & 80.8 & 63.2 & 50.5 & 63.6 \\
Wan 2.6~\cite{alibaba2025wan26} & 67.0 & 71.5 & 62.5 & 58.9 & 65.0 \\
LTX-2.3~\cite{hacohen2026ltx2} & 23.5 & 56.0 & 30.6 & 24.4 & 33.6 \\\hline
\multicolumn{6}{l}{\emph{Commercial platforms}} \\\hline
Creatify~\cite{creatify2026} & 23.2 & 16.2 & 19.5 & 29.5 & 22.1 \\
HeyGen~\cite{heygen2026} & 42.9 & 59.3 & 39.5 & 45.0 & 46.7 \\\hline
\multicolumn{6}{l}{\emph{Agentic methods}} \\\hline
AniMaker~\cite{shi2025animaker} & 53.1 & 81.3 & 60.3 & 53.9 & 62.2 \\
MovieAgent~\cite{wu2025movieagent} & 61.2 & 81.3 & 66.4 & 52.4 & 65.3 \\
Co-Director (T=1)~\cite{song2026codirector} & 68.5 & 78.4 & 67.1 & 59.9 & 68.5 \\\hline
\textbf{Ours} & \textbf{74.69} & \textbf{94.14} & \textbf{70.72} & \textbf{64.17} & \textbf{75.93} \\\hline
\end{tabular}
\end{table}

\begin{figure}[!t]
\centering
\includegraphics[width=\linewidth]{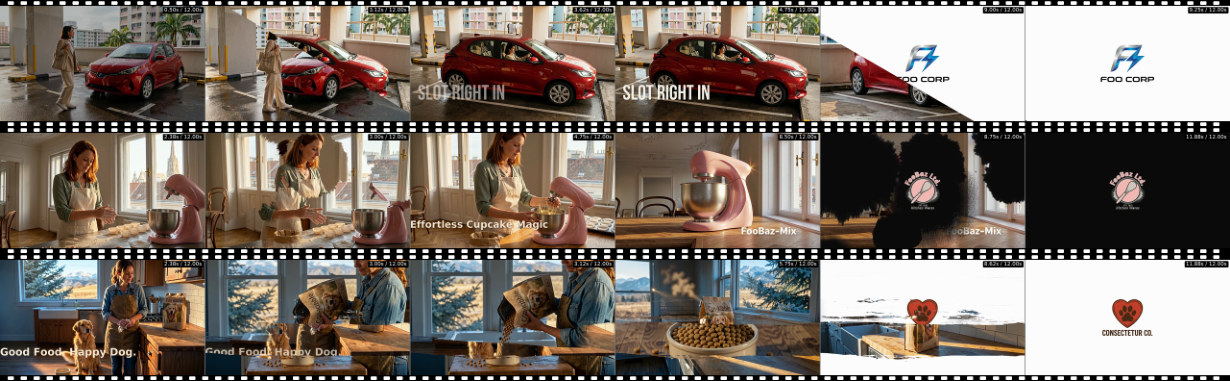}
\caption{Qualitative results on GenAD-Bench. From top to bottom:
automotive, kitchen appliance, and pet food advertisements. Each row
shows six frames in chronological order.}
\label{fig:genad_showcase}
\end{figure}

GenAD-Bench~\cite{song2026codirector} contains 400 advertisement
scenarios, covering 200 products of 50 brands, each with a stereotypical
and an unconventional scenario. Each scenario provides a brand logo, a
product image, and a target audience. For each scenario, AssetCollector
plans two or three product shots. As part of its asset acquisition
workflow, AssetCollector edits the reference product image into a
keyframe for each shot and uses Wan2.6~\cite{alibaba2025wan26} to generate a
5-second video asset at 1080p.
The shots, the logo, and retrieved music are then composed by
PRProducer into a 12-second video at $1920\times1080$ and 24 fps.
Following~\cite{song2026codirector}, Gemini~\cite{google2026gemini31pro} scores video asset fidelity
(VAF), demographic alignment (DA), marketing appeal (MA), and visual
quality (VQ) from 0 to 100, given the logo, the product image, the
target audience, and the video with audio.

Table~\ref{tab:supp_genad} compares our method with the results
reported in~\cite{song2026codirector}. Our method outperforms all
compared methods across the four metrics, achieving an average score of
75.93 versus 68.5 for the strongest baseline. The largest gain is in
demographic alignment, where our method scores 94.14, exceeding the
best baseline by 12.84 points. This result suggests that conditioning
asset planning and acquisition on the target audience helps produce
audience-appropriate visual content. Together, these results support
the generalization of our workflow to product advertisement creation
beyond the video types in CreativePR. Figure~\ref{fig:genad_showcase}
shows automotive, kitchen appliance, and pet food advertisements,
demonstrating visually appealing compositions and eye-catching scene
transitions.

\clearpage
\clearpage
\newcommand{\creationcasefigure}[2]{%
\noindent\begin{minipage}{\linewidth}
\centering
\includegraphics[width=\linewidth,height=0.45\textheight,keepaspectratio,trim=40bp 16bp 40bp 16bp,clip]{Fig/creation_human20/#1.pdf}\par
\captionsetup{font=small,skip=3pt,hypcap=false}%
\captionof{figure}{Video creation results of seven methods on case \texttt{#2}.}%
\label{fig:supp_creation_#1}%
\end{minipage}\par
}
\begin{figure}[!t]
\section{Additional Qualitative Results on Video Creation}
\label{sec:supp_creation_showcase}
We provide more comparison results on video creation in this section.
Videos for the video creation comparisons in this section are available on
the project page linked on the first page.

\creationcasefigure{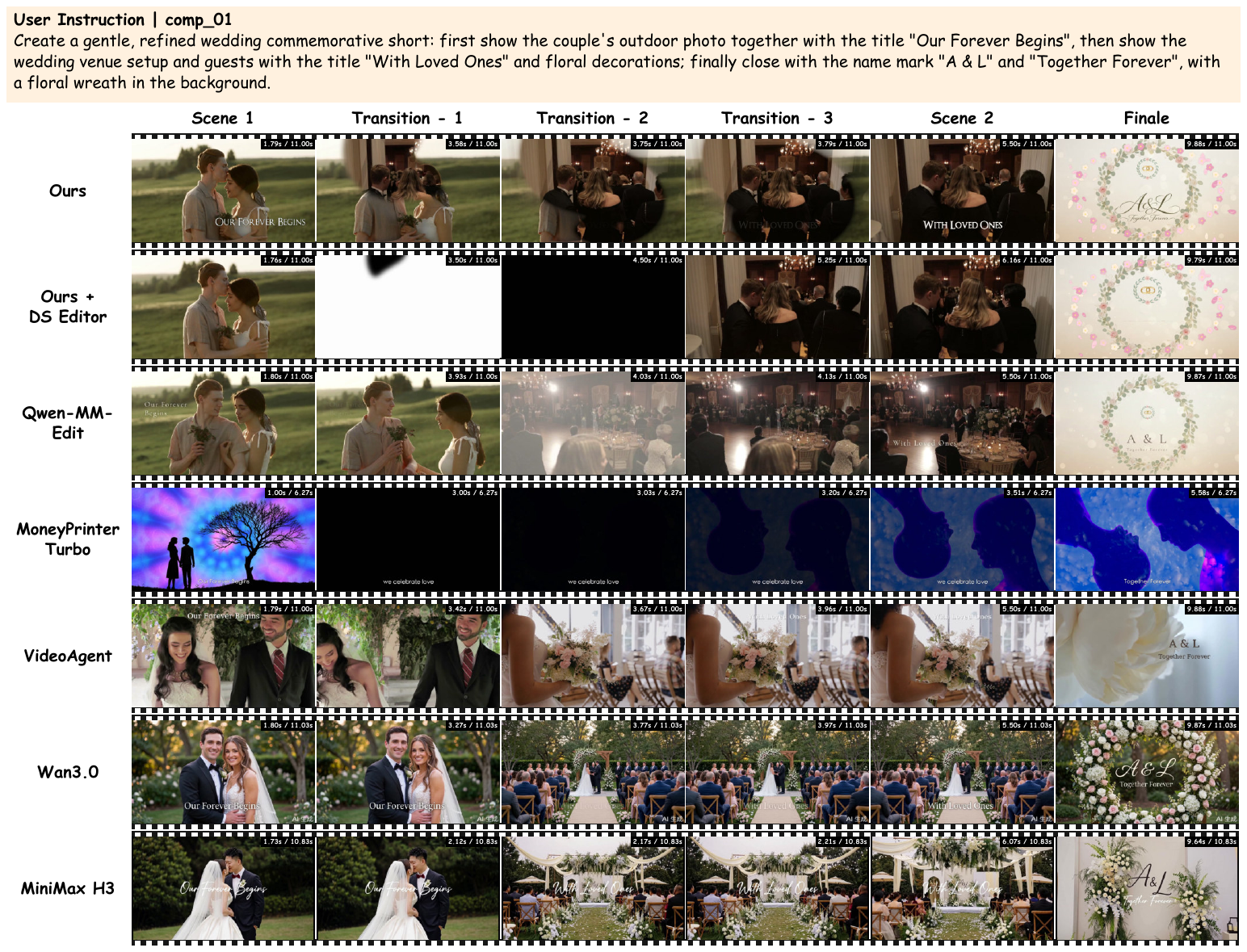}{comp\_01}
\vspace{5pt}
\creationcasefigure{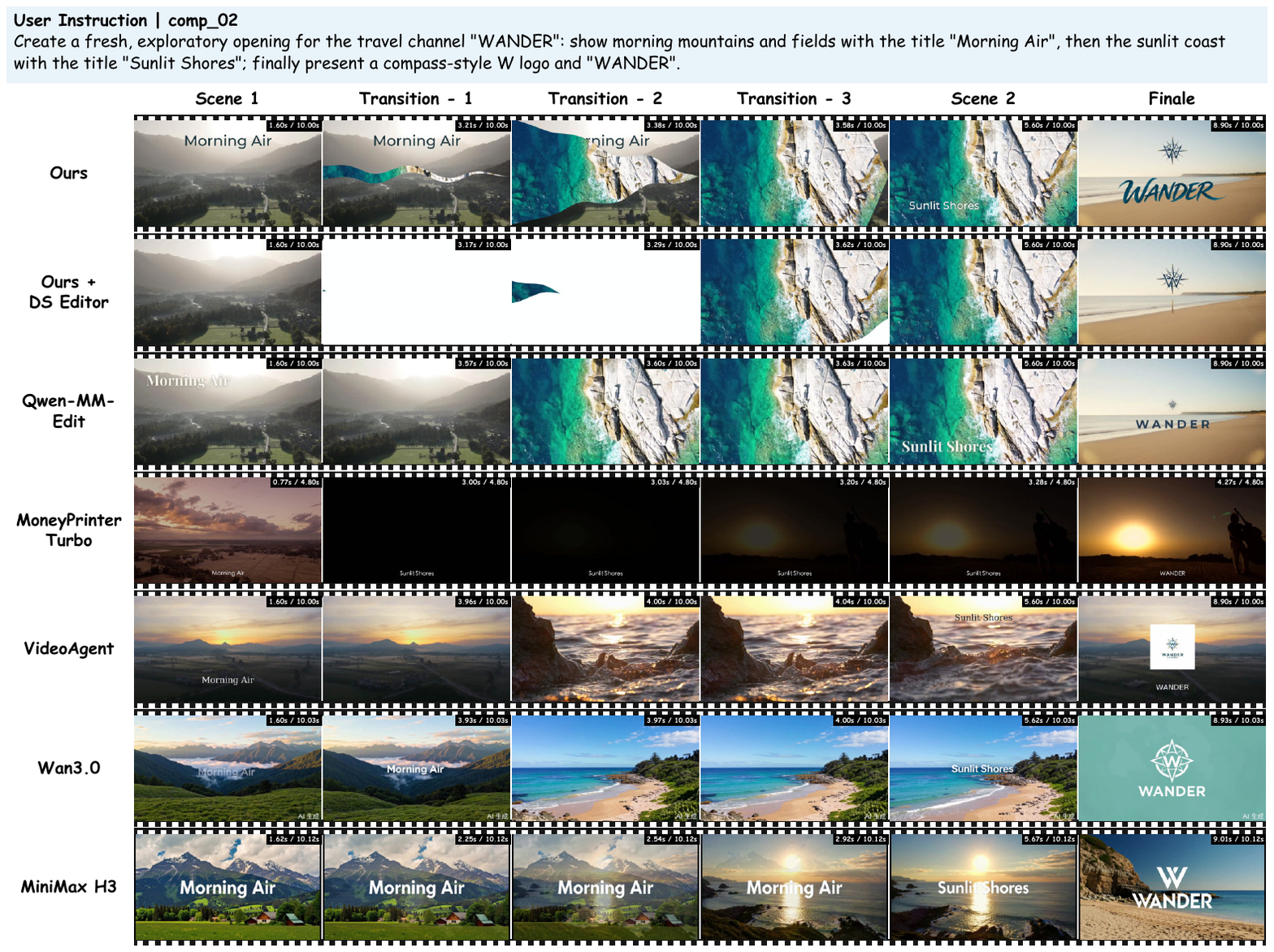}{comp\_02}
\end{figure}
\clearpage
\begin{figure}[!t]
\creationcasefigure{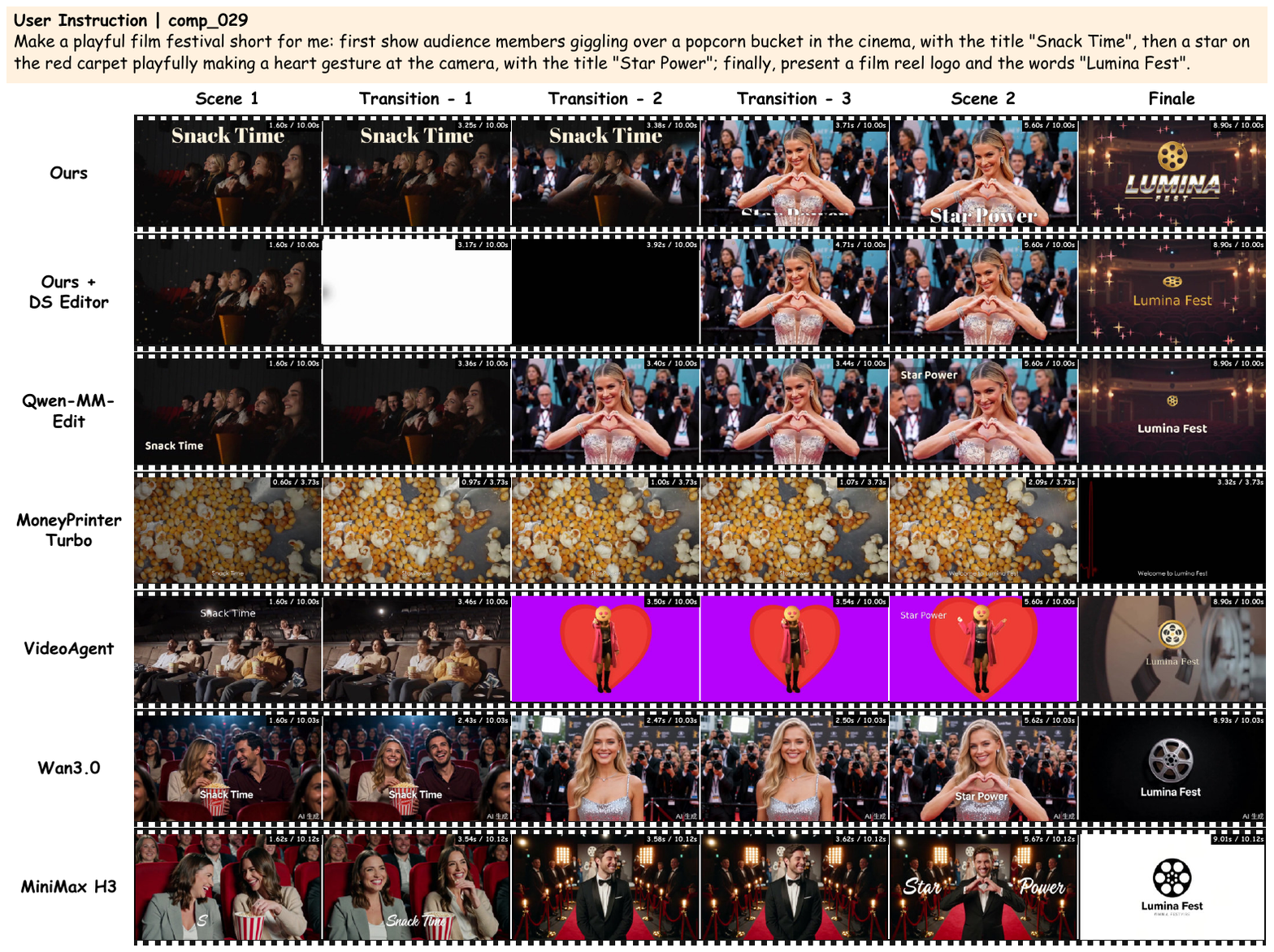}{comp\_029}
\vspace{5pt}
\creationcasefigure{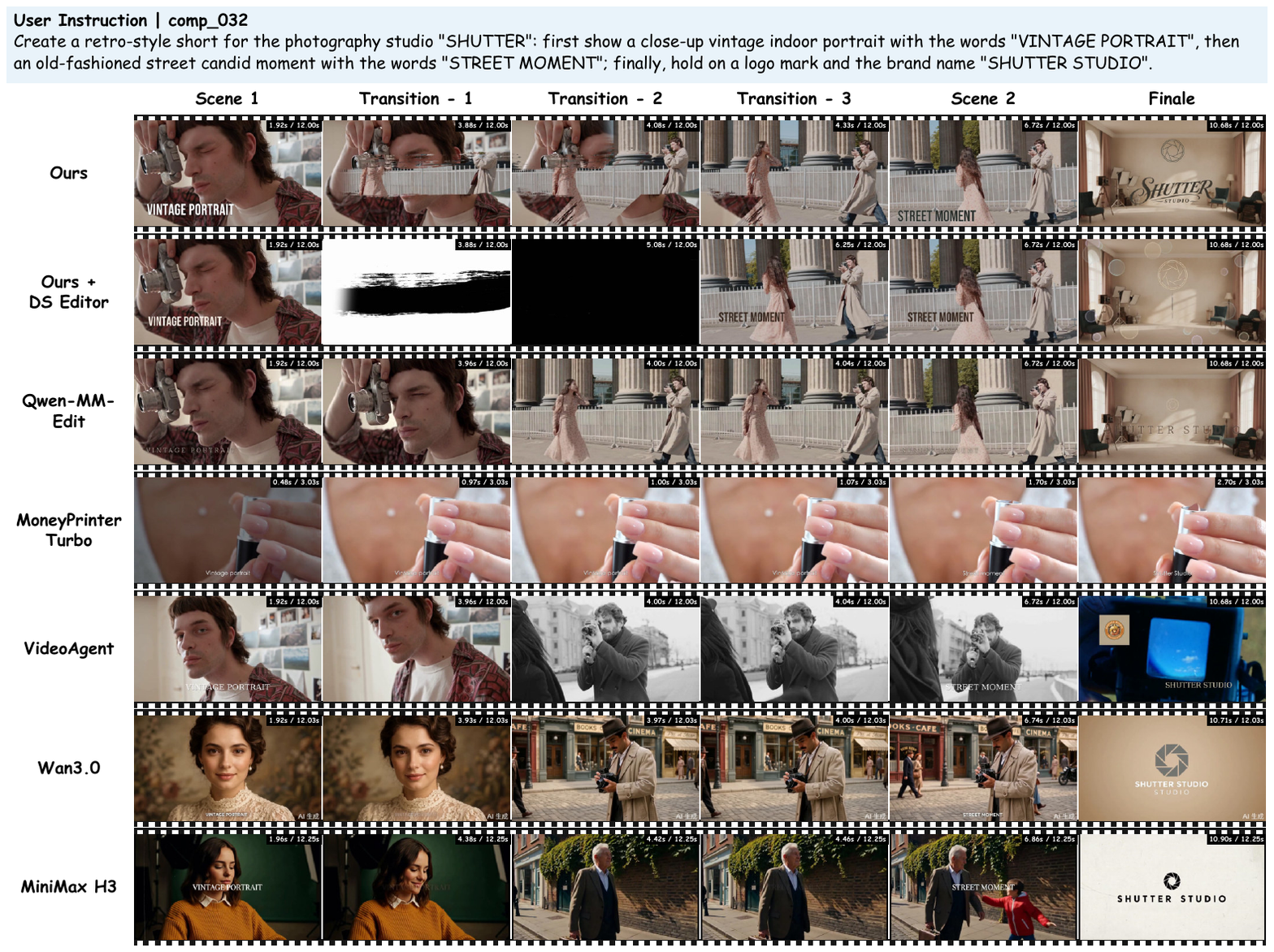}{comp\_032}
\end{figure}
\clearpage
\begin{figure}[!t]
\creationcasefigure{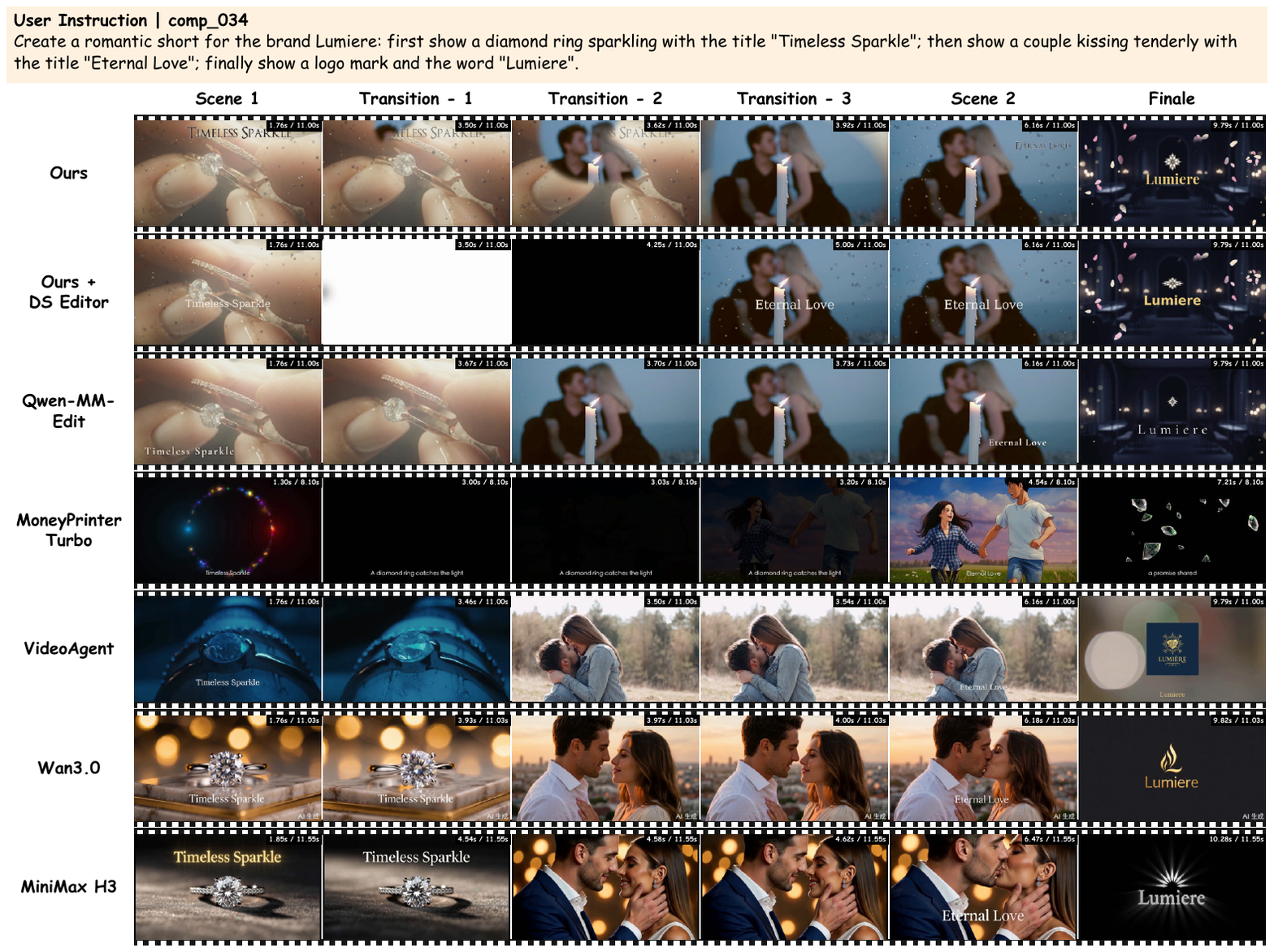}{comp\_034}
\vspace{5pt}
\creationcasefigure{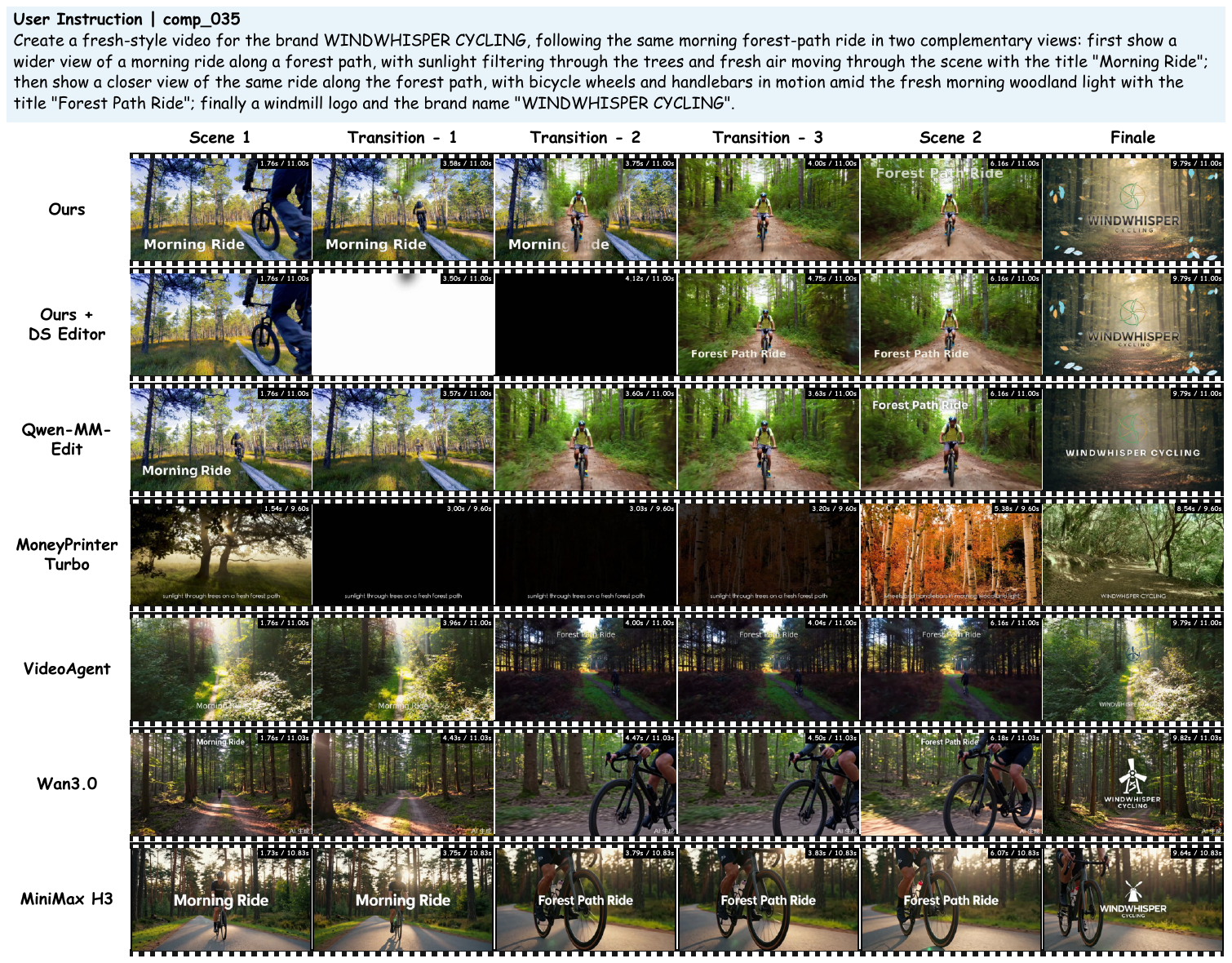}{comp\_035}
\end{figure}
\clearpage
\begin{figure}[!t]
\creationcasefigure{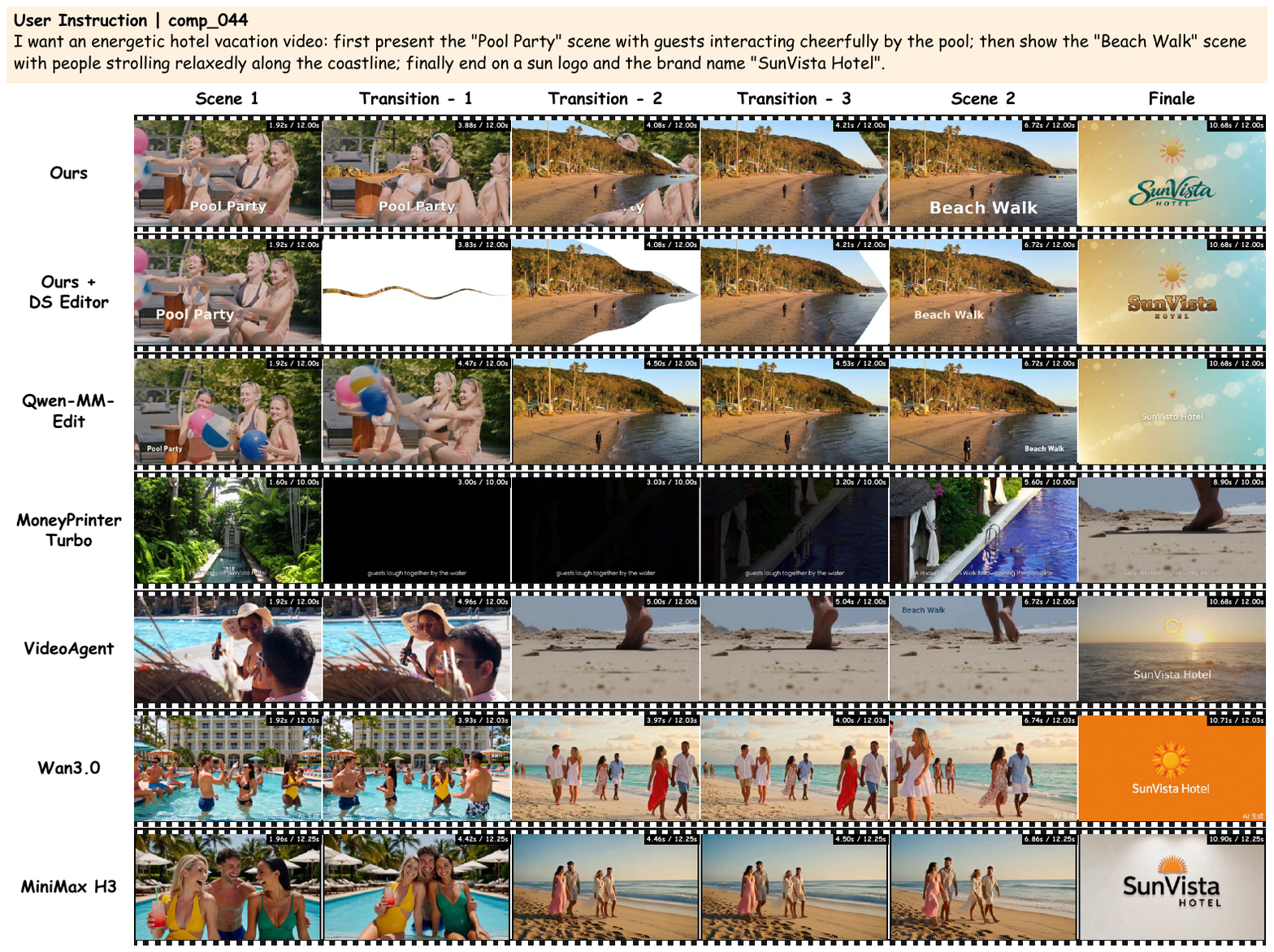}{comp\_044}
\vspace{5pt}
\creationcasefigure{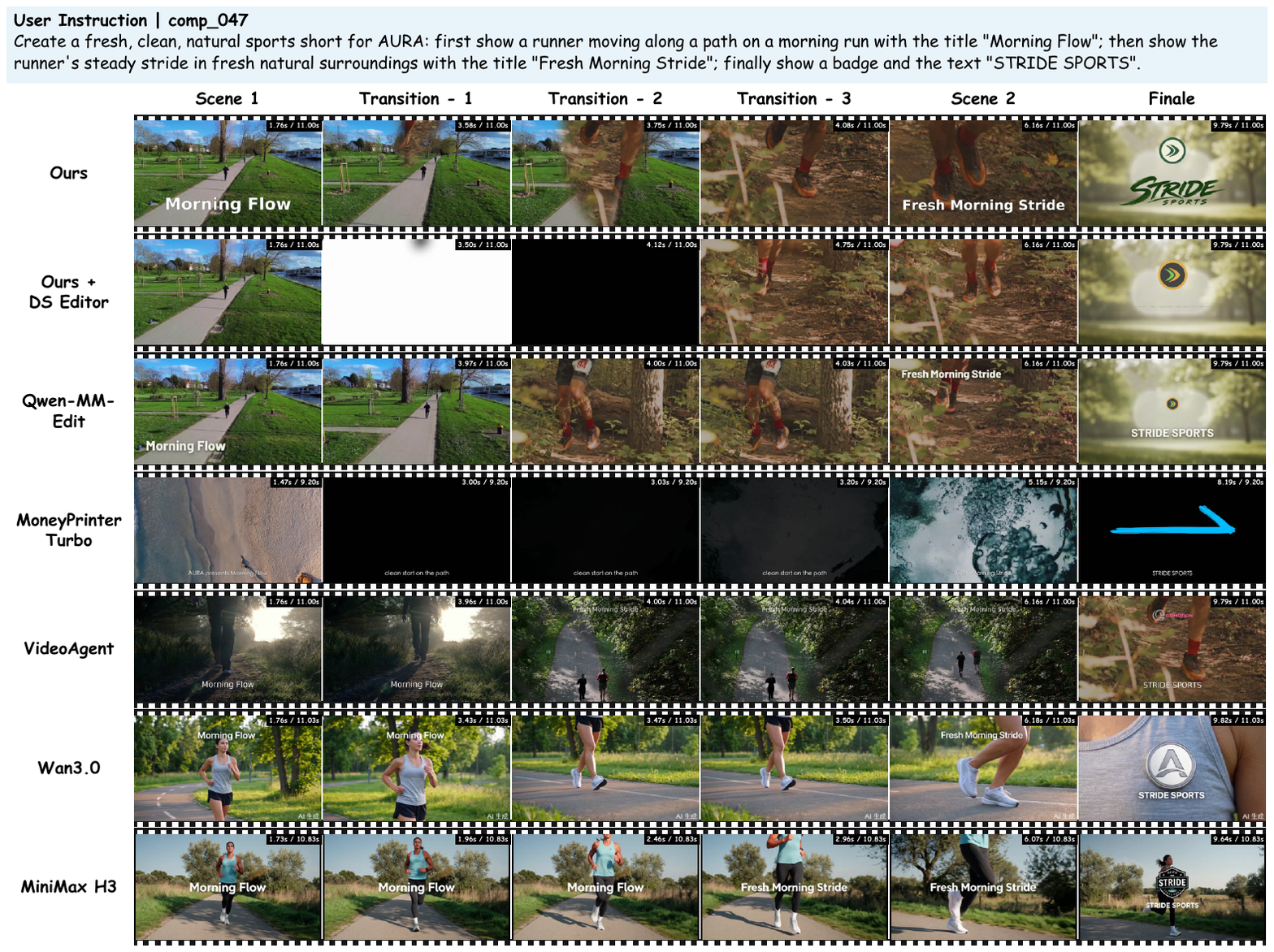}{comp\_047}
\end{figure}
\clearpage
\begin{figure}[!t]
\creationcasefigure{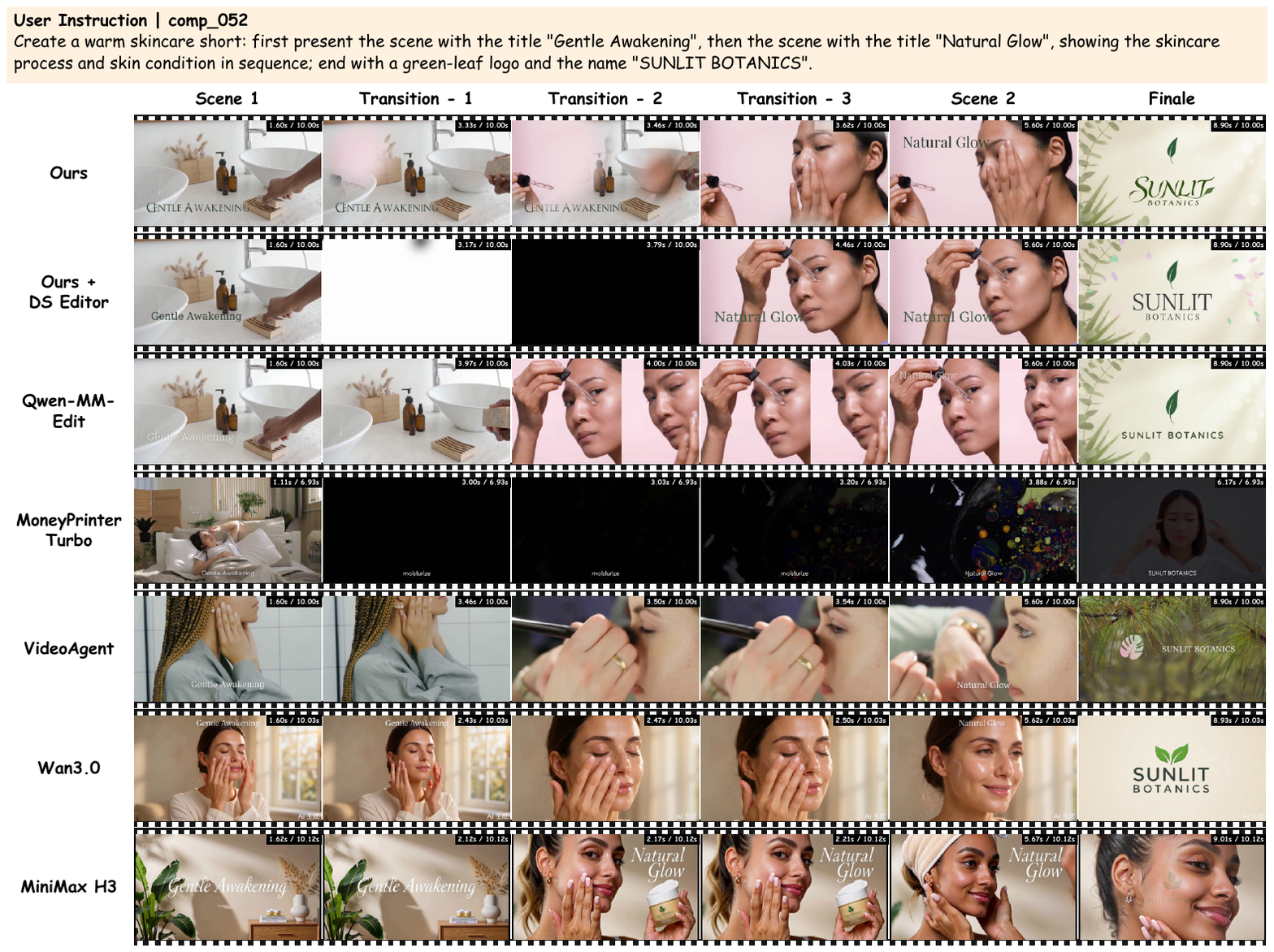}{comp\_052}
\vspace{5pt}
\creationcasefigure{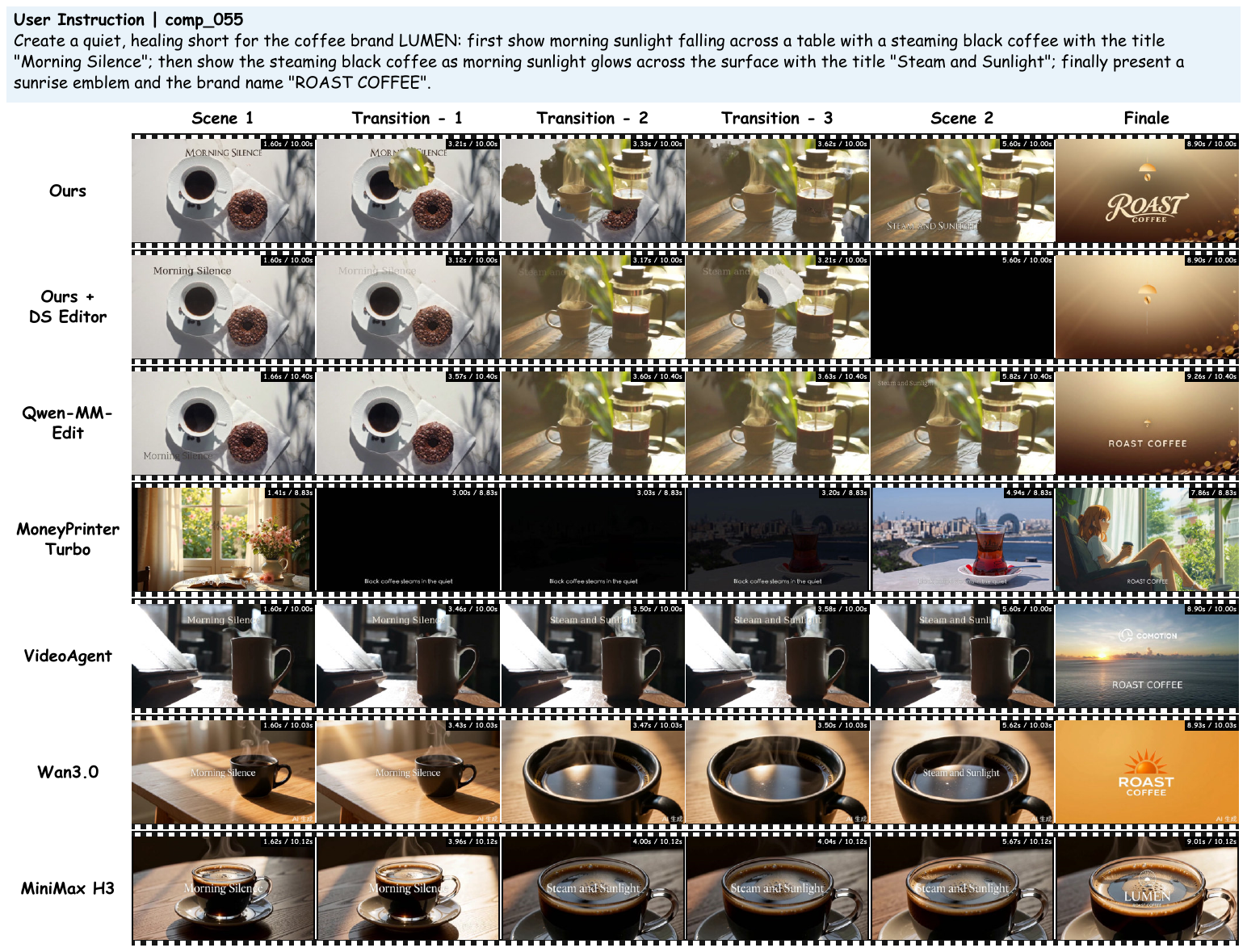}{comp\_055}
\end{figure}
\clearpage
\begin{figure}[!t]
\creationcasefigure{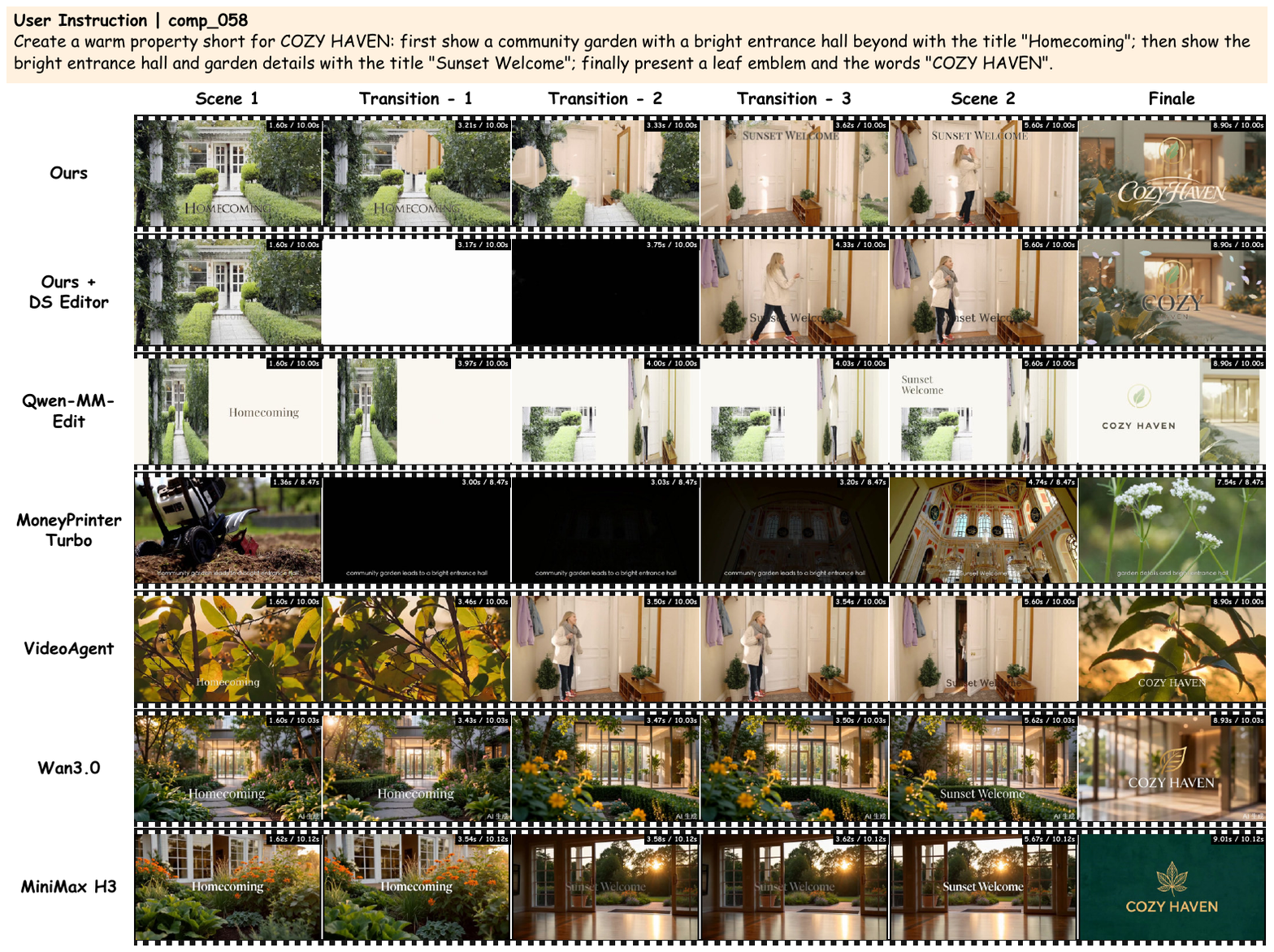}{comp\_058}
\vspace{5pt}
\creationcasefigure{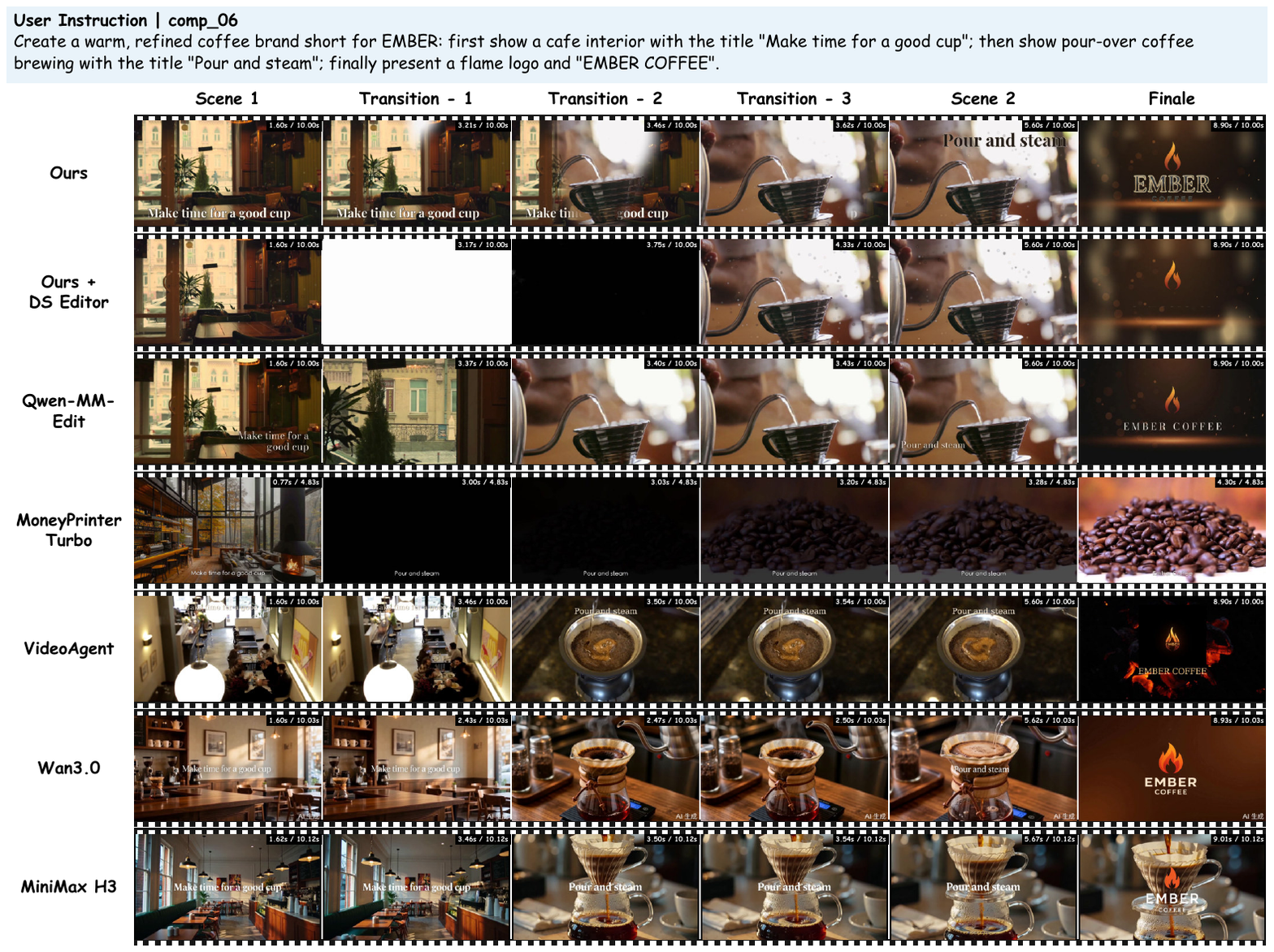}{comp\_06}
\end{figure}
\clearpage
\begin{figure}[!t]
\creationcasefigure{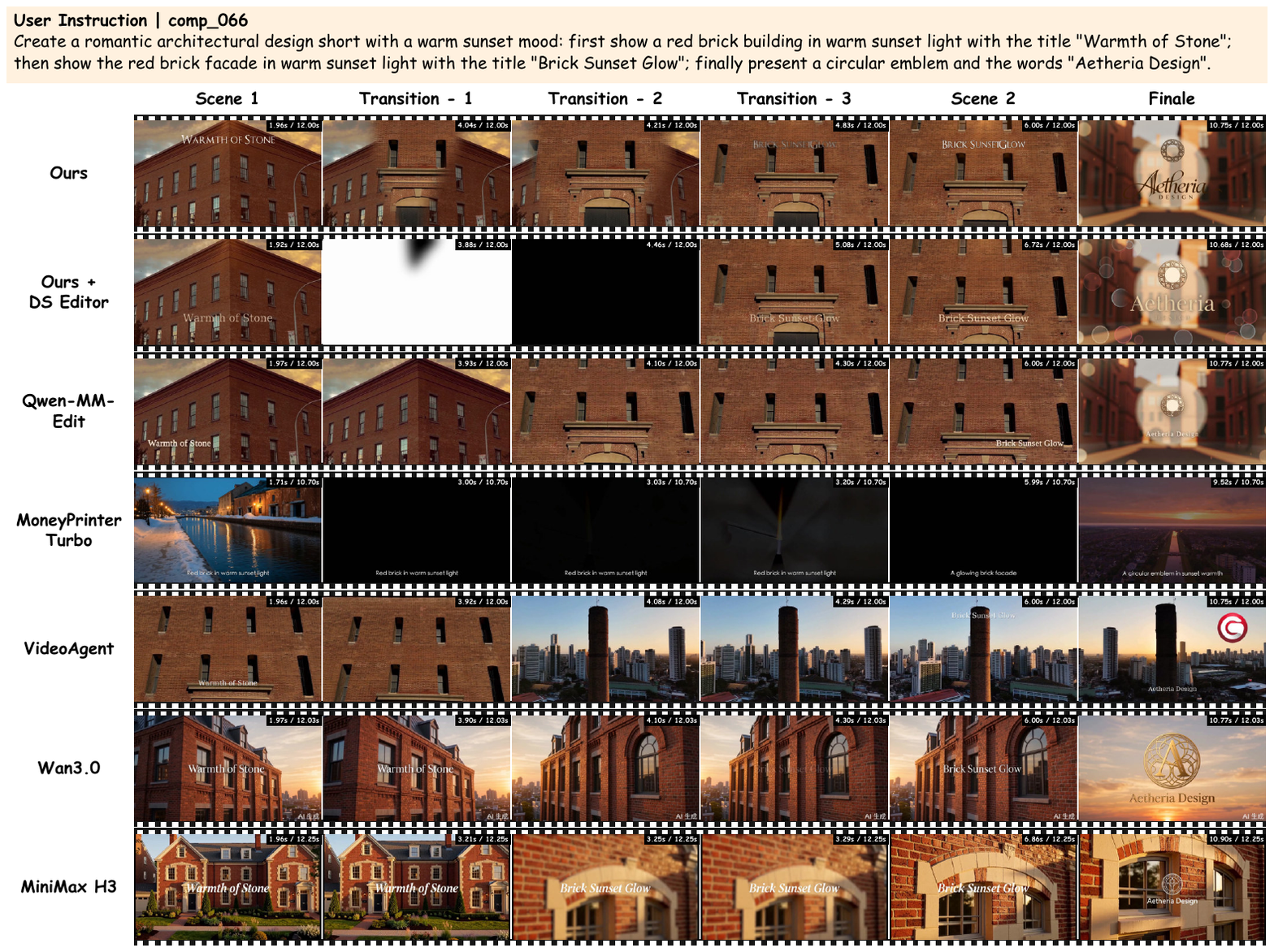}{comp\_066}
\vspace{5pt}
\creationcasefigure{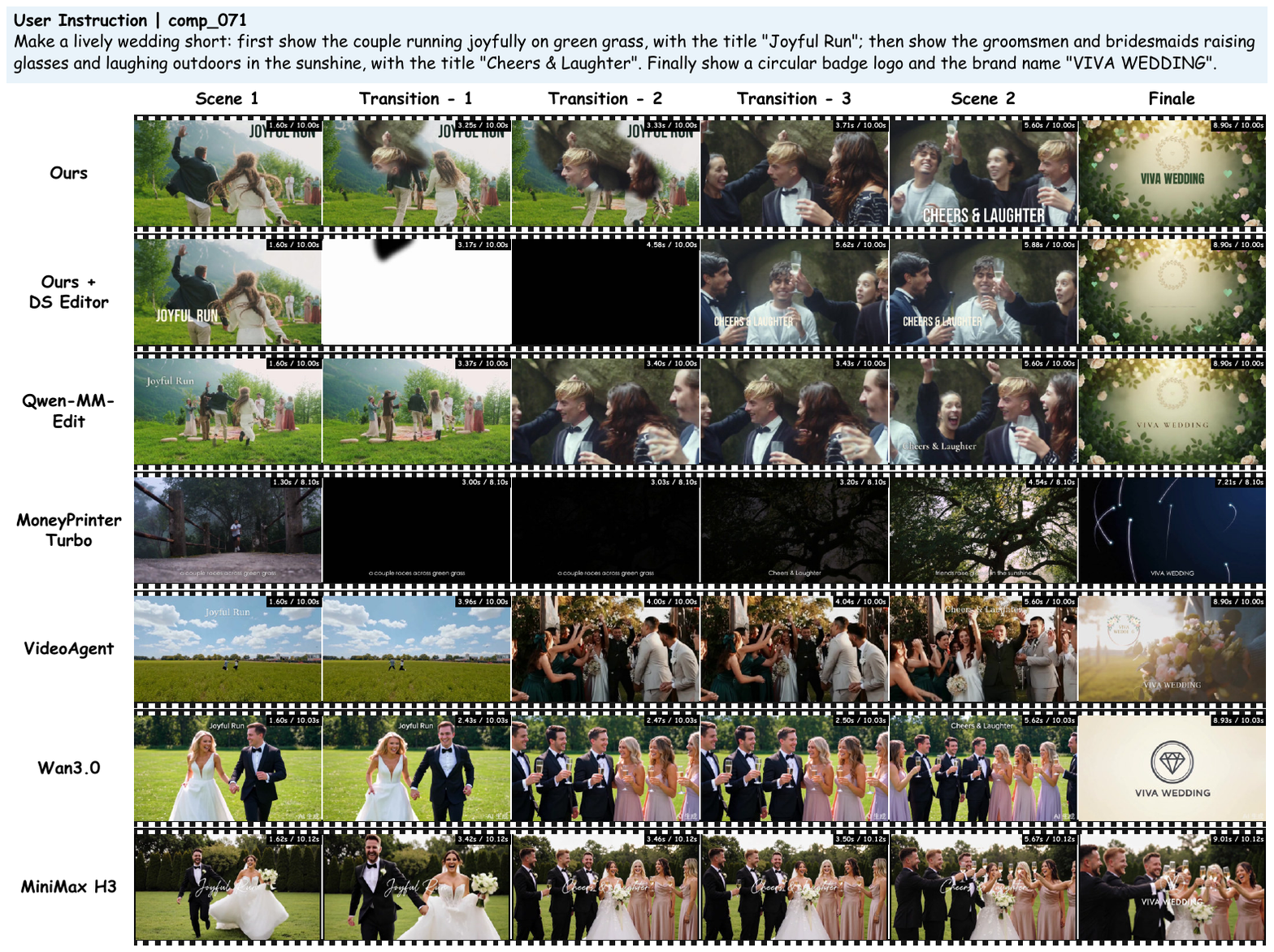}{comp\_071}
\end{figure}
\clearpage
\begin{figure}[!t]
\creationcasefigure{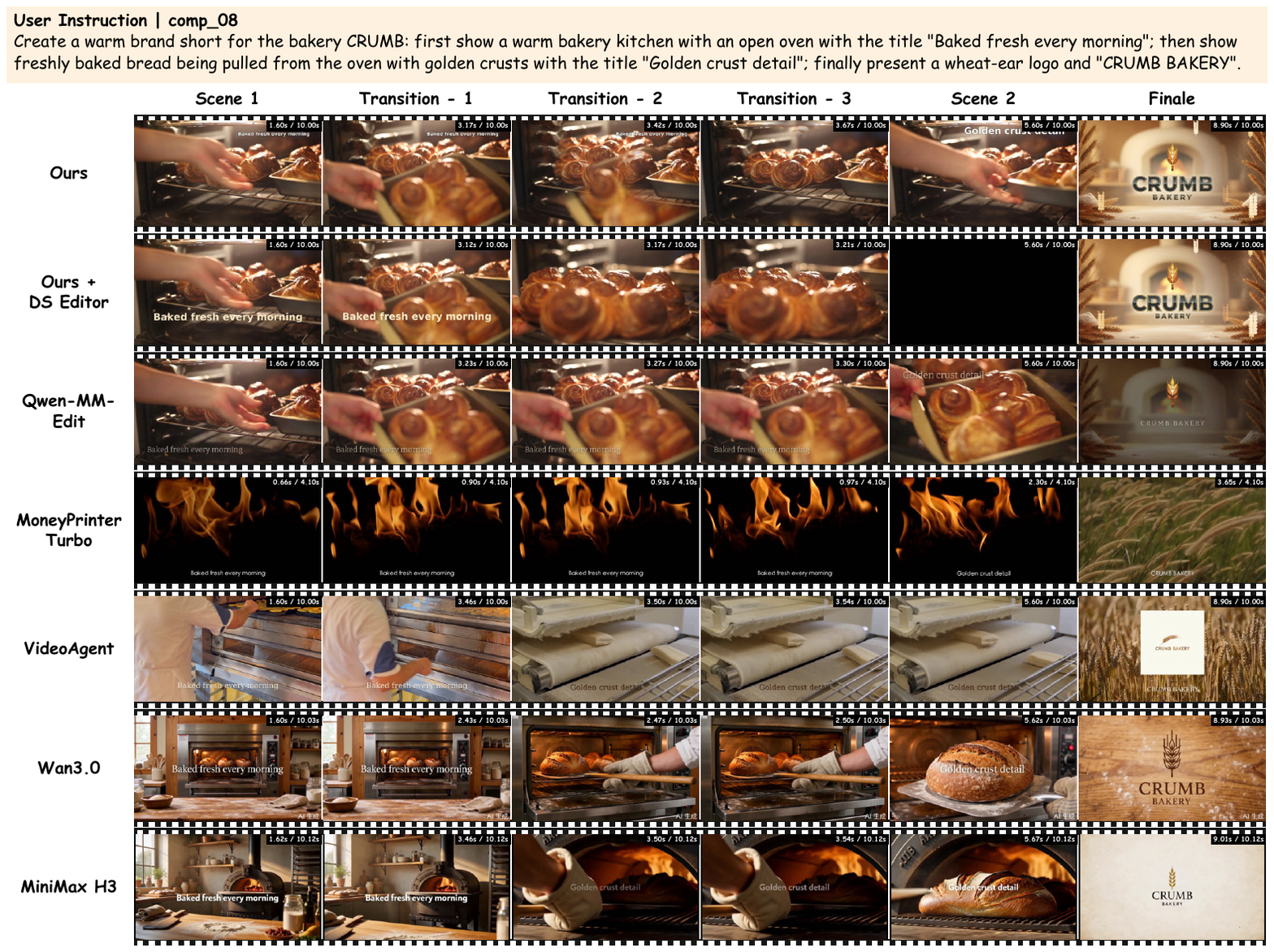}{comp\_08}
\vspace{5pt}
\creationcasefigure{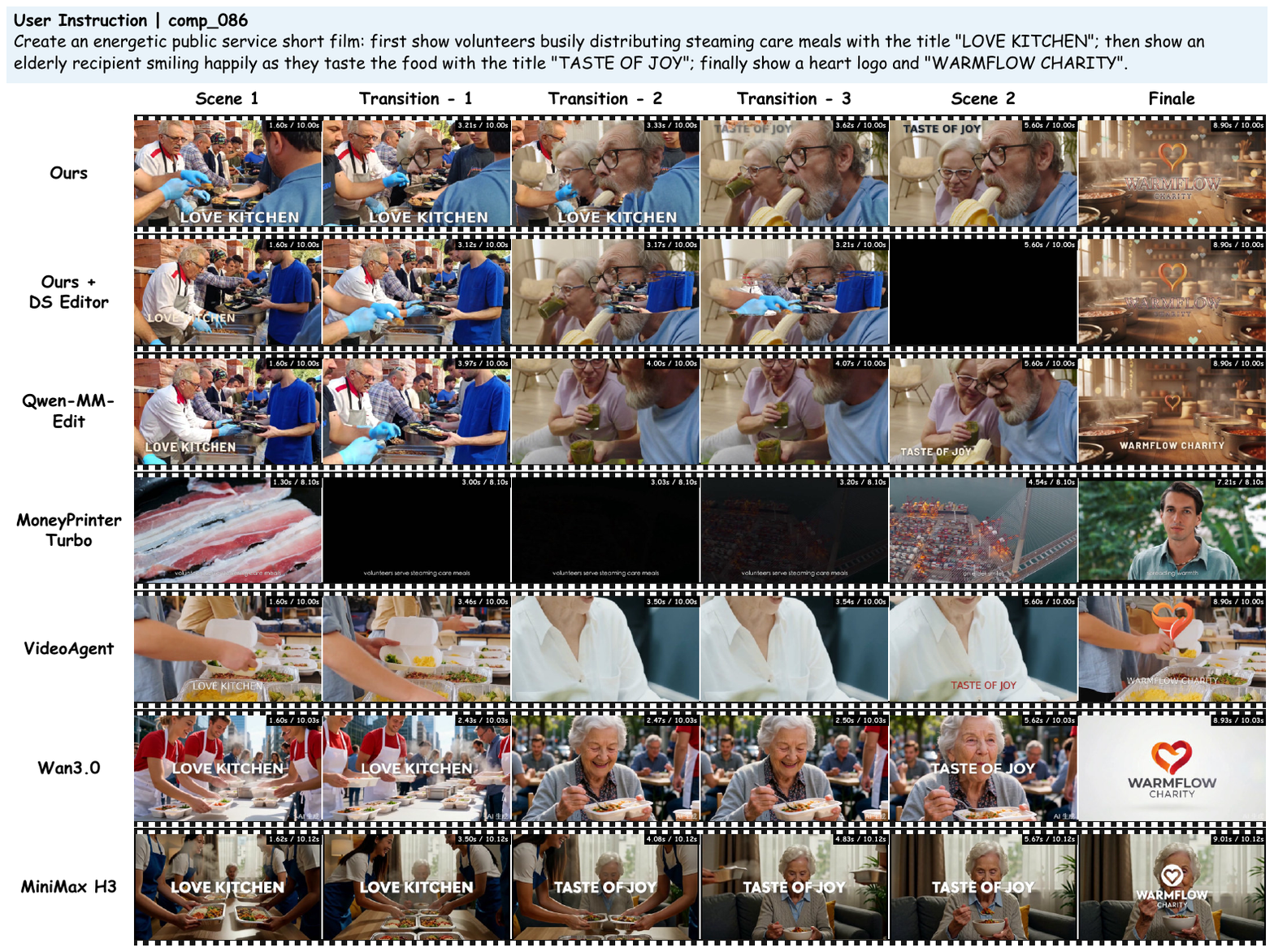}{comp\_086}
\end{figure}
\clearpage
\begin{figure}[!t]
\creationcasefigure{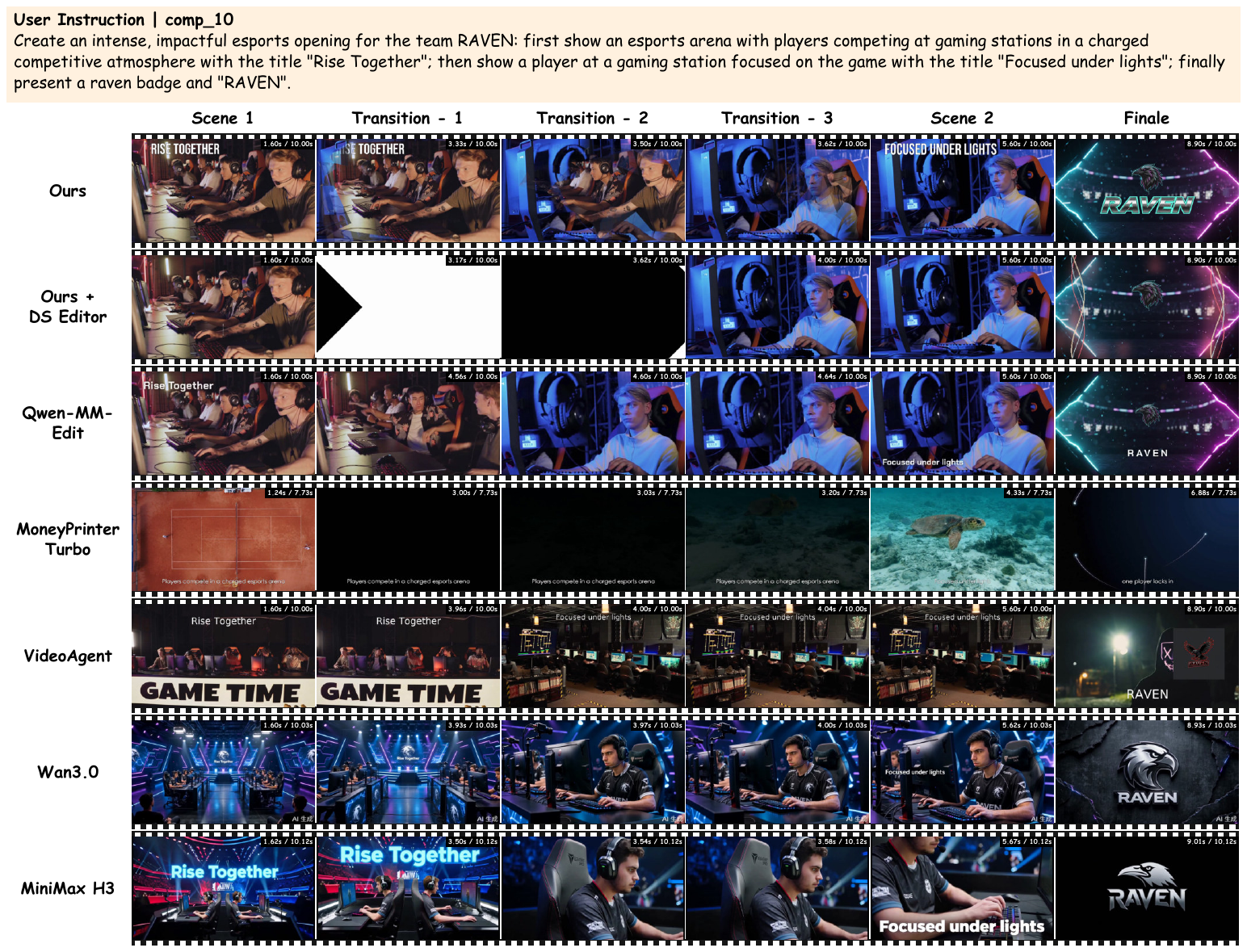}{comp\_10}
\vspace{5pt}
\creationcasefigure{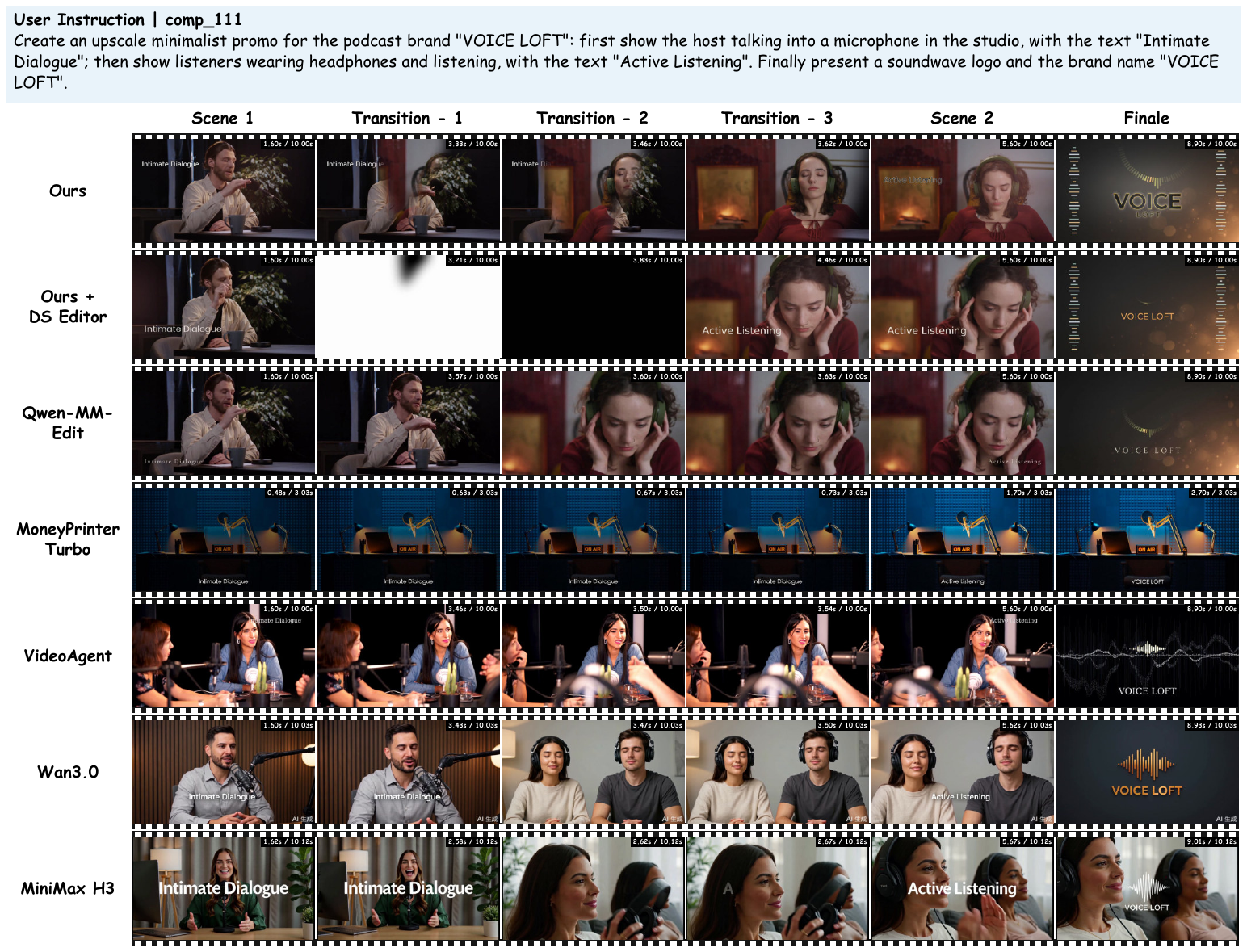}{comp\_111}
\end{figure}
\clearpage
\begin{figure}[!t]
\creationcasefigure{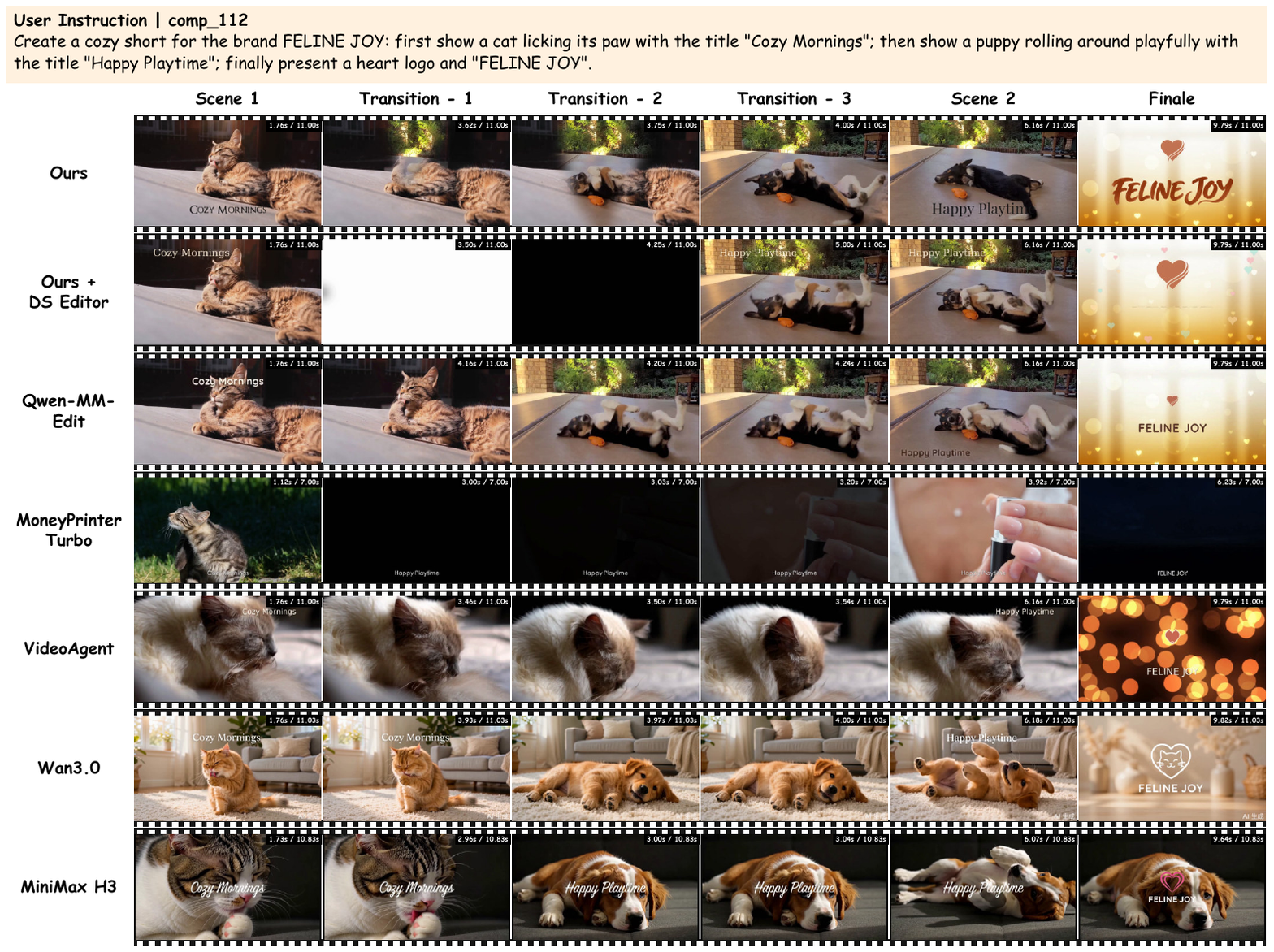}{comp\_112}
\vspace{5pt}
\creationcasefigure{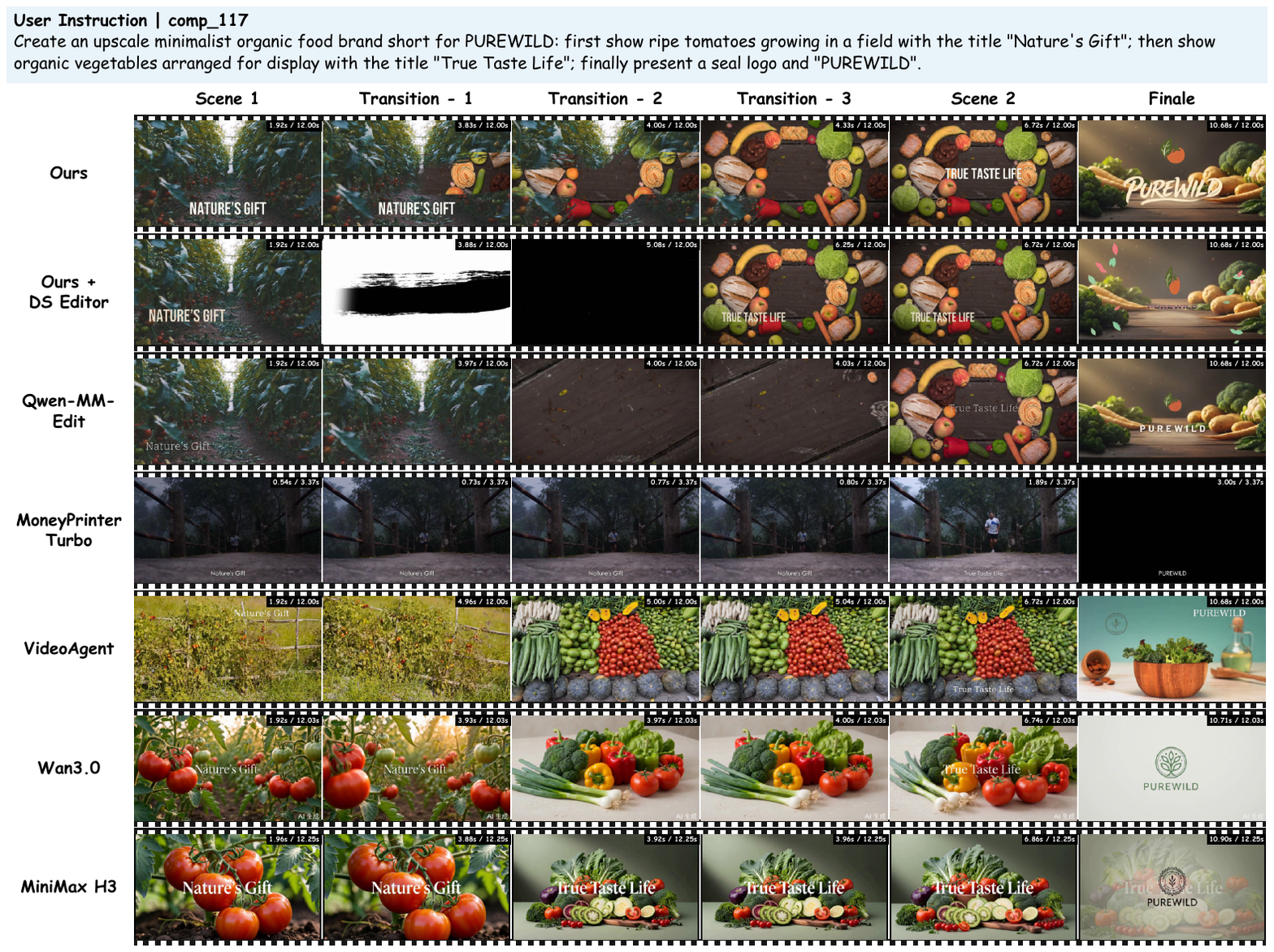}{comp\_117}
\end{figure}
\clearpage

\clearpage
\section{Tool Interface Tables}
\label{sec:supp_tool_tables}
\begin{longtable}{|P{0.20\textwidth}|P{0.75\textwidth}|}
\caption{Shared argument types, units, and conventions.}
\label{tab:supp_types}\\
\hline \textbf{Type / convention} & \textbf{Definition} \\\hline\endfirsthead
\multicolumn{2}{l}{Table~\thetable\ continued.}\\
\hline \textbf{Type / convention} & \textbf{Definition} \\\hline\endhead
\endfoot
C: \api{clipAlias} & Optional string identifying the target clip. When omitted, the application resolves the current clip. \\\hline
D: \api{disabled} & Optional boolean. For insertion it disables the resulting clip; for an effect it disables that component. \\\hline
Timeline / source time & Seconds. \api{startTimeSeconds} and \api{endTimeSeconds} are destination times; \api{sourceInSeconds} and \api{sourceOutSeconds} select source media. At unit speed, the interval lengths agree. \\\hline
Track index & Zero-based integer; video and audio are indexed separately. A linked destination of $-1$ denotes no destination where permitted by that argument. \\\hline
point & Two numbers $[x,y]$, with $x$ increasing rightward and $y$ downward. Motion positions and anchors are normalized and can lie outside the canvas. Native effect points follow their own component conventions. \\\hline
size & Unrotated $[w/W,h/H]$, with scale folded in. Raster size includes transparent padding; text uses measured ink bounds or its paragraph frame. Each dimension can be a scalar curve, or the pair can be a vector curve. \\\hline
\api{referenceSize} & Positive, unscaled source width/height divided by the canvas dimensions; not the requested final size. \\\hline
K / K(number) / K(point) & Keyframe columns: required \api{timeSeconds} and \api{values}, with equal lengths. Times are absolute seconds on the active sequence. Values follow the parameter type. Optional columns: \api{interpolation}, \api{spatialInterpolation}, \api{inVelocity}, \api{outVelocity}, \api{inInfluence}, \api{outInfluence}; these can be constant or per-keyframe. \\\hline
Angle / clip opacity & Motion rotation and angular controls use degrees where defined by the corresponding component. \api{set_clip_opacity.opacity} uses 0--100; other native parameters retain their own domains. \\\hline
text document & Required \api{text}; optional \api{fontName}, \api{fontSize}, \api{fillColor}, \api{tracking}, \api{alignment}, \api{textMode}. Font size and tracking retain the text-document convention; RGB colors use \texttt{\#RRGGBB}. \\\hline
side flags & Object with optional boolean \api{top}, \api{bottom}, \api{left}, and \api{right}. \\\hline
\api{layouts} & Nonempty list of ordered inner-to-outer layout stages. A stage supports position, anchor, size, reference size, coordinate space, rotation, skew, skew axis, shutter angle, anti-flicker, opacity, four crop values, and sampling. Stages preserve transform order; they are not sequence definitions. \\\hline
\end{longtable}

\begingroup
\fontsize{8.5}{10.5}\selectfont
\begin{longtable}{|P{0.225\textwidth}|P{0.215\textwidth}|P{0.50\textwidth}|}
\caption{The 46 model-facing tools. Parameters use the shared types in
Table~\ref{tab:supp_types}; $^{*}$ denotes a required argument.
Native effect parameters retain their component-specific units.
$^{\dagger}$ marks a transition operation that is not executed by the
FFmpeg-based renderer.}
\label{tab:supp_tools}\\
\hline \textbf{Function name} & \textbf{Description} & \textbf{Parameters} \\\hline\endfirsthead
\multicolumn{3}{l}{Table~\thetable\ continued.}\\
\hline \textbf{Function name} & \textbf{Description} & \textbf{Parameters} \\\hline\endhead
\endfoot

1. \api{create_clip_from_project_item} & Insert the current media asset or nested sequence into a destination track with specified timeline and source intervals. & Common: D.\par \api{trackType}\req: video/audio.\par \api{trackIndex}\req: integer, $\geq 0$.\par \api{startTimeSeconds}\req: number.\par \api{sourceInSeconds}\req: number.\par \api{sourceOutSeconds}\req: number.\par \api{originalSourceInSeconds}: number.\par \api{originalSourceOutSeconds}: number.\par \api{playBackwards}: boolean.\par \api{suppressLinkedAudio}: boolean.\par \api{suppressLinkedVideo}: boolean.\par \api{audioTrackIndex}: integer, $\geq -1$.\par \api{videoTrackIndex}: integer, $\geq -1$.\par \api{linkedAudioTrackIndex}: integer, $\geq -1$.\par \api{name}\req: string.\par \api{sourceType}: string.\par \api{linkedAudioClipAlias}: string.\par \api{linkedInsertMode}: string.\par \api{endTimeSeconds}: number. \\\hline

2. \api{set_clip_motion} & Set the current clip's bounding-box geometry and motion properties, including supported animation curves. & Common: C, D.\par \api{position}: point or K(point).\par \api{rotation}: number or K.\par \api{anchorPoint}: point or K(point).\par \api{antiFlicker}: number or K.\par \api{cropLeft}: number or K.\par \api{cropTop}: number or K.\par \api{cropRight}: number or K.\par \api{cropBottom}: number or K.\par \api{size}: size.\par \api{referenceSize}: point.\par \api{positionSpace}: canvas/source.\par \api{skew}: number or K.\par \api{skewAxis}: number or K.\par \api{shutterAngle}: number or K.\par \api{opacity}: number or K.\par \api{sampling}: string/number or K.\par \api{layouts}: array. \\\hline

3. \api{set_clip_opacity} & Set the current clip's opacity and supported opacity animation. & Common: C, D.\par \api{opacity}: number or K.\par \api{blendMode}: string/number or K. \\\hline

4. \api{apply_track_matte_component} & Configure track-matte compositing for the current clip. & Common: C, D.\par \api{matteClipAlias}: string or K.\par \api{matteReference}: string/number/object/null or K.\par \api{compositeUsing}: string/number or K.\par \api{reverse}: boolean or K.\par \api{matteVideoTrackIndex}: integer/null, $\geq 0$. \\\hline

5. \api{apply_tint_effect} & Apply and configure the tint effect on the current clip. & Common: C, D.\par \api{mapBlackTo}: color\_hex or K.\par \api{mapWhiteTo}: color\_hex or K.\par \api{amountToTint}: number or K. \\\hline

6. \api{apply_mirror_effect} & Apply and configure the mirror effect on the current clip. & Common: C, D.\par \api{reflectionCenter}: normalized\_point or K.\par \api{reflectionAngle}: number or K. \\\hline

7. \api{apply_crop_effect} & Apply and configure the crop effect on the current clip. & Common: C, D.\par \api{left}: number or K.\par \api{top}: number or K.\par \api{right}: number or K.\par \api{bottom}: number or K.\par \api{edgeFeather}: number or K. \\\hline

8. \api{apply_drop_shadow_effect} & Apply and configure the drop shadow effect on the current clip. & Common: C, D.\par \api{shadowColor}: color\_hex or K.\par \api{opacity}: number or K.\par \api{direction}: number or K.\par \api{distance}: number or K.\par \api{softness}: number or K.\par \api{shadowOnly}: boolean or K. \\\hline

9. \api{apply_set_matte_effect} & Apply and configure the set matte effect on the current clip. & Common: C, D.\par \api{matteClipAlias}: string or K.\par \api{matteReference}: string/number/object/null or K.\par \api{useForMatte}: string/number or K.\par \api{ifLayerSizesDiffer}: boolean or K. \\\hline

10. \api{apply_ramp_effect} & Apply and configure the ramp effect on the current clip. & Common: C, D.\par \api{startPoint}: normalized\_point or K.\par \api{endPoint}: normalized\_point or K.\par \api{startColor}: color\_hex or K.\par \api{endColor}: color\_hex or K.\par \api{rampShape}: string/number or K.\par \api{rampScatter}: number or K.\par \api{blendWithOriginal}: number or K. \\\hline

11. \api{apply_fast_blur_effect} & Apply and configure the fast blur effect on the current clip. & Common: C, D.\par \api{blurriness}: number or K.\par \api{blurDimensions}: string/number or K. \\\hline

12. \api{apply_offset_effect} & Apply and configure the offset effect on the current clip. & Common: C, D.\par \api{shiftCenterTo}: normalized\_point or K.\par \api{blendWithOriginal}: number or K. \\\hline

13. \api{apply_gaussian_blur_effect} & Apply and configure the gaussian blur effect on the current clip. & Common: C, D.\par \api{blurriness}: number or K.\par \api{blurDimensions}: string/number or K. \\\hline

14. \api{apply_corner_pin_effect} & Apply and configure the corner pin effect on the current clip. & Common: C, D.\par \api{upperLeft}: normalized\_point or K.\par \api{upperRight}: normalized\_point or K.\par \api{lowerLeft}: normalized\_point or K.\par \api{lowerRight}: normalized\_point or K. \\\hline

15. \api{apply_wave_warp_effect} & Apply and configure the wave warp effect on the current clip. & Common: C, D.\par \api{waveType}: string/number or K.\par \api{waveHeight}: number or K.\par \api{waveWidth}: number or K.\par \api{direction}: number or K.\par \api{waveSpeed}: number or K.\par \api{pinning}: string/number or K.\par \api{phase}: number or K.\par \api{antiAlias}: string/number/boolean or K. \\\hline

16. \api{apply_basic_3d_effect} & Apply and configure the basic 3d effect on the current clip. & Common: C, D.\par \api{swivel}: number or K.\par \api{tilt}: number or K.\par \api{distanceToImage}: number or K.\par \api{specularHighlight}: boolean or K.\par \api{preview}: boolean or K. \\\hline

17. \api{apply_linear_wipe_effect} & Apply and configure the linear wipe effect on the current clip. & Common: C, D.\par \api{transitionCompletion}: number or K.\par \api{wipeAngle}: number or K.\par \api{feather}: number or K. \\\hline

18. \api{apply_color_balance_effect} & Apply and configure the color balance effect on the current clip. & Common: C, D.\par \api{red}: number or K.\par \api{green}: number or K.\par \api{blue}: number or K. \\\hline

19. \api{apply_brightness_contrast_effect} & Apply and configure the brightness contrast effect on the current clip. & Common: C, D.\par \api{brightness}: number or K.\par \api{contrast}: number or K. \\\hline

20. \api{apply_hls_color_balance_effect} & Apply and configure the hls color balance effect on the current clip. & Common: C, D.\par \api{hue}: number or K.\par \api{lightness}: number or K.\par \api{saturation}: number or K. \\\hline

21. \api{apply_procamp_effect} & Apply and configure the procamp effect on the current clip. & Common: C, D.\par \api{brightness}: number or K.\par \api{contrast}: number or K.\par \api{hue}: number or K.\par \api{saturation}: number or K.\par \api{splitPercent}: number or K. \\\hline

22. \api{apply_ultra_key_effect} & Apply and configure the ultra key effect on the current clip. & Common: C, D.\par \api{keyColor}: color\_hex or K.\par \api{transparency}: number or K.\par \api{highlight}: number or K.\par \api{shadow}: number or K.\par \api{tolerance}: number or K.\par \api{pedestal}: number or K.\par \api{choke}: number or K.\par \api{soften}: number or K.\par \api{contrast}: number or K.\par \api{midpoint}: number or K.\par \api{keySaturation}: number or K.\par \api{spill}: number or K.\par \api{desaturate}: number or K.\par \api{luma}: number or K.\par \api{keyHue}: number or K.\par \api{output}: string/number or K.\par \api{setting}: string/number or K. \\\hline

23. \api{apply_invert_effect} & Apply and configure the invert effect on the current clip. & Common: C, D.\par \api{channel}: string/number or K.\par \api{blendWithOriginal}: number or K. \\\hline

24. \api{insert_text_clip} & Insert a text clip with explicit timeline bounds and a zero-based source interval. & Common: D.\par \api{trackIndex}\req: integer or K.\par \api{startTimeSeconds}\req: number.\par \api{name}\req: string or K.\par \api{sourceProjectItemAlias}: string.\par \api{endTimeSeconds}\req: number.\par \api{sourceInSeconds}\req: 0.\par \api{sourceOutSeconds}\req: number, $> 0$. \\\hline

25. \api{add_graphic_text_layer} & Add a styled text layer with a text document and bounding-box geometry. & Common: C, D.\par \api{textDocument}\req: text document.\par \api{position}: point or K(point).\par \api{rotation}: number or K.\par \api{opacity}: number or K.\par \api{anchorPoint}: point or K(point).\par \api{parentWidth}: number or K.\par \api{parentHeight}: number or K.\par \api{parentRotation}: number or K.\par \api{maskSides}: side flags or K.\par \api{size}: size.\par \api{referenceSize}: point.\par \api{positionSpace}: canvas/source.\par \api{skew}: number or K.\par \api{skewAxis}: number or K.\par \api{shutterAngle}: number or K.\par \api{antiFlicker}: number or K.\par \api{cropLeft}: number or K.\par \api{cropTop}: number or K.\par \api{cropRight}: number or K.\par \api{cropBottom}: number or K.\par \api{sampling}: string/number or K.\par \api{layouts}: array. \\\hline

26. \api{add_video_transition}$^{\dagger}$ & Add a named video transition near an edit point on a video track. & Common: C, D.\par \api{transitionAlias}\req: string.\par \api{sequenceAlias}: string.\par \api{trackIndex}\req: integer or K.\par \api{nearTimeSeconds}\req: number or K.\par \api{matchName}\req: string.\par \api{name}: string or K.\par \api{durationSeconds}: number or K.\par \api{alignment}: string/number or K. \\\hline

27. \api{add_audio_transition}$^{\dagger}$ & Add a named audio transition near an edit point on an audio track. & Common: C, D.\par \api{transitionAlias}\req: string.\par \api{sequenceAlias}: string.\par \api{trackIndex}\req: integer or K.\par \api{nearTimeSeconds}\req: number or K.\par \api{matchName}\req: string.\par \api{name}: string or K.\par \api{durationSeconds}: number or K.\par \api{alignment}: string/number or K. \\\hline

28. \api{set_transition_duration}$^{\dagger}$ & Set the duration of an identified transition. & Common: C, D.\par \api{transitionAlias}\req: string.\par \api{durationSeconds}\req: number or K. \\\hline

29. \api{set_transition_alignment}$^{\dagger}$ & Set the alignment of an identified transition relative to its edit point. & Common: C, D.\par \api{transitionAlias}\req: string.\par \api{alignment}\req: string/number or K. \\\hline

30. \api{set_transition_param}$^{\dagger}$ & Set a named parameter of an identified transition. & Common: C, D.\par \api{transitionAlias}\req: string.\par \api{paramName}\req: string or K.\par \api{value}\req: value or K.\par \api{keyframes}: keyframe\_array or K. \\\hline

31. \api{apply_turbulent_displace_effect} & Apply and configure the turbulent displace effect on the current clip. & Common: C, D.\par \api{displacement}: number or K.\par \api{amount}: number or K.\par \api{size}: number or K.\par \api{offsetTurbulence}: normalized\_point or K.\par \api{complexity}: number or K.\par \api{evolution}: number or K.\par \api{cycleRevolutions}: number or K.\par \api{randomSeed}: number or K.\par \api{pinning}: number or K.\par \api{antialiasingQuality}: number or K. \\\hline

32. \api{apply_lens_distortion_effect} & Apply and configure the lens distortion effect on the current clip. & Common: C, D.\par \api{curvature}: number or K.\par \api{verticalDecentering}: number or K.\par \api{horizontalDecentering}: number or K.\par \api{verticalPrismFx}: number or K.\par \api{horizontalPrismFx}: number or K.\par \api{fillColor}: color\_hex or K. \\\hline

33. \api{apply_mosaic_effect} & Apply and configure the mosaic effect on the current clip. & Common: C, D.\par \api{horizontalBlocks}: number or K.\par \api{verticalBlocks}: number or K. \\\hline

34. \api{apply_motion_blur_effect} & Apply and configure the motion blur effect on the current clip. & Common: C, D.\par \api{direction}: number or K.\par \api{blurLength}: number or K. \\\hline

35. \api{apply_block_dissolve_effect} & Apply and configure the block dissolve effect on the current clip. & Common: C, D.\par \api{transitionCompletion}: number or K.\par \api{blockWidth}: number or K.\par \api{blockHeight}: number or K.\par \api{feather}: number or K. \\\hline

36. \api{apply_color_replace_effect} & Apply and configure the color replace effect on the current clip. & Common: C, D.\par \api{similarity}: number or K.\par \api{targetColor}: color\_hex or K.\par \api{replaceColor}: color\_hex or K. \\\hline

37. \api{apply_lumetri_effect} & Apply and configure the lumetri effect on the current clip. & Common: C, D.\par \api{temperature}: number or K.\par \api{tint}: number or K.\par \api{exposure}: number or K.\par \api{contrast}: number or K.\par \api{highlights}: number or K.\par \api{shadows}: number or K.\par \api{whites}: number or K.\par \api{blacks}: number or K.\par \api{saturation}: number or K.\par \api{vibrance}: number or K.\par \api{sharpen}: number or K.\par \api{fadedFilm}: number or K.\par \api{colorSpace}: number or K.\par \api{hdrWhites}: number or K.\par \api{hdrHighlights}: number or K.\par \api{hdrRange}: number or K.\par \api{noiseReduction}: number or K.\par \api{blur}: number or K.\par \api{amount}: number or K.\par \api{midpoint}: number or K.\par \api{roundness}: number or K.\par \api{feather}: number or K. \\\hline

38. \api{apply_roughen_edges_effect} & Apply and configure the roughen edges effect on the current clip. & Common: C, D.\par \api{edgeType}: number or K.\par \api{border}: number or K.\par \api{edgeSharpness}: number or K.\par \api{fractalInfluence}: number or K.\par \api{scale}: number or K.\par \api{stretchWidthOrHeight}: number or K.\par \api{offsetTurbulence}: normalized\_point or K.\par \api{complexity}: number or K.\par \api{evolution}: number or K.\par \api{cycleRevolutions}: number or K.\par \api{randomSeed}: number or K.\par \api{edgeColor}: color\_hex or K. \\\hline

39. \api{apply_luma_curve_effect} & Apply and configure the luma curve effect on the current clip. & Common: C, D.\par \api{output}: number or K.\par \api{layout}: number or K.\par \api{splitViewPercent}: number or K.\par \api{point1XLumaCurve}: number or K.\par \api{point1YLumaCurve}: number or K.\par \api{point2XLumaCurve}: number or K.\par \api{point2YLumaCurve}: number or K.\par \api{point3XLumaCurve}: number or K.\par \api{point3YLumaCurve}: number or K.\par \api{point4XLumaCurve}: number or K.\par \api{point4YLumaCurve}: number or K.\par \api{point5XLumaCurve}: number or K.\par \api{point5YLumaCurve}: number or K.\par \api{point6XLumaCurve}: number or K.\par \api{point6YLumaCurve}: number or K.\par \api{point7XLumaCurve}: number or K.\par \api{point7YLumaCurve}: number or K.\par \api{point8XLumaCurve}: number or K.\par \api{point8YLumaCurve}: number or K.\par \api{point9XLumaCurve}: number or K.\par \api{point9YLumaCurve}: number or K.\par \api{point10XLumaCurve23}: number or K.\par \api{point10YLumaCurve24}: number or K.\par \api{point10XLumaCurve25}: number or K.\par \api{point10YLumaCurve26}: number or K.\par \api{point10XLumaCurve27}: number or K.\par \api{point10YLumaCurve28}: number or K.\par \api{point10XLumaCurve29}: number or K.\par \api{point10YLumaCurve30}: number or K.\par \api{point10XLumaCurve31}: number or K.\par \api{point10YLumaCurve32}: number or K.\par \api{point10XLumaCurve33}: number or K.\par \api{point10YLumaCurve34}: number or K.\par \api{point10XLumaCurve35}: number or K.\par \api{point10YLumaCurve36}: number or K.\par \api{startThreshold46}: number or K.\par \api{startSoftness47}: number or K.\par \api{endThreshold48}: number or K.\par \api{endSoftness49}: number or K.\par \api{startThreshold54}: number or K.\par \api{startSoftness55}: number or K.\par \api{endThreshold56}: number or K.\par \api{endSoftness57}: number or K.\par \api{startThreshold62}: number or K.\par \api{startSoftness63}: number or K.\par \api{endThreshold64}: number or K.\par \api{endSoftness65}: number or K.\par \api{soften}: number or K.\par \api{edgeThinning}: number or K.\par \api{invert}: number/boolean or K. \\\hline

40. \api{apply_noise_effect} & Apply and configure the noise effect on the current clip. & Common: C, D.\par \api{noiseAmount}: number or K.\par \api{noiseType}: number/boolean or K.\par \api{clipping}: number/boolean or K. \\\hline

41. \api{apply_venetian_blinds_effect} & Apply and configure the venetian blinds effect on the current clip. & Common: C, D.\par \api{transitionCompletion}: number or K.\par \api{direction}: number or K.\par \api{width}: number or K.\par \api{feather}: number or K. \\\hline

42. \api{apply_posterize_time_effect} & Apply and configure the posterize time effect on the current clip. & Common: C, D.\par \api{frameRate}: number or K. \\\hline

43. \api{apply_luma_key_effect} & Apply and configure the luma key effect on the current clip. & Common: C, D.\par \api{threshold}: number or K.\par \api{cutoff}: number or K. \\\hline

44. \api{apply_bevel_alpha_effect} & Apply and configure the bevel alpha effect on the current clip. & Common: C, D.\par \api{edgeThickness}: number or K.\par \api{lightAngle}: number or K.\par \api{lightIntensity}: number or K.\par \api{lightColor}: color\_hex or K. \\\hline

45. \api{apply_four_color_gradient_effect} & Apply and configure the four color gradient effect on the current clip. & Common: C, D.\par \api{point1}: normalized\_point or K.\par \api{color1}: color\_hex or K.\par \api{point2}: normalized\_point or K.\par \api{color2}: color\_hex or K.\par \api{point3}: normalized\_point or K.\par \api{color3}: color\_hex or K.\par \api{point4}: normalized\_point or K.\par \api{color4}: color\_hex or K.\par \api{blend}: number or K.\par \api{dither}: number or K.\par \api{opacity}: number or K.\par \api{blendMode}: number or K. \\\hline

46. \api{ensure_clip_effect} & Ensure that an effect component identified by its match name exists; provide a fallback for components without a dedicated typed tool. & Common: C, D.\par \api{matchName}\req: string.\par \api{displayName}: string.\par \api{mediaType}: video/audio or K. \\\hline

\end{longtable}
\endgroup

\end{document}